\documentclass{article} %

\PassOptionsToPackage{table}{xcolor} %
\usepackage{ssArxiv}

\usepackage{amsmath,amsfonts,bm}

\newcommand{\KL}{D_{\mathrm{KL}}}
 
\usepackage{hyperref}
\usepackage{url}

\usepackage[utf8]{inputenc} %
\usepackage[T1]{fontenc}    %
\usepackage{xcolor}         %

\usepackage{hyperref}       %

\usepackage{amsthm}                %
\usepackage{enumitem}              %
\usepackage{algorithm}             %
\usepackage{algorithmic}           %
\usepackage[nameinlink]{cleveref}  %

\DeclareMathOperator*{\argmin}{argmin}
 \definecolor{light-gray}{gray}{0.9}
\definecolor{darkblue}{rgb}{0.0,0.0,0.65}
\definecolor{darkred}{rgb}{0.2,0.0,0.0}
\definecolor{mygreen}{RGB}{0,100,0}

\hypersetup{
   colorlinks = true,
   citecolor  = darkblue,
   linkcolor  = darkred,
   filecolor  = darkblue,
   urlcolor   = darkblue,
 }
 
\usepackage{url}            %
\usepackage{booktabs}       %
\usepackage{amsfonts}       %
\usepackage{nicefrac}       %
\usepackage{microtype}      %

\usepackage{amsmath}
\usepackage{natbib}

\usepackage{thmtools} %

\usepackage{graphicx}
\usepackage{subcaption}

\usepackage[table]{xcolor}
\usepackage{makecell}

\usepackage{ulem}

\usepackage{amssymb}

\newcommand{\experimentheading}[1]{%
  \par\addvspace{0.5\baselineskip}%
  \noindent\textbf{#1}\nobreak\hspace{0.5em}\ignorespaces}

\theoremstyle{plain}
\newtheorem{theorem}{Theorem}[section]
\newtheorem{lemma}{Lemma}[section]
\newtheorem{proposition}{Proposition}[section]
\newtheorem{corollary}{Corollary}[section]

\theoremstyle{definition}
\newtheorem{definition}{Definition}[section]
\newtheorem{assumption}{Assumption}[section]

\theoremstyle{remark}
\newtheorem{remark}{Remark}[section]

\crefname{theorem}{theorem}{theorems}
\Crefname{theorem}{Theorem}{Theorems}

\crefname{lemma}{lemma}{lemmas}
\Crefname{lemma}{Lemma}{Lemmas}

\crefname{proposition}{proposition}{propositions}
\Crefname{proposition}{Proposition}{Propositions}

\crefname{assumption}{assumption}{assumptions}
\Crefname{assumption}{Assumption}{Assumptions}

\crefname{corollary}{corollary}{corollaries}
\Crefname{corollary}{Corollary}{Corollaries}

\crefname{definition}{definition}{definitions}
\Crefname{definition}{Definition}{Definitions}

\crefname{remark}{remark}{remarks}
\Crefname{remark}{Remark}{Remarks}

\crefname{fact}{fact}{facts}
\Crefname{fact}{Fact}{Facts}

\crefname{claim}{claim}{claims}
\Crefname{claim}{Claim}{Claims}

\crefname{observation}{observation}{observations}
\Crefname{observation}{Observation}{Observations}

\title{Toward Distributionally Robust Decision-Focused Learning}

\author{%
  $^{1,2\,}$\name{Xuhui Zhang} \qquad 
  $^{3,4\,}$\name{Hoomaan Maskan}
  \qquad
  $^{5\,}$\name{Alp Yurtsever} \qquad
  $^{1,2\,}$\name{Suvrit Sra} \\[1em]
  \normalsize\normalfont %
  $^{1}\,$\addr{Technical University of Munich, School of CIT, Dept. of Mathematics}\\
  $^{2}\,$\addr{Munich Center for Machine Learning}\\
  $^{3}\,$\addr{Uppsala University, Dept. of Information Technology}\\
  $^{4}\,$\addr{Uppsala University, Science for Life Laboratory}\\
  $^{5}\,$\addr{Umeå University, Dept. of Mathematics and Mathematical Statistics} \\
}

\begin{document}

\maketitle
\lhead{Preprint}

\begin{abstract}

Decision-focused learning often relies on point predictions or decides under a single learned distribution, leaving downstream decisions vulnerable to model error.
We propose a distributionally robust framework for decision-focused learning that learns a conditional distribution and conformally
calibrates a Wasserstein ambiguity set around it.
We use empirical Sinkhorn divergences as nonconformity scores, with corrections for entropic regularization and finite-sample
estimation error.
Under exchangeability and suitable concentration assumptions, the resulting Wasserstein-1 and squared Wasserstein-2 ambiguity sets contain the true conditional distribution with finite-sample marginal coverage.
On the coverage event, the robust objective
upper-bounds the true conditional expected task loss.
We derive gradients through calibration and downstream optimization under  regularity conditions, enabling end-to-end task-aware training. Portfolio allocation experiments show improved decision quality over two-stage and stochastic decision-focused baselines.

\end{abstract}

\section{Introduction}
\label{sec:intro}

In learning-based decision pipelines such as portfolio allocation, energy scheduling, and resource allocation, the final objective is an optimal decision induced by an intermediate prediction. Standard prediction losses may penalize errors that are irrelevant to the downstream decision, while possibly underweighting errors that change the optimal decision. Decision-focused learning (DFL) addresses this mismatch by training a predictive model to align with a downstream optimization task, using either differentiable optimization layers \citep{donti2017task,amos2017optnet,agrawal2019differentiable} or decision-aware losses and its convex surrogate such as SPO+ \citep{elmachtoub2022smart}.

Despite the integration of prediction and decision-making, much of the DFL literature omits accounting for the uncertainty of the prediction and its influence in downstream decision-making \citep{amos2017optnet,agrawal2019differentiable,elmachtoub2022smart}. This omission limits the value of DFL in stochastic environments. In such cases, a point predictor can be accurate under a standard statistical loss while discarding distributional information that is decisive for the optimizer. This limitation has recently motivated stochastic DFL methods that learn richer conditional distributions rather than single nominal parameters \citep{zhao2026diffusiondfl}. Yet a learned
distribution $ P_\theta$ remains an estimate due to finite data
and model misspecification. Representing uncertainty with the learned distribution therefore does not
eliminate the risk of optimizing under an inaccurate distribution. 

Distributionally robust optimization (DRO) addresses this model risk
by optimizing over an ambiguity set of plausible distributions
\citep{blanchet2019quantifying,kuhn2019wasserstein}. An ambiguity set that is too small can miss the true distribution,
whereas an overly large set can lead to unnecessarily conservative
decisions. Its size must therefore be statistically calibrated.
For distributional predictors, this requires controlling the error
of distributional discrepancies estimated from finite samples while
allowing differentiation of the calibration and the optimization.

We address these challenges through distributionally robust
decision-focused learning (DRDFL).
Our method learns a conditional distribution for the uncertain parameter and constructs a Wasserstein-$p$ ambiguity set $\{Q:\, W_p^p(Q,P_\theta)\leq \rho_{\theta}\}$ for an ambiguity radius $\rho_{\theta}$ around the predicted distribution followed by solving a downstream distributionally robust optimization problem.
The key design choice is the ambiguity radius $\rho_{\theta}$. 
We use empirical Sinkhorn divergences as nonconformity scores and calibrate $\rho_\theta$ using a conformal quantile corrected for entropic regularization and finite-sample estimation error.
Final calibration is performed on held-out data after the predictor is frozen.

We summarize our main contributions below:
  \begin{enumerate}[label=(\roman*), itemsep = 0mm, topsep = 0mm, leftmargin = 5mm]  
    \item\textbf{End-to-end learning.}~We develop a distributionally robust DFL approach which trains distribution predictors by minimizing the task loss of the robust decisions induced by their predictions. The framework integrates distribution prediction, calibration of uncertainty, and robust optimization within a single training procedure (\Cref{sec:drdfl}).

    \item\textbf{Calibration with Sinkhorn scores.}~We use Sinkhorn divergences as tractable surrogates for Wasserstein distances when calibrating the ambiguity of the predicted distributions, which robustifies the task-aware training of the predictive models. To our best knowledge, this is the first work integrating conformal calibration for distributions in DFL by using Sinkhorn divergences as the nonconformity scores (\Cref{sec:concal}).

    \item\textbf{Finite-sample guarantees.}~We derive corrections for entropic regularization and sampling error that yield finite-sample marginal coverage guarantees for Wasserstein-1 and squared Wasserstein-2 ambiguity sets.
    On the coverage event, the DRO objective also upper-bounds the true conditional expected task loss (\Cref{subsec:coverage_guarantee_W1}, \Cref{subsec:coverage_guarantee_W2} and \Cref{theo1:opt-marg-cov}). %

    \item\textbf{Empirical evaluation.}~We evaluate DRDFL on portfolio allocation, demonstrating improved decision quality over two-stage predict-then-optimize and stochastic DFL baselines (\Cref{sec:exper}).
\end{enumerate}

\vspace*{-5pt}
\subsection{Related Work}
\label{sec:relwo}
\vspace*{-5pt}

\noindent\textbf{Decision-focused and generative learning}.
DFL, also known as task-based learning, trains predictive models informed by the quality of decisions induced by their predictions rather than the prediction error alone. Key approaches include task-based learning for stochastic optimization \citep{donti2017task}, differentiable optimization layers \citep{amos2017optnet,agrawal2019differentiable}, and surrogate decision losses such as SPO and SPO+ \citep{elmachtoub2022smart}. These approaches typically predict the parameters of a downstream optimization problem but do not explicitly protect the resulting decisions against distributional misspecification.
Recent extensions instead learn full conditional distributions. Diffusion-DFL \citep{zhao2026diffusiondfl} uses a conditional diffusion model, and optimizes decisions using samples from the learned distribution, while Gen-DFL \citep{wang2026gendfl} trains a conditional generator using CVaR-based decision regret. Although these approaches capture stochasticity and, in the latter case, tail risk, they optimize under the learned distribution itself. Our method instead calibrates an ambiguity set around the learned conditional law $P_\theta(\cdot\mid\bm{x})$, and thereby accounts for its misspecification.

\vskip3pt
\noindent\textbf{Conformal and distributionally robust decision-making}.
DRO minimizes the worst-case expected loss over an ambiguity set of distributions. Wasserstein ambiguity sets are particularly useful because they allow perturbations of the distributional support and often be tractable~\citep{kuhn2019wasserstein}. Conformal methods provide a data-driven mechanism for calibrating uncertainty sets. For example, \cite{yeh2025endtoend} calibrate sets of possible parameter realizations for conditional robust optimization, whereas we calibrate a set of distributions centered at $P_\theta$. More closely related, \citet{patel2024nonparameteric} perform conformal prediction over distributions and use the resulting region for downstream stochastic optimization. In our framework, however, the calibrated ambiguity set is embedded in an end-to-end DFL objective, allowing predictive distributions to receive direct feedback from the downstream robust decision loss.
Gen-WDRO \citep{xu2025genwdro} combines a conditional normalizing flow with a differentiable Wasserstein DRO layer. It trains the predictive distribution and learns the ambiguity in parallel using the same data, which fails to capture the true uncertainty of the predictive distribution, whereas ours determine the ambiguity by split conformal calibration of the predicted distribution using separate data. This gives the radius an explicit statistical interpretation and gives a prescribed finite-sample marginal coverage guarantee together with a downstream decision guarantee.

\vskip3pt
\noindent\textbf{Generative ambiguity modeling.~}
There are other approaches parametrizing the distributional ambiguity using generative models. \citet{wen2026distributionally} constrain adversarial generators through their reconstruction loss relative to a fixed nominal distribution, while \citet{zhang2026generative} robustify decisions from a frozen conditional sampler using a generator-family adversary constrained by Sinkhorn divergence. Our framework instead jointly learns the nominal conditional distribution, conformally quantifies distributional uncertainty around it, and propagates that uncertainty through an end-to-end DRO layer. It also supports risk-aware mean--CVaR objectives.

\vspace*{-8pt}
\section{Problem Statement}
\label{sec:probst}
\vspace*{-5pt}

We consider a stochastic decision problem in which a decision $\bm{z}\in\mathbb{R}^{n_z}$ must be made based on observed features $\bm{x}\in\mathbb{R}^{n_x}$, while the task loss $f(\bm{x},\bm{z},\bm{c})$ depends on an uncertain parameter $\bm{c}\in\mathbb{R}^{n_c}$.
We denote the true conditional distribution of $\bm{c}$ given $\bm{x}$ by $P_\star(\cdot|\bm{x})$. 
If this distribution were known, the optimal decision for a given $\bm{x}$ could be obtained by solving
\begin{equation*}
    \min_{\bm z:\bm g(\bm x,\bm z)\leq\bm 0}
    \mathbb E_{\bm c\sim P_\star(\cdot\mid\bm x)}
    [f(\bm x,\bm z,\bm c)],
\end{equation*}
where $\bm{g}=(g_1,\ldots,g_{n_g}): \mathbb{R}^{n_x}\times\mathbb{R}^{n_z}\to\mathbb{R}^{n_g}$ constrain the feasible decisions. 

Our goal is to learn a decision rule that accounts for uncertainty in the learned conditional distribution when $P_\star(\cdot|\bm{x})$ is unknown. To this end, assume access to data generated as follows.  
Let $P$ be the joint distribution of $(\bm{x},\bm{c})$, with the marginal $P_{\bm{x}}$ over features. The features $\bm{x}_i$ are sampled i.i.d.\ from $P_{\bm{x}}$, and, conditional on each $\bm{x}_i$, we independently draw $S$ samples $\bm{c}_i^1,\ldots,\bm{c}_i^S$ from $P_\star(\cdot|\bm{x}_i)$.
The groups are independent across $i$. Each data point is the tuple $\smash{(\bm{x}_i, \{\bm{c}_i^j\}_{j=1}^S)}$.  The training, calibration, and test datasets, denoted by $\mathcal{D}_{\mathrm{tra}}$, $\mathcal{D}_{\mathrm{cal}}$, and $\mathcal{D}_{\mathrm{test}}$, consist of $N_{\mathrm{tra}}$, $N_{\mathrm{cal}}$, and $N_{\mathrm{tes}}$ such data points, respectively. \Cref{subsec:temporal_dependence} and \Cref{app:marg_cov_markov} relax this
setting to temporally dependent data points and to $S$ dependent samples within a data point.

\vspace{0.25em}

\begin{restatable}
[Exchangeability]{proposition}{ExchangeProp}
\label{prop:exchange_conditional_samples}
The calibration and test data points are exchangeable. 
\end{restatable}

\vspace{-0.5em}

See \Cref{app:proof_exchaneable} for the proof.

Since the true conditional distribution is unknown, DFL relies on a parameterized predictive distribution $P_\theta(\cdot|\bm{x})\in\mathcal{P}_{1,2}(\mathbb{R}^{n_c})$, where $\mathcal{P}_{1,2}(\mathbb{R}^{n_c})$ is the set of Borel probability measures with finite first and second moments. 
Given $P_\theta(\cdot|\bm{x})$, the downstream optimization problem defines a decision. 
The predictive model is then trained end-to-end by minimizing the empirical task loss for this decision. 

However, since the downstream decision is optimized for $P_\theta(\cdot|\bm{x})$, discrepancies between $P_\theta(\cdot|\bm{x})$ and $P_\star(\cdot|\bm{x})$ can be amplified by the optimization problem, leading to poor out-of-sample decisions. 
To account for this distributional uncertainty, we replace the nominal downstream problem with a DR counterpart. %
For a given feature vector $\bm{x}$, we consider the Wasserstein ambiguity set 
\begin{equation*}
    \mathcal{U}_\theta(\bm{x};\rho_\theta)
    := \left\{ Q\in\mathcal{P}_{1,2}(\mathbb{R}^{n_c}) :
        W_p^p\!\left(Q,P_\theta(\cdot\mid\bm{x})\right) \leq \rho_\theta
    \right\},
\end{equation*}
where $p\in\{1,2\}$ indicate Wasserstein-1 and the squared Wasserstein-2 distances, while $\rho_\theta > 0$ controls the size of the ambiguity set.
We then formulate the DRDFL problem as
\begin{equation}
\label{eq:blo-drdfl}
    \min_{\theta} \frac{1}{N_{\mathrm{tra}}S} \! \sum_{i=1}^{N_{\mathrm{tra}}}
        \sum_{j=1}^{S} f \big(\bm{x}_i, \bm{z}_\theta^*(\bm{x}_i), \bm{c}_i^j \big) %
    ~~~ \text{s.t.} \,~~ \bm{z}^{*}_{\theta}(\bm{x})
     \in \!\!\argmin_{\bm{z}:\bm{g}(\bm{x},\bm{z})\leq\bm{0}} ~ 
    \sup_{Q\in\mathcal{U}_\theta(\bm{x};\rho_\theta)}
    \mathbb{E}_{\tilde{\bm{c}}\sim Q} \left[f(\bm{x},\bm{z},\tilde{\bm{c}})\right].
\end{equation}
In the sequel, $F(\theta)$ denotes the empirical task loss in the objective of \eqref{eq:blo-drdfl}; see \Cref{app:emp-avg} for a justification of this empirical approximation.
\begin{figure}[t]
    \centering
    \includegraphics[width=0.99\linewidth]{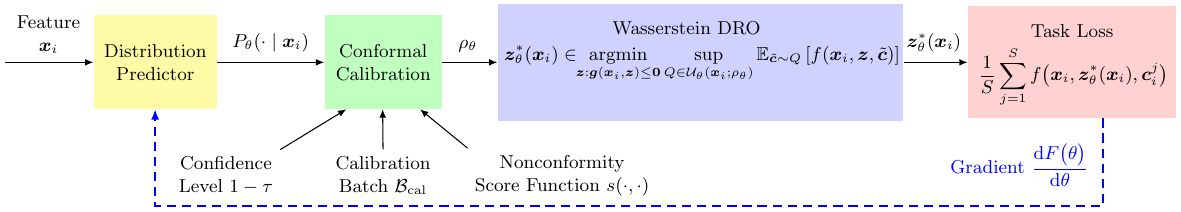}
    \caption{An illustration of the DRDFL framework, processing one data point $(\bm{x}_i, \{\bm{c}_i^j\}_{j=1}^S)$.}
    \label{fig:drdfl_block_diagram}
\end{figure}
\Cref{fig:drdfl_block_diagram} depicts the DRDFL framework. 

Our analysis relies on the following assumptions.

\begin{assumption}
\label{assum:obj_convex}
We assume
$f(\bm{x},\bm{z},\bm{c})=\max_{k\in[N_{\mathrm{K}}]}\{\bm{a}_k(\bm{x},\bm{z})^\top\bm{c}+b_k(\bm{x},\bm{z})\}$, where $N_{\mathrm{K}} \leq 2$, each $\bm{a}_k(\bm{x},\cdot)$ is affine and each $b_k(\bm{x},\cdot)$ is finite, convex, and twice continuously differentiable.

\end{assumption}
\begin{assumption}
\label{assum:constr_convex}
    Each function $g_i(\bm{x}, \bm{z})|_{i=1}^{n_g}$ is convex in $\bm{z}$ and Slater's condition holds for $\bm{g}(\bm{x}, \bm{z})$.
\end{assumption}

A key question is how to choose the radius $\rho_\theta$ of the ambiguity set. 
In the next section, we address this question using split conformal calibration with a prescribed coverage level $1-\tau$, where $\tau\in(0,1)$.

\vspace*{-3pt}
\section{Conformal Calibration for a Distribution}
\label{sec:concal}
\vspace*{-3pt}

Conformal calibration constructs ambiguity sets with a coverage level based on nonconformity scores measuring discrepancy between truth and prediction \citep{shafer2008tutorial}. 
In split conformal calibration, 
given a trained predictor and a coverage level $1-\tau$, we evaluate the nonconformity scores on a separate calibration set and use their empirical quantile to calibrate the size of the ambiguity set.

We use split conformal calibration for two reasons: (i) 
it provides finite-sample marginal coverage guarantees on unseen data;  
(ii) the calibration step is differentiable almost everywhere under suitable conditions on the nonconformity scores~\citep{yeh2025endtoend}. 
This allows gradients from the downstream loss to propagate through the calibrated radius, which is crucial for training end-to-end.

The finite-sample coverage guarantee relies on exchangeability of the calibration and test nonconformity scores \citep{vovk2005algorithmic}. 
By \Cref{prop:exchange_conditional_samples}, the calibration and test data points are exchangeable. Thus, for a fixed predictor, the associated nonconformity scores are also exchangeable.

For brevity, we write $P_{\star,i}\!:=\!P_\star(\cdot|\bm{x}_i)$ and $P_{\theta,i}\!:=\!P_\theta(\cdot|\bm{x}_i)$.
The radius $\rho_{\theta}$ accounts for the discrepancy between the predicted distribution $P_{\theta,i}$ and true conditional distribution $P_{\star,i}$. 
A natural nonconformity score is the Wasserstein-$1$ or squared Wasserstein-$2$ distance between these distributions. 
However, these distances are generally nonsmooth with respect to the model parameters, which complicates end-to-end training. 
We instead use an entropically regularized surrogate and establish conditions under which its calibration provides coverage guarantees for the corresponding ambiguity set.

We construct the nonconformity scores using the Sinkhorn divergence~\citep{genevay2018learning}. 
For probability measures $P$ and $Q$, define the entropically regularized optimal transport cost
\begin{align}
    \mathrm{OT}_{\epsilon}^p(P,Q)
    := \inf_{\pi\in\Pi(P,Q)} \left\{ \int \|\bm{p}-\bm{q}\|_2^p\,\mathrm d\pi(\bm{p},\bm{q}) + \epsilon\,\KL(\pi\|P\otimes Q) \right\},
    \qquad p\in\{1,2\},
    \label{eq:ent_reg_ot_cost}
\end{align}
where $\KL(\cdot | \cdot)$ is the Kullback–Leibler divergence,   $\epsilon>0$ is the regularization parameter, $\otimes$ denotes the product measure, and $\Pi(P,Q)$ denotes the set of couplings of $P$ and $Q$. 
The corresponding debiased Sinkhorn divergence is
\begin{align}
    \mathrm{SD}_{\epsilon}^p(P,Q)
    := \mathrm{OT}_{\epsilon}^p(P,Q) - \frac{1}{2}\mathrm{OT}_{\epsilon}^p(P,P) - \frac{1}{2}\mathrm{OT}_{\epsilon}^p(Q,Q).
    \label{eq:debiased_sinkhorn_div}
\end{align}
Thus, $\mathrm{SD}_\epsilon^1$ and $\mathrm{SD}_\epsilon^2$ provide regularized surrogates for $W_1$ and $W_2^2$, respectively.

\subsection{Coverage guarantee with \texorpdfstring{$W_1$}{W1}}\label{subsec:coverage_guarantee_W1}

For the Wasserstein-$1$ ambiguity set, we use $\mathrm{SD}_{\epsilon}^1$ as the nonconformity score. 
For empirical measures with positive weights, entropic regularization gives a unique optimal plan. The regularized cost is differentiable in the cost matrix.
For $p=1$, the ground cost $\|\bm u-\bm v\|_2$ has a kink at $\bm u=\bm v$.
The score is differentiable in $\theta$ under the particle differentiability and distinctness conditions of \Cref{prop:grad_sinkhorn}. %
In practice, $P_{\star,i}$ and $P_{\theta,i}$ are accessed through finite samples. 
We therefore consider the empirical measures
\begin{equation*}
    \widehat{P}_{\star,i} := \frac{1}{S}\sum_{j=1}^{S}\delta_{\bm c_i^j},
    \qquad
    \widehat{P}_{\theta,i} := \frac{1}{M}\sum_{j=1}^{M}\delta_{\tilde{\bm c}_i^j},
\end{equation*}
where $\{\tilde{\bm c}_i^j\}_{j=1}^{M} \overset{\mathrm{i.i.d.}}{\sim}P_{\theta,i}$ and $\delta_{\bm c}$ denotes the Dirac measure at $\bm c$.
Computing $\mathrm{SD}_{\epsilon}^1$ from these empirical measures introduces an estimation error, characterized by the following lemma. 

\begin{restatable}[Estimation error for $W_1$]{lemma}{EstErrWOne}
\label{lem:estimation_sd1_w1}
    For each $\bm{x}_i$,
    \begin{equation}
    \bigl| \mathrm{SD}_{\epsilon}^1 (\widehat P_{\star,i},\widehat P_{\theta,i}) - W_1(P_{\star,i},P_{\theta,i}) \bigr|
    \leq \frac{\epsilon}{2}\log(SM) + W_1(\widehat P_{\star,i},P_{\star,i}) + W_1(\widehat P_{\theta,i},P_{\theta,i}).        \label{eq:sinkhorn_convergence_w1}
    \end{equation}
\end{restatable}

See \Cref{app:proof_estimation_sd1_w1} for the proof.
Building on \Cref{lem:estimation_sd1_w1}, we next establish a probabilistic error bound for $\mathrm{SD}_{\epsilon}^1$, which will be used to derive the conformal coverage guarantee.

\begin{restatable}[Probabilistic error bound for $W_1$]{proposition}{ProbErrWOne}
\label{prop:finite_sample_bound_w1}
Assume that $P_{\star,i}$ is supported on a set
$\mathcal{C}_i\subseteq\mathbb{R}^{n_c}$ of diameter at most $D$, and
$P_{\theta,i}$ is supported on a set of diameter at most $\widehat D$,
for every $i$. Then, for every $\eta\in(0,1)$,
\begin{align}
\mathbb{P}\Big(
    W_1(P_{\star,i},P_{\theta,i})
    \leq \mathrm{SD}_{\epsilon}^1
    (\widehat P_{\star,i},\widehat P_{\theta,i}) + \frac{\epsilon}{2}\log(SM) + r_{S,M}^{(1)}(\eta) \Big)
    \geq 1-\eta,
    \label{eq:finite_sample_bound_w1}%
\end{align}
with $r_{S,M}^{(1)}(\eta) := \sqrt{\frac{\log(1/\eta)}{2} \left( \frac{D^2}{S} + \frac{\widehat D^2}{M} \right)}$.
\end{restatable}

The probabilistic correction $r_{S,M}^{(1)}(\eta)$ decays as $O(S^{-1/2}+M^{-1/2})$.
Since the samples $\tilde{\bm c}_i^j$ are generated from $P_{\theta,i}$, the sample size $M$ can typically be chosen much larger than $S$, making the correction due to finite $M$ negligible in practice.
Combining \Cref{prop:finite_sample_bound_w1} with the split conformal sorting argument yields the following finite-sample marginal coverage guarantee.

\begin{restatable}[Finite-sample marginal coverage for $W_1$]{theorem}{MargCovWOne}
\label{thm:coverage}
Fix the distribution predictor $P_\theta$ and assume the conditions of
\Cref{prop:finite_sample_bound_w1}.
For each calibration point $i=1,\ldots,N_{\mathrm{cal}}$, define the nonconformity score
$s_i:=\mathrm{SD}_{\epsilon}^1(\widehat P_{\star,i},\widehat P_{\theta,i})$.
Let $s_{(1)}\leq\cdots\leq s_{(N_{\mathrm{cal}})}$ denote the corresponding
order statistics, with $s_{(N_{\mathrm{cal}}+1)}:=+\infty$.
For $\tau\in(0,1)$ and $\eta\in(0,\tau)$, define
\begin{equation*}
    k:=\left\lceil (N_{\mathrm{cal}}+1)(1-\tau+\eta)\right\rceil,
    \quad
    \rho_\theta:=s_{(k)}+\frac{\epsilon}{2}\log(SM)+r_{S,M}^{(1)}(\eta).
\end{equation*}
Then, for a test point $\bm{x}^{\mathrm{test}}$, we have
\begin{equation}
\mathbb{P}\left(
W_1\!\left(
P_\star(\cdot\mid\bm{x}^{\mathrm{test}}),
P_\theta(\cdot\mid\bm{x}^{\mathrm{test}})
\right)
\leq \rho_\theta
\right)
\geq 1-\tau.
\label{eq:coverage_w1}
\end{equation}
Thus, the ambiguity set in \eqref{eq:blo-drdfl} contains the true conditional distribution with probability at least $1-\tau$.
\end{restatable}

See \Cref{app:proof_coverage} for the proof.
The probability in \Cref{thm:coverage} is taken jointly over calibration samples and the test point. 
In this setting, distribution-free conditional coverage is generally unattainable \citep{foygel2021limits}.

\vspace{0.5em}

\begin{remark}[Extension beyond bounded support]
\label{rem:bey_bounded_support}
    The bounded-support assumption in \Cref{prop:finite_sample_bound_w1} is used only to invoke the concentration bound. 
    When $P_{\star,i}$ and $P_{\theta,i}$ satisfy quadratic transport-entropy inequalities uniformly in $\bm{x}_i$ (see \Cref{app:rem_beyond_w1} for more details), analogous results hold without the bounded-support assumptions requirement. 
\end{remark}

\subsection{Coverage guarantee with \texorpdfstring{$W_2^2$}{W2 squared}}
\label{subsec:coverage_guarantee_W2}

For the squared Wasserstein-$2$ ambiguity set, we use $\mathrm{SD}_\epsilon^2$ as the nonconformity score. 
Following the same argument as for $W_1$, we obtain the corresponding finite-sample marginal coverage guarantee.

\begin{restatable}[Finite-sample marginal coverage for $W_2^2$]{theorem}{MargCovWTwo}
\label{thm:coverage2}
Fix the distribution predictor $P_\theta$.
Assume that $P_{\star,i}$ is supported on a set $\mathcal{C}_i\subseteq\mathbb{R}^{n_c}$ of diameter at most $D$, and $P_{\theta,i}$ is supported on a set of diameter at most $\widehat D$, for every $i$.
We further assume that  $\operatorname{diam}\!\left(\mathcal{C}_i\cup\operatorname{supp}P_{\theta,i}\right) \leq D_{\mathrm{uni}}$ for every $i$.
For each calibration point $i=1,\ldots,N_{\mathrm{cal}}$, define the nonconformity score $s_i:=\mathrm{SD}_{\epsilon}^2(\widehat P_{\star,i},\widehat P_{\theta,i})$.
Let $s_{(1)}\leq\cdots\leq s_{(N_{\mathrm{cal}})}$ denote the corresponding order statistics, with $s_{(N_{\mathrm{cal}}+1)}:=+\infty$.
For $\tau\in(0,1)$ and $\eta\in(0,\tau)$, define
\begin{equation*}
    k := \left\lceil (N_{\mathrm{cal}}\!+\!1)(1\!-\!\tau\!+\!\eta)\right\rceil\!,
    ~~~
    \rho_\theta := s_{(k)}\!+\!\frac{\epsilon}{2}\log(SM)\!\,+\!\,r_{S,M}^{(2)}(\eta),
    ~~~
    r_{S,M}^{(2)}(\eta) := 2D_{\mathrm{uni}}\,r_{S,M}^{(1)}(\eta).
\end{equation*}
Then, for a test point $\bm{x}^{\mathrm{test}}$, we have
\begin{equation}
    \mathbb{P}\left( W_2^2\!\left( P_\star(\cdot\mid\bm{x}^{\mathrm{test}}), P_\theta(\cdot\mid\bm{x}^{\mathrm{test}}) \right) \leq \rho_\theta \right)   \geq   1 - \tau.
    \label{eq:coverage2}
\end{equation}
Thus, the ambiguity set in \eqref{eq:blo-drdfl} contains the true conditional distribution with probability at least $1-\tau$.
\end{restatable}

\vspace{-0.5em}

See \Cref{app:prf_thm_coverage2} for the proof.

\vspace{0.5em}

\begin{remark}[Extension beyond bounded support]\label{rem:bey_bounded_support_w2}
    The bounded-support assumptions in \Cref{thm:coverage2} can similarly be replaced by suitable quadratic transport-entropy conditions; see \Cref{app:rem_beyond_w2}.
\end{remark}

\subsection{Extension to temporal dependence}
\label{subsec:temporal_dependence}

The probabilistic error bounds in \Cref{prop:finite_sample_bound_w1} and \Cref{prop:finite_sample_bound_w2} do not rely on exchangeability.
This is important for temporally dependent data, where the exchangeability assumption generally does not hold.
Building on \citep{barber2026predictive}, we extend the marginal coverage guarantees in \Cref{thm:coverage,thm:coverage2} to temporally dependent data under suitable $\beta$-mixing conditions. Here $\beta_{\mathrm{mix}}(\ell)$ measures dependence across a gap of $\ell$ periods.

\begin{restatable}[Marginal coverage under temporal dependence]{corollary}{CovMixing}
\label{cor:coverage_mixing}
Assume the raw process is stationary with $\beta$-mixing coefficients $\beta_{\mathrm{mix}}(\cdot)$. After fitting, each score uses a window of $L+1$ periods and fresh, independent particle draws.
Fix the chronological split. Of the $n_1$ periods after fitting and before the test period, reserve the first $L$ for feature history. Use the remaining $N_{\mathrm{cal}}=n_1-L$ scores in the conformal quantile. Assume $N_{\mathrm{cal}}\geq\max\{1,L\}$.
Assume further that, given all observations before time $t$, the samples $\bm{c}_t^1,\ldots,\bm{c}_t^S$ of time $t$ are i.i.d.\ with law $P_\star(\cdot\mid\bm{x}_t)$.
Under the respective support conditions, the coverage guarantees in \Cref{thm:coverage,thm:coverage2} hold with $1-\tau$ replaced by $1-\tau-\Delta_{\mathrm{mix}}$, where
\begin{equation}
    \Delta_{\mathrm{mix}} := \min_{\substack{\ell,\ell_*\in\mathbb Z_{\geq0}\\ \ell+\ell_*\leq N_{\mathrm{cal}}-L}}\left\{\frac{\ell+L+(\tau-\eta)\ell_*}{N_{\mathrm{cal}}-\ell_*+1} + 2\beta_{\mathrm{mix}}(\ell) + 2\beta_{\mathrm{mix}}(\ell_*) \right\}.
\label{eq:delta_mix}
\end{equation}
\end{restatable}

See \Cref{app:marg_cov_tem_dep} for the proof.   {
\begin{remark}
    The result under a relaxation of the independence assumption on $\bm{c}_i^1,\ldots,\bm{c}_i^S$, through a time-inhomogeneous Markov chain assumption with initial distribution $P_{\star}(\cdot|\bm x_i)$ is in \Cref{cor:coverage_markov}.
\end{remark}}
\section{Distributionally Robust Decision-Focused Learning}
\label{sec:drdfl}

In this section, we describe how a predictive model is trained end-to-end using the DRDFL approach.
The training of the model is robustified through a conformally calibrated Wasserstein ambiguity set. 

In each training iteration, we sample a batch
$\mathcal B_{\mathrm{tra}}$ from the training dataset
$\mathcal D_{\mathrm{tra}}$ and split it into a prediction batch
$\mathcal B_{\mathrm{pre}}$ and a calibration batch
$\mathcal B_{\mathrm{cal}}$. The calibration batch is used to compute
the nonconformity scores and to set the training radius $\rho_\theta$. For
each data point
$(\bm x_i,\{\bm c_i^j\}_{j=1}^S)\in\mathcal B_{\mathrm{pre}}$,
the feature $\bm x_i$ is fed to the current predictive model to obtain
$P_\theta(\cdot\mid\bm x_i)$. The resulting robust decision
$\bm z_\theta^*(\bm x_i)$ is evaluated using the corresponding target
samples $\{\bm c_i^j\}_{j=1}^S$. The parameter $\theta$ is then
updated using the gradient of the resulting task loss. Here, we give the computation of this gradient

\begin{align}
\label{eq:hypergd}
    \frac{\mathrm{d} F(\theta)}{\mathrm{d} \theta} = \frac{\partial F(\theta)}{\partial \bm{z}_{\theta}^*} \frac{\mathrm{d} \bm{z}_{\theta}^*}{\mathrm{d} \theta} = \frac{1}{N_{\mathrm{tra}}} \sum_{i=1}^{N_\mathrm{tra}} \frac{1}{S}\sum_{j=1}^S \left[ \frac{\partial f(\bm{x}_i, \bm{z}^{*}_{\theta}(\bm{x}_i), \bm{c}_i^j)}{\partial \bm{z}^*_{\theta}(\bm{x}_i)} \frac{\mathrm{d} \bm{z}^*_{\theta}(\bm{x}_i)}{\mathrm{d} \theta} \right].
\end{align}

To compute $\frac{\mathrm{d} \bm{z}^*_{\theta}(\bm{x}_i)}{\mathrm{d} \theta}$, we first reformulate the lower-level DRO problem in (\ref{eq:blo-drdfl}) as a stochastic optimization problem. For Wasserstein-$1$, it would be
\begin{align}
\bm z_\theta^*(\bm x_i)
\in
\argmin_{\bm z:\bm g(\bm x_i,\bm z)\leq\bm 0}
\Phi_1(\bm z,\theta)
:=
\mathbb E_{\tilde{\bm c}\sim P_{\theta,i}}
\left[
f(\bm x_i,\bm z,\tilde{\bm c})
\right]
+
\rho_\theta
\max_{k\in[N_{\mathrm K}]}
\|\bm a_k(\bm x_i,\bm z)\|_*,
\label{eq:w1_training_reformulation}
\end{align}
which is convex in $\bm{z}$. The reformulation derivation is in \Cref{app:reform_dro_so}. Under \Cref{assum:constr_convex} the KKT conditions are necessary and sufficient for its optimality when the objective and active constraints are differentiable at the solution.

Let $\mathcal A
:=
\left\{
j:
g_j\bigl(
\bm x_i,\bm z_\theta^*(\bm x_i)
\bigr)=0
\right\}$ denote the active set. Under \Cref{ass:regK} (\Cref{app:comp_gd}): linearly independent active constraint gradients, strict complementarity, positive definiteness of $\bm H_1$ on their null space, and continuous differentiability of $\nabla_{\bm z}\Phi_1$ in $(\bm z,\theta)$ near the solution, $\bm z_\theta^*(\bm x_i)$ is locally unique and continuously differentiable in $\theta$ \citep[Thm.~2.1]{fiacco1976}.

Here we denote the KKT conditions as $\bm K\bigl(\bm y^*(\theta),\theta\bigr)=\bm 0$, with $\bm y^*(\theta)
:=
\left(
\bm z_\theta^*(\bm x_i),
\bm\nu_{\mathcal A}^*
\right)$, where $\bm\nu$ is the dual variable. We differentiate the KKT conditions and obtain $ \frac{\partial\bm{K}}{\partial\bm{y}}\, \frac{\mathrm{d}\bm{y}^{*}}{\mathrm{d}\theta}+\frac{\partial\bm{K}}{\partial\theta}=\bm{0}$, as below:
\begin{align}
\frac{\mathrm d\bm z_\theta^*(\bm x_i)}{\mathrm d\theta}
=
-
\begin{bmatrix}
\bm I_{n_z} & \bm 0
\end{bmatrix}
\begin{bmatrix}
\bm H_1
&
\nabla_{\bm z}
\bm g_{\mathcal A}
\bigl(
\bm x_i,\bm z_\theta^*(\bm x_i)
\bigr)^\top
\\[3pt]
\nabla_{\bm z}
\bm g_{\mathcal A}
\bigl(
\bm x_i,\bm z_\theta^*(\bm x_i)
\bigr)
&
\bm 0
\end{bmatrix}^{-1}
\frac{\partial\bm{K}}{\partial\theta},
\label{eq:dzdtheta-w1}
\end{align}
where $\bm z^*:=\bm z_\theta^*(\bm x_i)$ and
\begin{align}
    \bm{H}_1:=&\nabla^{2}_{\bm{z}\bm{z}}\,\mathbb{E}_{\tilde{\bm{c}}\sim{P}_{\theta,i}}\bigl[f(\bm{x}_i,\bm{z}^*,\tilde{\bm{c}})\bigr]
    +\rho_\theta\,\nabla^{2}_{\bm{z}\bm{z}}\max_{k\in[N_{\mathrm{K}}]}\bigl\|\bm{a}_k(\bm{x}_i,\bm{z}^*)\bigr\|_{*}
    +\sum_{j\in\mathcal A}\nu_j^*\,\nabla^{2}_{\bm{z}\bm{z}}g_j(\bm{x}_i,\bm{z}^*),\nonumber\\[4pt]
    & \frac{\partial\bm{K}}{\partial\theta}=
    \begin{bmatrix}
    \displaystyle
    \underbrace{\nabla_{\theta} \mathbb{E}_{\tilde{\bm{c}}\sim{P}_{\theta,i}}
    \Bigl[\nabla_{\bm{z}}
    f\bigl(\bm{x}_i,\bm{z}^{*},\tilde{\bm{c}}\bigr)\,\Bigr]}_{:= \bm{T}_{1} \;\; \text{predicted distribution}}
    \;+\;
    \underbrace{\nabla_{\bm{z}}\max_{k\in[N_{\mathrm{K}}]}\bigl\|\bm{a}_k(\bm{x}_i,\bm{z}^*)\bigr\|_{*}\,
    \bigl(\nabla_{\theta}\rho_\theta\bigr)^{\!\top}}_{:= \bm{T}_{2} \;\;\text{calibrated radius}}
    \\[14pt]
    \bm{0}
    \end{bmatrix} \label{eq:dKdtheta-w1}.
\end{align}

In \eqref{eq:dKdtheta-w1}, $\bm T_1$ accounts for the predicted distribution (\Cref{subsec:grad-w1}), and $\bm T_2$ accounts for the calibrated radius.
During training let $n=|\mathcal B_{\mathrm{cal}}|$ and $k=\lceil(n+1)(1-\tau+\eta)\rceil$.
The radius is finite precisely when $\tau-\eta\geq 1/(n+1)$. We require this for each training batch. Otherwise the selected order statistic is the sentinel $s_{(n+1)}=+\infty$, which has no real-valued derivative.
Let $\sigma$ sort the $n$ finite scores. If the selected score is unique and the scores are differentiable, its index is locally constant \citep[Theorem~D.1]{yeh2025endtoend}.
For the additive radii in \Cref{thm:coverage,thm:coverage2}, with the correction constants fixed, this gives
\begin{align}
\label{eq:grad_quantile}
    \frac{\mathrm d\rho_\theta}{\mathrm d\theta}
    =\frac{\mathrm d s_{(k)}}{\mathrm d\theta}
    =\frac{\mathrm d}{\mathrm d\theta}\,
      s_\theta\bigl(\bm x_{\sigma(k)},\{\bm c_{\sigma(k)}^j\}_{j=1}^S\bigr).
\end{align}
For the unbounded-support $W_2^2$ radius in \Cref{app:rem_beyond_w2}, the chain rule also differentiates the transformation of $s_{(k)}$.

The computation of $\nicefrac{\mathrm{d}s_{\theta}}{\mathrm{d} \theta}$, namely the derivative of the debiased Sinkhorn divergence with respect to the predictive model's parameter $\theta$ is given in \Cref{prop:grad_sinkhorn} for $W_1$ and in \Cref{cor:grad_sinkhorn_w2} for $W_2$.
{In implementation, the lower-level problem is solved over $M$ particles drawn from $P_\theta(\cdot\mid\bm x_i)$ and differentiated with CVXPYLayers \citep{agrawal2019differentiable}; see \eqref{eq:empirical_w1_epigraph}. For differentiable particle maps this gives the gradient of the finite-particle loss evaluated in the forward pass, under the local regularity assumptions. \Cref{rem:grad_sinkhorn_other} explains the update for discrete mixture assignments. Equations \eqref{eq:dzdtheta-w1}--\eqref{eq:dKdtheta-w1} give its population counterpart.}
When the DRDFL training ends ($\theta$ is fixed), we use $\mathcal{D}_{\mathrm{cal}}$ to finally calibrate the radius of the ambiguity set $\rho_{{\theta}}$. The trained model gives a marginal coverage guarantee on the decision quality.
\begin{theorem}[Decision marginal coverage guarantee]
\label{theo1:opt-marg-cov}
Fix the distribution predictor $P_{\theta}$ trained by DRDFL and let $\rho_{ \theta}$ be obtained from the independent held-out
calibration dataset $\mathcal D_{\mathrm{cal}}$. 
Assume the robust minimum is attained. For a test point from $\mathcal{D}_{\mathrm{test}}$, under the conditions of \Cref{thm:coverage} for $p=1$, or \Cref{thm:coverage2} for $p=2$, we have
\begin{align}
\mathbb P\Bigg(
&
\mathbb E_{\bm c\sim
P_\star(\cdot\mid\bm x )}
\left[
f\bigl(
\bm x ,
\bm z_{ \theta}^*(\bm x ),
\bm c
\bigr)
\right]
\leq
\min_{\bm z:
\bm g(\bm x ,\bm z)\leq\bm 0}
\;
\sup_{\substack{
Q\in\mathcal{U}_\theta(\bm{x};\rho_\theta)}}
\mathbb E_{\tilde{\bm c}\sim Q}
\left[
f\bigl(
\bm x ,
\bm z,
\tilde{\bm c}
\bigr)
\right]
\Bigg)
\geq1-\tau.
\label{eq:decision_marginal_guarantee}
\end{align}
\end{theorem}

\noindent\textbf{Finite-particle decisions.}
The same bound holds when the DRO decision and value in \eqref{eq:decision_marginal_guarantee} are both computed with the empirical particle center. Use the same sampling rule and particle count as in calibration.
To see this, condition on the test feature and its particle center $\widehat Q$. Write $P$ for the true conditional law and $\widehat P$ for the empirical law of $S$ independent test outcomes drawn from $P$.
Convexity in the first marginal gives
\[
 W_p^p(P,\widehat Q)
 \leq \mathbb E\bigl[W_p^p(\widehat P,\widehat Q)\mid\bm x,\widehat Q\bigr].
\]
Replacing one outcome changes the empirical cost by at most $D/S$ for $p=1$ or $2D_{\mathrm{uni}}D/S$ for $p=2$, as in \Cref{prop:finite_sample_bound_w1,prop:finite_sample_bound_w2}.
Thus the same one-sided concentration argument applies with only the $S$ outcome terms. The original correction $r_{S,M}^{(p)}(\eta)$ is at least as large.
By \eqref{eq:step1} and \eqref{eq:step1_w2}, the empirical cost is at most the test score plus $\frac{\epsilon}{2}\log(SM)$.
Combining this sampling bound with the marginal rank bound gives $W_p^p(P,\widehat Q)\leq\rho_\theta$ with probability at least $1-\tau$. On this event the particle-centered robust value bounds the true expected loss of its optimizer.

\begin{remark}
\label{rem:two-cali}
The calibration batch $\mathcal B_{\mathrm{cal}}$ is sampled from
$\mathcal D_{\mathrm{tra}}$ and is used only during DRDFL training to construct the training radius $\rho_\theta$.
The held-out dataset $\mathcal D_{\mathrm{cal}}$ is not used during training.
It is used only after $\theta$ has been frozen to obtain the final deployment radius $\rho_{\theta}$.
\end{remark}

\begin{remark}[Calibration for conditional coverage]
\label{rem:post-train-cali-cond}
Since conditional coverage cannot be achieved during the end-to-end training, we propose a calibration algorithm after the end-to-end training, with a conditional coverage guarantee and as an alternative to calibration in \Cref{theo1:opt-marg-cov}. It uses $S$ observations from $P_\star(\cdot\mid\bm{x})$ at the test feature $\bm{x}$ itself. Hence it does not contradict the impossibility result cited after \Cref{thm:coverage}. See \Cref{sec:dfc}.
\end{remark}

\section{Experiments}
\label{sec:exper}

We validate our core theoretical results, namely the conformal calibration's coverages in \Cref{thm:coverage,thm:coverage2} with experiments. In addition, we evaluate the performance of our DRDFL framework with the distribution predictor as conditional normalizing flow (CNF) \citep{winkler2019learning} or Gaussian mixture density network (GMDN) \citep{bishop1994mixture} on a synthetic example and a real-world portfolio allocation problem 
against the following baselines:
\begin{enumerate}[ itemsep = 0mm, topsep = 0mm, leftmargin = 5mm]

    \item \textbf{Gen-WDRO:} CNF is trained to minimize the task regret with the lower-level as DRO. Learn the Wasserstein-1 ambiguity set's radius by a neural network parallel to the CNF \citep{xu2025genwdro};

    \item \textbf{Distributionally robust predict-then-optimize baselines (DRPtO):} GMDN or CNF is trained to minimize the prediction error, conformally calibrate the ambiguity set and the decision is made by solving a DRO problem with respect to the predicted distribution and the ambiguity;
    
    \item \textbf{Stochastic predict-then-optimize baselines (StoPtO):} GMDN or CNF is trained to minimize the prediction error and derive the decision by solving a stochastic optimization problem with respect to the predicted distribution;
    
    \item \textbf{Stochastic DFL (SDFL):} GMDN or CNF trained to minimize the task regret with the lower-level as stochastic optimization;
    
    \item \textbf{Deterministic DFL (DetDFL):} A multi-layer perceptron (MLP) is trained to minimize the task regret with the lower-level as deterministic optimization.
\end{enumerate}

Details of the baselines can be found in \Cref{subsec:baselines}. We denote the task regret as the difference between the objective value induced by the decision parametrized by the learned model parameter and the optimal objective value:
\[
  R_i := \frac{1}{S} \sum_{j=1}^S f(\bm{x}_i, \bm{z}^{*}_{\theta}, \bm{c}_i^j)
  - \min_{\bm{z}:\bm g(\bm x_i,\bm z)\leq\bm 0}
    \frac{1}{S} \sum_{j=1}^S f(\bm{x}_i, \bm{z}, \bm{c}_i^j).
\]
The comparison of all methods' results on the 2 problems can be found in \Cref{tab:results_all}.

\subsection{Coverage Validation}
\label{subsec:cov_val}

\begin{figure}[ht]
    \centering
    \captionsetup{skip=4pt}
 
    \begin{minipage}{\textwidth}
        \centering
        \captionsetup{type=figure}
        \includegraphics[width=0.48\textwidth]{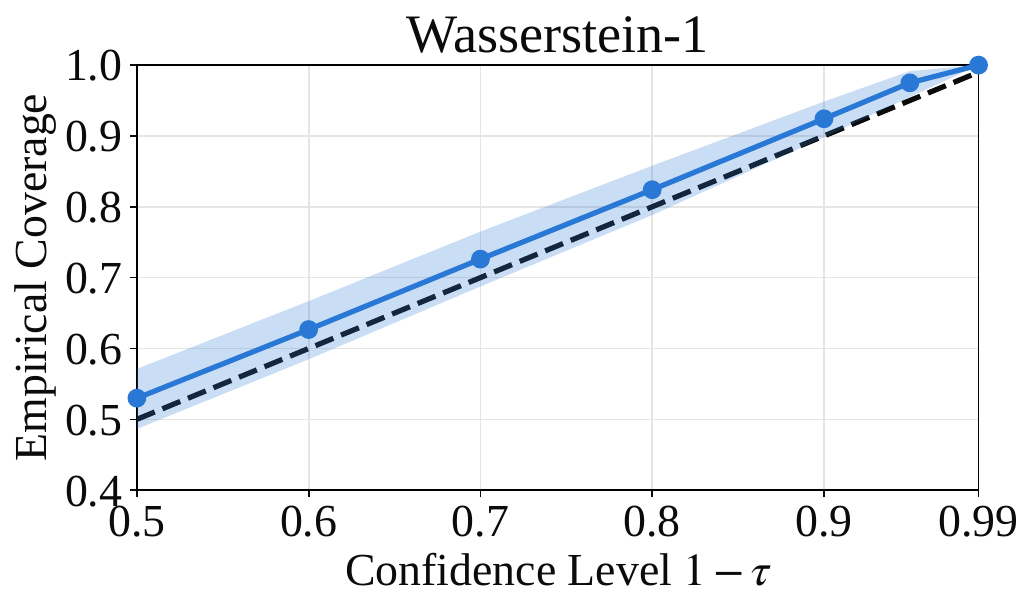}
        \hfill
        \includegraphics[width=0.48\textwidth]{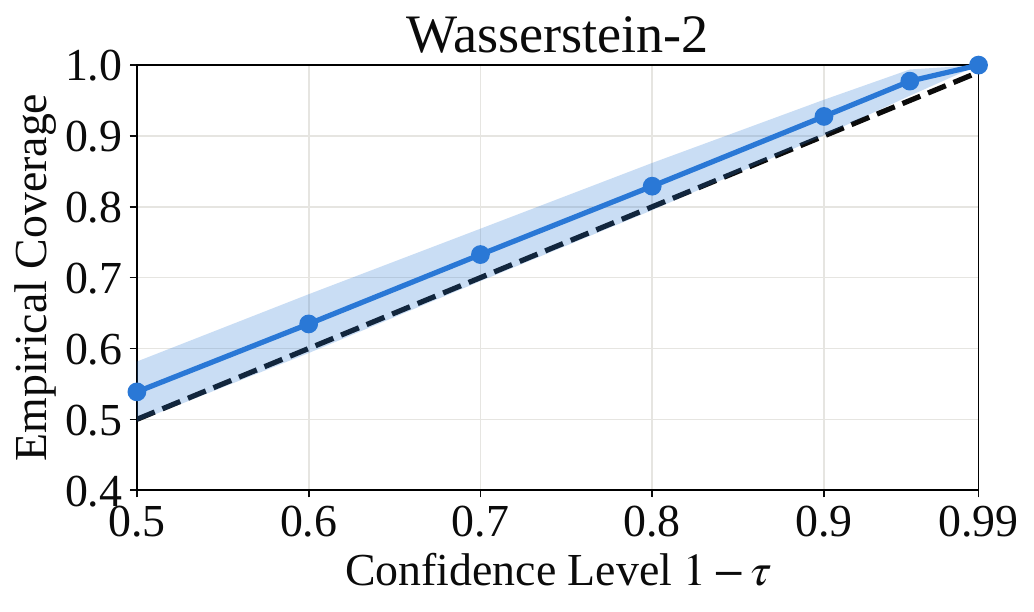}
        \caption{Empirical coverage for $W_1$ and $W_2$ for distributions with bounded supports.}
        \label{fig:cov_bounded}
    \end{minipage}
 
    \vspace{0.5em}
 
    \begin{minipage}{\textwidth}
        \centering
        \captionsetup{type=figure}
        \includegraphics[width=0.48\textwidth]{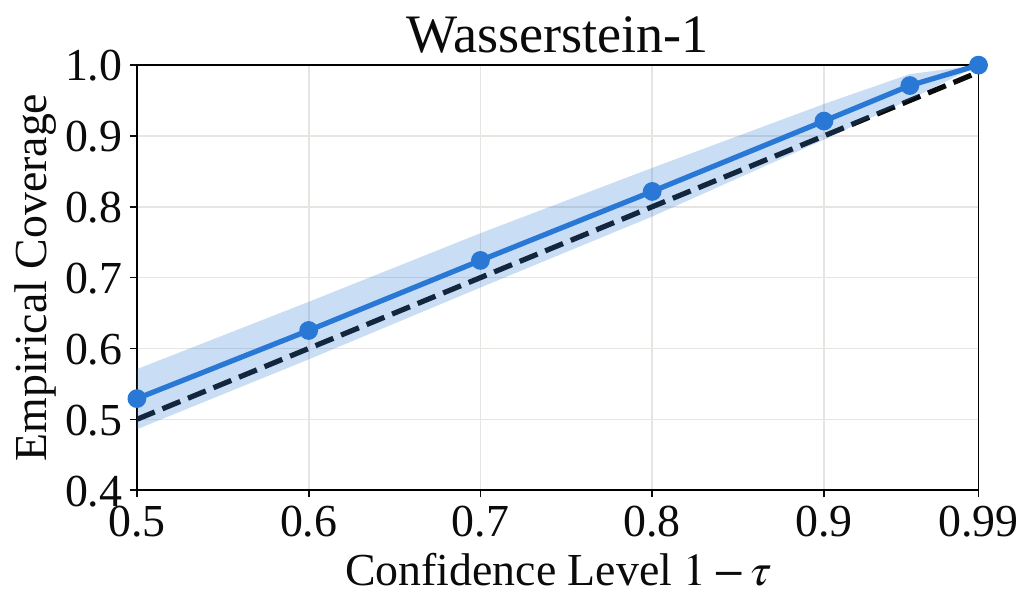}
        \hfill
        \includegraphics[width=0.48\textwidth]{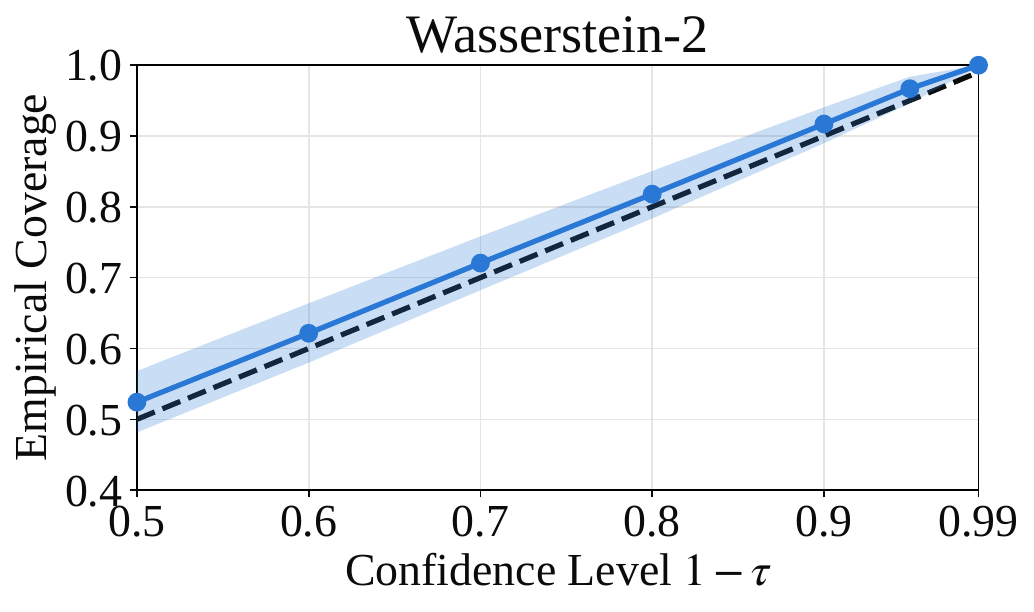}
        \caption{Empirical coverage for $W_1$ and $W_2$ for distributions with unbounded supports.}
        \label{fig:cov_unbounded}
    \end{minipage}
 
\end{figure}

We test coverage for two families with known Wasserstein distances. The uniform distribution on a ball satisfies the bounded-support assumptions of \Cref{thm:coverage,thm:coverage2}. For the Gaussian family we use the radii of \Cref{rem:bey_bounded_support,rem:bey_bounded_support_w2}, derived in \Cref{app:rem_beyond_w1,app:rem_beyond_w2}.
For each confidence level $1-\tau$, we calibrate $\rho_\theta$ separately on $2000$ independent calibration sets of $N_{\mathrm{cal}}=500$ data points with fresh shifts and samples, and average the probability that the ambiguity set contains $P_\star(\cdot\mid\bm{x}^{\mathrm{test}})$, which is the empirical coverage in \Cref{fig:cov_bounded} (bounded support) and \Cref{fig:cov_unbounded} (unbounded support).
These figures show the results for $n_c=10$ with $S=M=2000$.
The empirical coverage of the corresponding full radius $\rho_\theta$ with $\eta=0.01\tau$ (solid line) is at least $1-\tau$ (dashed line) at every confidence level, for both supports and both distances.
The shaded band shows the variability across calibration sets; it can dip below $1-\tau$ because the guarantees are marginal, i.e., averaged over calibration sets.
For details and further experiments, see \Cref{sec:det_cov_val}.
 
\subsection{Portfolio Allocation}
\label{subsec:exper_portfolio}
\begin{figure}[ht]
    \centering

    \begin{minipage}{0.38\textwidth}
        \centering
        \captionsetup{type=figure}
        \includegraphics[width=\linewidth]{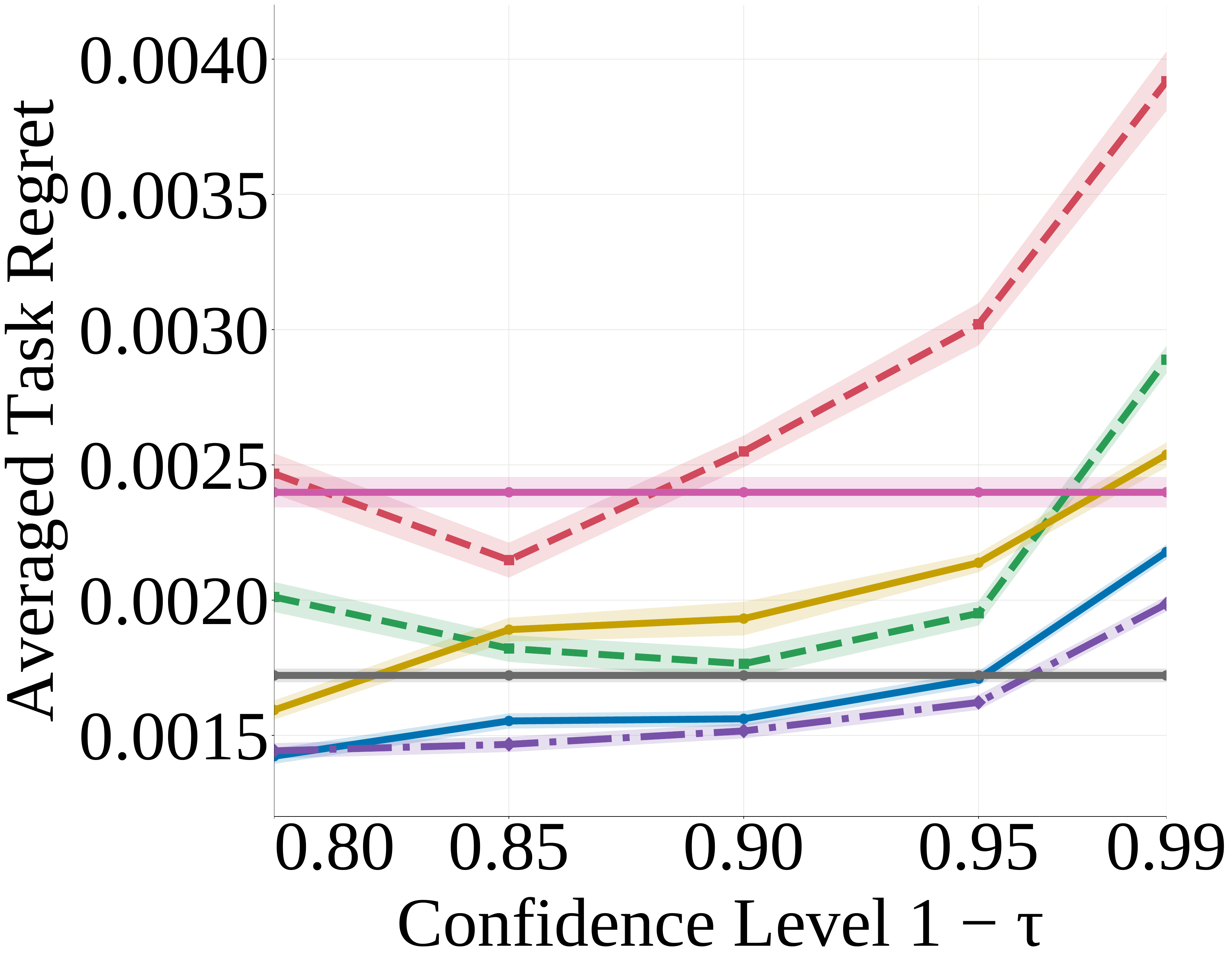}
        \caption{Synthetic example.}
        \label{fig:first}
    \end{minipage}
    \hfill
    \begin{minipage}{0.61\textwidth}
        \centering
        \captionsetup{type=figure}
        \includegraphics[width=\linewidth]{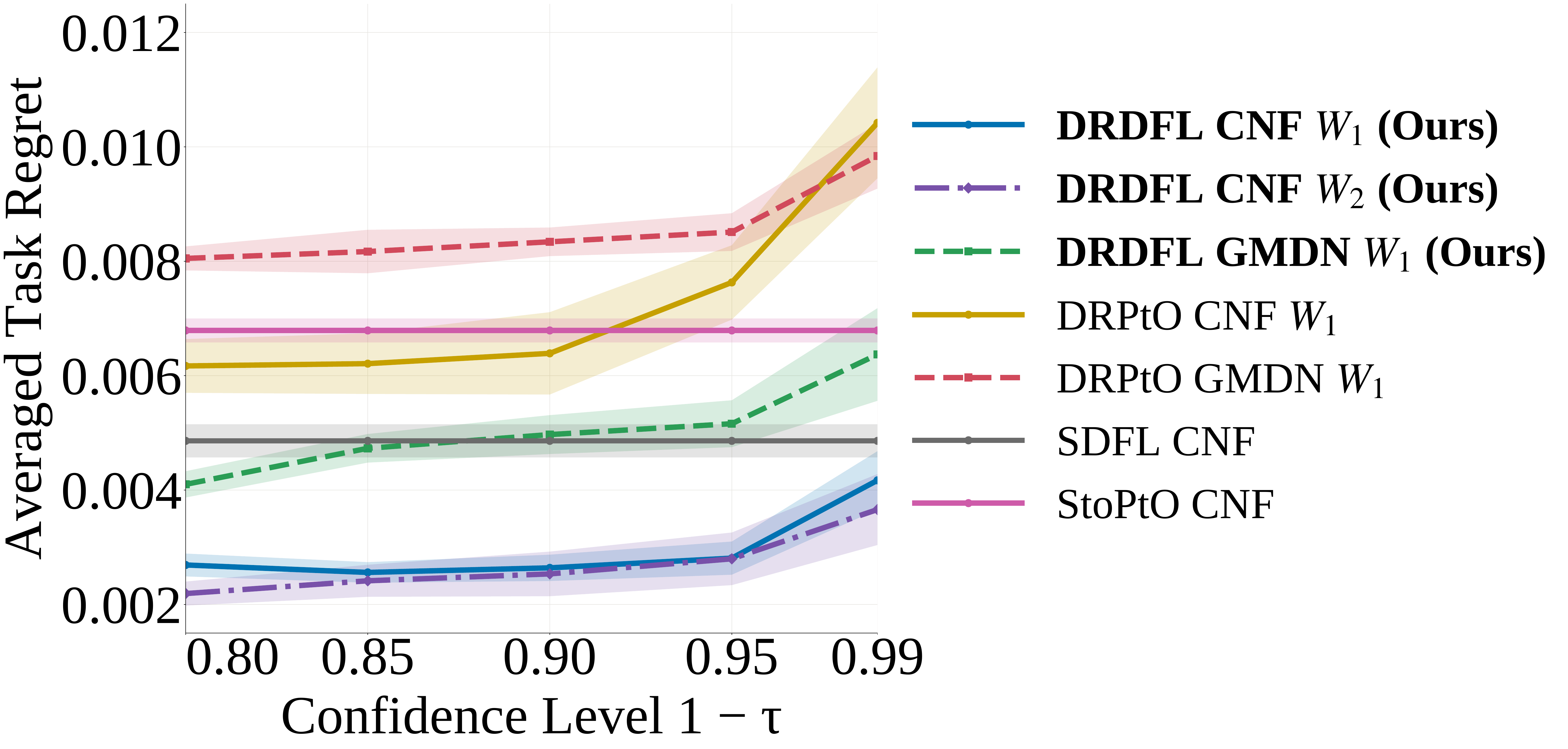}
        \caption{Real-world portfolio allocation.}
        \label{fig:second}
    \end{minipage}

\end{figure}

 {We evaluate DRDFL and baselines on synthetic and real-world data.
For the real-world data, the intraday returns $\bm c_i^1,\dots,\bm c_i^S$ need not be independent given $\bm x_i$, and the support bounds required by $r^{(p)}_{S,M}$ are unavailable, so we set $r^{(p)}_{S,M}=0$ (\Cref{subsec:det_real_port}).
Corollary~\ref{cor:realized} applies to the empirical distribution of the $S$ realized returns.
For the day immediately after calibration, the particle-centered DRO value bounds the realized average task loss with probability at least $1-\tau-\Delta_{\mathrm{mix}}$, under the stationarity, memory, and mixing assumptions of the corollary.
For i.i.d. feature--outcome tuples, the bound is $1-\tau$.}
\experimentheading{Synthetic Data.}
We use synthetic data generated by Warped K-Sinusoidal with a distribution shift between the training data points and the test data points (a Gaussian noise, $\mathcal{N}(0, 0.4)$). With such data we study a portfolio allocation problem with the objective function as $\mathbb E_{\bm{c} \sim P(\cdot | \bm{x})} [-\bm{c}^\top \bm{z}] + \beta \operatorname{CVaR}_{\alpha}^{P(\cdot | \bm{x})} (-\bm{c}^\top \bm{z})$ and the constraints are $0.99 \leq \bm{1}^\top \bm{z} \leq 1 \And \bm{z} \; \geq \; \bm{0}$. In \Cref{app:reform_mean-risk_dro} we show this objective function can be reformulated as $f$ satisfying \Cref{assum:obj_convex}. In \Cref{fig:first}, we compare the task regrets on test data of DRDFL and the baselines with different confidence levels.

\experimentheading{Real-World Data.}
We compare the performance of DRDFL and baselines on real-world portfolio allocation. The objective function and the constraints are the same as for synthetic data. We use the US stock market data offered \cite{alpaca_historical_stock_data}. We construct feature $\bm{x}_i$ using data up to day $i-1$ and $\{\bm{c}_i^j\}_{j=1}^S$ are samples from the return on day $i$ with $n_x = 50$, $n_c = 30$ and $S = 27$.
See \Cref{subsec:det_real_port} for details. The task regret comparison on test data with different confidence levels is in \Cref{fig:second}.

\subsection{Discussion of Results}

The performance of DRDFL and baselines on both tasks shows the advantage of DFL over PtO, the value of distributionally robust modeling and the necessity of conformally calibrating the ambiguity set. We discuss each point based on the experiments results below.

\suppressfloats[t]
\begin{table}[t]
\centering
\newcommand{\meanse}[2]{\makebox[2.8em][r]{#1}\,$\pm$\,\makebox[2.8em][l]{#2}}
\caption{Results of all methods. We perform each experiment with 7 random seeds and give the mean $\pm$ standard error of the task regret averaged on test data of each method.
CNF denotes conditional normalizing flow as the predictive model while GMDN denotes Gaussian mixture density network.
$W_1$ or $W_2$ denotes a $W_1$ or $W_2$ ambiguity set of the DRO. For each task, the top 2 are in bold.}
\label{tab:results_all}
\begin{tabular}{lcc}
\toprule
 & \multicolumn{2}{c}{Task regret ($\times 10^{-3}$)} \\
\cmidrule(lr){2-3}
Method & \makecell[b]{Synthetic\\example} & \makecell[b]{Real-world\\portfolio allocation} \\
\midrule
\multicolumn{3}{l}{\textit{Predict-then-Optimize}} \\
StoPtO CNF       & \meanse{2.399}{0.056} & \meanse{6.79}{0.21} \\
DRPtO GMDN $W_1$ & \meanse{2.147}{0.064} & \meanse{8.05}{0.20} \\
DRPtO CNF $W_1$  & \meanse{1.594}{0.035} & \meanse{6.17}{0.47} \\
\midrule
\multicolumn{3}{l}{\textit{Decision-Focused Learning}} \\
DetDFL           & \meanse{8.648}{0.017} & \meanse{26.19}{0.12} \\
SDFL GMDN        & \meanse{2.017}{0.041} & \meanse{6.14}{0.33} \\
SDFL CNF         & \meanse{1.721}{0.025} & \meanse{4.86}{0.29} \\
Gen-WDRO $W_1$   & \meanse{1.695}{0.038} & \meanse{4.39}{0.25} \\
\textbf{DRDFL GMDN $W_1$ (Ours)} & \meanse{1.765}{0.056} & \meanse{4.10}{0.23} \\
\textbf{DRDFL CNF $W_1$ (Ours)}  & \meanse{\textbf{1.423}}{\textbf{0.029}} & \meanse{\textbf{2.56}}{\textbf{0.18}} \\
\textbf{DRDFL CNF $W_2$ (Ours)}  & \meanse{\textbf{1.443}}{\textbf{0.028}} & \meanse{\textbf{2.19}}{\textbf{0.21}} \\
\bottomrule
\end{tabular}
\end{table}

\experimentheading{DFL vs. PtO.}
In both tasks, DFL methods outperform their PtO counterparts. Whereas PtO trains the predictive model solely to minimize prediction error, without accounting for downstream decision quality, DFL directly incorporates the task objective into end-to-end training. Moreover, methods based on distributional predictors substantially outperform DetDFL, because point predictions cannot represent the uncertainty or complex structure of the underlying conditional distribution.

\experimentheading{DRDFL vs. SDFL.}
In both tasks with distribution shifts, DRDFL outperforms SDFL, consistent with the protection offered by its conformally calibrated ambiguity set, which is the advantage of distributionally robust modeling. The shift is introduced explicitly in the synthetic experiment, while the chronological split in the portfolio experiment exposes the methods to temporal changes in returns. In contrast, SDFL performs better in the no-shift synthetic setting, as expected, since robustness may introduce unnecessary conservatism when the learned and test distributions agree.

\experimentheading{Calibrated Radius vs. Fixed Radius.}
In \Cref{fig:first,fig:second}, 
we observe that an excessively high confidence level degrades the performance of DRDFL due to large ambiguity sets. As discussed in \Cref{sec:drdfl}, this increases the regularization induced by the DRO formulation and produces more conservative decisions. Another modeling choice is to set the ambiguity set's radius as a fixed value instead of conformally calibrating it. Without prior data knowledge, this is extremely difficult and is not different from a random guess. It is easy to run into an excessively large fixed radius, which harms the task performance. The advantages of conformal calibration is that given a prescribed confidence level, the corresponding ambiguity set's radius is automatically adjusted based on the data. A large distribution shift in data results in a large radius while a small distribution shift results in a small one.

\experimentheading{Calibrated Radius vs. Learned Radius.}
Gen-WDRO \citep{xu2025genwdro} trains CNF and a neural network to predict the $W_1$ ambiguity set's radius in parallel using the same data and on the same task loss. We observe that such learned radius decreases to a very small value and makes Gen-WDRO very close to SDFL, whose performance decreases under a distribution shift. Such a learned ambiguity set is more like the training residual, rather than an appropriate capture of the distributional uncertainty. Constructing an ambiguity set to capture the distributionally uncertainty properly requires data different from training the predictor and conformal calibration is the most straightforward realization.

\experimentheading{DRDFL CNF vs. DRDFL GMDN.}
Across both tasks, DRDFL CNF outperforms DRDFL GMDN, while DRPtO CNF similarly outperforms DRPtO GMDN. This pattern is consistent with the superior predictive performance of CNF in our experiments. Compared to GMDN, CNF gives more flexible distribution shapes and has a better tail behavior, which captures more complicated distributions. This reveals that integrating a powerful distribution predictor improves the task performance of DRDFL.

\section{Conclusion}
\label{sec:concl}

We introduced DRDFL, an end-to-end framework that optimizes robust decisions through learning a conditional distribution which lies in a calibrated Wasserstein ambiguity set using differentiable Sinkhorn scores.
We proposed finite-sample marginal coverage guarantees for $W_1$ and squared $W_2$ ambiguity sets followed by an upper bound on the true conditional expected task loss.
We make DRDFL compatible with both $W_1$ and $W_2$ ambiguity sets and give coverage guarantees for both, because $W_1$ and $W_2$ DRO complement each other.
With the Euclidean ground cost, $W_1$ DRO adds a dual-norm penalty to the expected loss.
For the finite-particle portfolio problem, this gives a second-order cone program. A linear program is available when the norm, loss epigraphs, and feasible set are polyhedral.
For a finite radius and a center with finite second moment, the squared $W_2$ cost can also accommodate losses with at most quadratic growth.
The portfolio allocation experiment demonstrated the value of integrating prediction, calibration, and robust optimization in a unified framework and distributionally robust modeling.
Some future directions of DRDFL are worth exploration.
Given a trained predictive model using DRDFL and a calibrated ambiguity set, how to efficiently adapt them to new data in deployment is important. To avoid completely retrain the model or recalibrate the ambiguity set, approaches from online learning or continual learning can be investigated. Evaluating DRDFL in various applications, like energy scheduling, logistics and resource allocation can validate its power more persuasively.
These extensions can be built directly on the main technical infrastructure developed in this work.

\newpage

\section*{AI Use Statement}

We used AI tools to search related references, polish \Cref{fig:drdfl_block_diagram}, check the correctness of the proofs of our theorems and implement experiments.
All AI-assisted mathematical arguments were independently checked by
the authors. Suggested references and literature claims were verified
against the original sources, and AI-assisted manuscript text was
manually reviewed and revised. We take responsibility for this work's final
content, including text, claims, proofs, and artifacts produced with the aid of AI.

\section*{Acknowledgments}
Xuhui Zhang and Suvrit Sra acknowledge generous support from the Alexander von Humboldt Foundation. Hoomaan Maskan acknowledges support from the Science for Life Laboratory (SciLifeLab). Alp Yurtsever acknowledges support from the Wallenberg AI, Autonomous Systems, and Software Program (WASP), funded by the Knut and Alice Wallenberg Foundation.

\bibliography{iclr2027_conference,drdfl-genwdro-2025}
\bibliographystyle{icml2026} %

\newpage
\appendix
\crefalias{section}{appendix}

\tableofcontents

\newpage

\section{Empirical Task Loss Formulation under the Multiple Realizations Setting}
\label{app:emp-avg}
Let $P$ denote the joint distribution of $(\bm{x},\bm{c})$, with marginal
$P_{\bm{x}}$ and conditional distribution $P(\cdot \mid \bm{x})$. We assume that
the data are generated according to the hierarchical sampling scheme

\begin{align}
    \bm{x}_i &\overset{\mathrm{i.i.d.}}{\sim} P_{\bm{x}},
    \qquad i=1, \ldots, N_{\mathrm{tra}}, \label{eq:two-stage-sampling-1} \\
    \bm{c}_i^1, \ldots, \bm{c}_i^S \mid \bm{x}_i
    &\overset{\mathrm{i.i.d.}}{\sim}
    P(\cdot \mid \bm{x}_i),
    \qquad j=1, \ldots, S, \label{eq:two-stage-sampling-2}
\end{align}

where the pairs $\left\{ \left( \bm{x}_i, \{\bm{c}_i^j\}_{j=1}^S \right) \right\}_{i=1}^{N_{\mathrm{tra}}}$ are independent.
This sampling structure is a standard two-stage Monte Carlo construction.

Fix a decision rule $\bm z(\bm x)$ and write $\bm z=\bm z(\bm x)$ and $\bm z_i=\bm z(\bm x_i)$ below. If the rule was fitted on independent data, condition on those data throughout. For an integrable loss $f$, our target quantity is

\begin{align*}
    \mu_f := \mathbb{E}_{(\bm{x}, \bm{c}) \sim P} \left[ f(\bm{x}, \bm{z}, \bm{c}) \right].
\end{align*}

By the law of iterated expectation,

\begin{align}
\label{eq:iterated_expectation}
    \mu_f &= \mathbb{E}_{\bm{x} \sim P_{\bm{x}}} \left[ \mathbb{E}_{\bm{c} \sim P(\cdot \mid \bm{x})} [f(\bm{x}, \bm{z}, \bm{c}) \mid \bm{x}] \right].
\end{align}

Define the conditional expectation

\begin{align*}
    m_f(\bm{x}) := \mathbb{E}_{\bm{c} \sim P(\cdot \mid \bm{x})}[f(\bm{x}, \bm{z}, \bm{c})].
\end{align*}

For each observed $\bm{x}_i$, we approximate $m_f(\bm{x}_i)$ using the $S$ conditionally i.i.d.\ samples,

\begin{align*}
    \widehat{m}_f(\bm{x}_i) := \frac{1}{S}\sum_{j=1}^{S} f(\bm{x}_i, \bm{z}_i, \bm{c}_i^j).
\end{align*}

Since the inner samples are drawn from $P(\cdot \mid \bm{x}_i)$,
this estimator is conditionally unbiased:

\begin{align}
\label{eq:conditional_unbiased}
    \mathbb{E} \left[ \widehat{m}_f(\bm{x}_i)\mid \bm{x}_i \right] = m_f(\bm{x}_i).
\end{align}

We therefore approximate equation (\ref{eq:iterated_expectation}) by the two-stage empirical average

\begin{align}
\label{eq:two-stage_empirical_avg}
    \widehat\mu_f &:= \frac{1}{N_{\mathrm{tra}}} \sum_{i=1}^{N_{\mathrm{tra}}} \widehat{m}_f(\bm{x}_i) = \frac{1}{N_{\mathrm{tra}}S} \sum_{i=1}^{N_{\mathrm{tra}}} \sum_{j=1}^{S} f(\bm{x}_i, \bm{z}_i, \bm{c}_i^j).
\end{align}

Applying equation (\ref{eq:conditional_unbiased}) and the tower property gives

\begin{align*}
    \mathbb{E}[\widehat\mu_f] &= \mathbb{E}_{\bm{x} \sim P_{\bm{x}}}[m_f(\bm{x})] = \mu_f.
\end{align*}

Therefore equation (\ref{eq:two-stage_empirical_avg}) is unbiased for any finite $N_{\mathrm{tra}}$ and $S$. Moreover, if $\mathbb{E}_{P}[|f(\bm{x}, \bm{z}, \bm{c})|] < \infty$, then for any fixed $S\geq 1$, the group averages $\{\widehat{m}_f(\bm{x}_i)\}_{i=1}^{N_{\mathrm{tra}}}$ are i.i.d.\ with mean $\mu_f$. Hence, by the strong law of large numbers,

\begin{align*}
    \widehat\mu_f \xrightarrow[N_{\mathrm{tra}}\rightarrow\infty]{\mathrm{almost \; surely}}
    \mu_f.
\end{align*}

\newpage

\section{Details of Various Predictive Models}
\label{app:detail_cdm_gmdn}

\subsection{Conditional Diffusion Model}
\label{subsec:CDM}

Diffusion models generate samples by learning to reverse a fixed noising process, \citep{sohl2015deep}. Fix a horizon $T$ and a variance schedule $\beta_1,\ldots,\beta_T\in(0,1)$, and write $\alpha_t:=1-\beta_t$ and $\bar\alpha_t:=\prod_{s=1}^{t}\alpha_s$. Starting from $\bm{c}_0:=\bm{c}$, the forward process has the closed form \citep{ho2020denoising}
 
\begin{align*}
    \bm{c}_t = \sqrt{\bar\alpha_t}\,\bm{c}_0 + \sqrt{1-\bar\alpha_t}\,\bm{h},\qquad \bm{h}\sim p_{\bm{h}}=\mathcal{N}(0,\bm{I}),
\end{align*}
 
so that $\bm{c}_T$ is approximately distributed as $p_{\bm{h}}$ when $\bar\alpha_T\approx 0$. Given a feature $\bm{x}$, a CDM reverses this process by Gaussian transitions $p_\theta(\bm{c}_{t-1}\mid\bm{c}_t,\bm{x})=\mathcal{N}(\bm{c}_{t-1};\bm{\mu}_\theta(\bm{c}_t,t;\bm{x}),\sigma_t^2\bm{I})$ with a fixed variance schedule $\sigma_t^2$, typically $\sigma_t^2=\beta_t$. The mean is parameterized through a noise-prediction network $\bm{h}_\theta(\bm{c}_t,t;\bm{x})$, where $\theta$ denotes the learnable parameters. Sampling from the model is performed by drawing $\bm{h}_1,\ldots,\bm{h}_T\stackrel{\mathrm{i.i.d.}}{\sim}p_{\bm{h}}$, setting $\bm{c}_T=\bm{h}_T$ and $\bm{h}_0:=\bm{0}$, and iterating for $t=T,\ldots,1$
 
\begin{align}
\label{eq:sampling_cdm}
    \bm{c}_{t-1} = \frac{1}{\sqrt{\alpha_t}}\left(\bm{c}_t-\frac{\beta_t}{\sqrt{1-\bar\alpha_t}}\,\bm{h}_\theta(\bm{c}_t,t;\bm{x})\right)+\sigma_t\,\bm{h}_{t-1}.
\end{align}
 
The recursion (\ref{eq:sampling_cdm}) composes into a deterministic map $\bm{c}=\bm{c}_0=F_\theta(\bm{h}_{1:T};\bm{x})$ of the latent variables. We denote the resulting conditional distribution by $P_\theta(\cdot\mid\bm{x})$. For any measurable set $A$,
 
\begin{align*}
    P_\theta(A\mid\bm{x}) = \int \mathbf{1}\!\left\{F_\theta(\bm{h}_{1:T};\bm{x})\in A\right\}\prod_{t=1}^{T}p_{\bm{h}}(\bm{h}_t)\,d\bm{h}_{1:T}.
\end{align*}

To use CDM in the end-to-end training, we use the score function estimator proposed by \cite{zhao2026diffusiondfl} to avoid
backpropagation through the sampling.

\subsection{Conditional Normalizing Flow}
\label{subsec:CNF}

Normalizing flows model complex distributions by transforming a simple base
distribution through invertible mappings, \citep{rezende2015variational}. Let a latent variable $\bm{h}\in\mathbb{R}^{d_{lat}}$ follow a fixed base distribution $p_{\bm{h}}$, typically $\mathcal{N}(0,\bm{I})$. Given a feature $\bm{x}$, a conditional normalizing flow defines an invertible and differentiable transformation $\bm{z}=f_\theta(\bm{c};\bm{x})$ \citep{winkler2019learning},
where $\theta$ denotes the learnable parameters of the transformation. According to \cite{winkler2019learning} by the
change-of-variables formula, the induced conditional density is

\begin{align*}
    p_\theta(\bm{c} \mid \bm{x}) = p_{\bm{h}}\!\left(f_\theta(\bm{c};\bm{x})\right) \left| \det\frac{\partial f_\theta(\bm{c};\bm{x})}{\partial \bm{c}} \right|.
\end{align*}

Equivalently sampling from the model is performed by drawing $\bm{h} \sim p_{\bm{h}}$ and computing $\bm{c}=f_\theta^{-1}(\bm{h};\bm{x})$. We denote the resulting conditional distribution by
$P_\theta(\cdot\mid \bm{x})$. For any measurable set $A$,

\begin{align*}
    P_\theta(A\mid \bm{x}) = \int \mathbf{1}\!\left\{f_\theta^{-1}(\bm{h};\bm{x})\in A\right\} p_{\bm{h}}(\bm{h})\,d\bm{h}.
\end{align*}

The parameters $\theta$, typically neural-network weights inside the flow
transformations, are learned by maximizing the conditional log-likelihood
$\sum_i \log p_\theta(\bm{c}_i\mid \bm{x}_i)$. CNF can capture complex, high-dimensional, and potentially multimodal conditional distributions while retaining tractable likelihood evaluation and efficient sampling. Besides, the invertible and differentiable transformation of CNF fits decision-focused training very well.

\subsection{Gaussian Mixture Density Network}
\label{subsec:GMDN}

A Gaussian mixture density network models a conditional distribution as a finite mixture of Gaussian components whose parameters are produced by a neural network \citep{bishop1994mixture}. Given a feature $\bm{x}$, a GMDN with $K$ components defines the conditional density
 
\begin{align}
\label{eq:GMDN}
    p_\theta(\bm{c} \mid \bm{x}) = \sum_{k=1}^{K} \pi_k(\bm{x};\theta)\, \mathcal{N}\!\left(\bm{c};\bm{\mu}_k(\bm{x};\theta),\Sigma_k(\bm{x};\theta)\right),
\end{align}
 
where $\theta$ denotes the learnable parameters of the network. For each $\bm{x}$ the network outputs the mixture weights $\pi_k(\bm{x};\theta)\ge 0$ with $\sum_{k=1}^{K}\pi_k(\bm{x};\theta)=1$, the component means $\bm{\mu}_k(\bm{x};\theta)\in\mathbb{R}^{n_c}$ and the component covariances $\Sigma_k(\bm{x};\theta)\succ 0$, the last of these through a Cholesky factor $\bm{L}_k(\bm{x};\theta)$ so that $\Sigma_k(\bm{x};\theta)=\bm{L}_k(\bm{x};\theta)\bm{L}_k(\bm{x};\theta)^{\top}$.
 
According to \citet{dalal1983approximating}, a linear combination of Gaussian distributions is a flexible universal approximator of broad classes of densities under suitable conditions.
This ensures the representation power of a GMDN. 
Another popular choice for the probabilistic model is a conditional diffusion model \citep{sohl2015deep}. 

\newpage

\section{Proof of Exchangeability of the Data Points}
\label{app:proof_exchaneable}

Assume the same sampling schemes described in equation (\ref{eq:two-stage-sampling-1}) and (\ref{eq:two-stage-sampling-2}) in Appendix \ref{app:emp-avg}.

\begin{proposition}[Exchangeability of conditional distributions]
\label{prop:exchange_conditional_distr}
    Let $\left( \bm{x}, \bm{c} \right) \sim P$ on standard Borel spaces $\mathcal{X} \times \mathcal{C}$. $P_{\bm{x}}$ denotes the $\bm{x}$-marginal and $\bm{x}_i, \ldots, \bm{x}_N \stackrel{\mathrm{i.i.d.}}{\sim} P_{\bm{x}}$. Let $K(\bm{x}, B) := P(\bm{c} \in B |  \bm{x})$, where $B \in \mathcal{C}$ be a regular conditional distribution. Then the sequence $\left\{ \left( \bm{x}_i, K(\bm{x}_i, \cdot) \right) \right\}_{i=1}^{N}$ is exchangeable.
\end{proposition}

\begin{proof}
\label{proof:exchange_conditional_distr}
    Define $T(\bm{x}):=(\bm{x}, K(\bm{x},\cdot))$. Since $K$ is a probability kernel, $T$ is measurable and $ \bigl(\bm{x}_i, K(\bm{x}_i,\cdot)\bigr) = T(\bm{x}_i) $. Since $\bm{x}_i$ are i.i.d. and the same measurable map $T$ is applied to every $\bm{x}_i$, the random elements $T(\bm{x}_i)$ are i.i.d. Therefore, if $Q$ denotes their common distribution, then for any $N$ and any permutation $\pi$ of $\{1,\ldots,N\}$,
    \begin{align}
        \mathcal L(T(\bm{x}_1), \ldots, T(\bm{x}_N)) = Q^{\otimes N} = \mathcal L(T(\bm{x}_{\pi(1)}),\ldots,T(\bm{x}_{\pi(N)})).\nonumber
    \end{align}
    Hence $\{(\bm{x}_i, K(\bm{x}_i,\cdot))\}_{i=1}^N$ is exchangeable.
\end{proof}

\ExchangeProp*

\begin{proof}
\label{proof:exchaneable_conditional_samples}

Use the same notations and abbreviations as in \Cref{prop:exchange_conditional_distr}. Conditional on
$\{\bm{x}_i\}_{i=1}^N$, $\{\{\bm{c}_i^j\}_{j=1}^S\}_{i=1}^N$ are mutually independent. Let $W_i := \left( \bm{x}_i, \{\bm{c}_i^j\}_{j=1}^S \right)$. For measurable $A_i\subseteq\mathcal X$ and $B_i^1,\ldots,B_i^S\subseteq\mathcal C$, conditional independence implies

\begin{align}
\label{eq:prob_cond_samples}
\Pr\left( \bm{x}_i\in A_i,\, C_i^j\in B_i^j \text{ for all }i,j \right) \quad= \mathbb E\left[ \prod_{i=1}^N \mathbf 1_{\{\bm{x}_i\in A_i\}} \prod_{j=1}^S K(\bm{x}_i,B_i^j) \right].
\end{align}

Since $\bm{x}_1,\ldots,\bm{x}_N$ are independent, equation (\ref{eq:prob_cond_samples}) factorizes as  $ \prod_{i=1}^N \int_{A_i} \prod_{j=1}^S K(\bm{x},B_i^j)\,P_{\bm{x}}(d\bm{x})$. Thus $W_1,\ldots,W_N$ are independent. Moreover, each $W_i$ has the same distribution

\begin{align*}
    Q_S(d\bm{x},d\bm{c}^1,\ldots,d\bm{c}^S) = P_{\bm{x}}(d\bm{x})\prod_{j=1}^S K(\bm{x},d\bm{c}^j).
\end{align*}

Hence $W_1,W_2,\ldots$ are i.i.d. and for every permutation $\pi$ of $\{1,\ldots,N\}$, $(W_1,\ldots,W_N) \overset{d}{=} (W_{\pi(1)},\ldots,W_{\pi(N)})$. Thus the sequence is exchangeable.
\end{proof}
 {The proof uses only that the tuples $W_i$ are i.i.d. It therefore holds unchanged when, given $\bm x_i$, the samples $\bm c_i^1,\dots,\bm c_i^S$ are dependent with joint law $K_S(\bm x_i,\cdot)$, after replacing $\prod_{j=1}^S K(\bm x,\mathrm d\bm c^j)$ by $K_S(\bm x,\mathrm d\bm c^1\cdots\mathrm d\bm c^S)$. Corollaries~\ref{cor:coverage_markov} and~\ref{cor:realized} use this version.
}
\newpage

\section{Proof of the Estimation Error of \texorpdfstring{$\mathrm{SD}_{\epsilon}^1$}{SD(epsilon, 1)} for Wasserstein-1 Distance}
\label[appendix]{app:proof_estimation_sd1_w1}

\subsection{Proof of \texorpdfstring{\Cref{lem:estimation_sd1_w1}}{Lemma \ref{lem:estimation_sd1_w1}}}

\EstErrWOne*

\label[appendix]{prf:estimation_sd1_w1}
\begin{proof}
Fix $\bm{x}_i$. Since
$P_{\star,i},P_{\theta,i}\in
\mathcal{P}_{1,2}(\mathbb{R}^{n_c})$,
all Wasserstein-$1$ distances below are finite.

We first bound the difference between the Sinkhorn divergence and the
Wasserstein distance between the two empirical measures. The diagonal
coupling of $\widehat P_{\star,i}$ has zero transport cost, and its
Kullback--Leibler divergence with respect to
$\widehat P_{\star,i}\otimes\widehat P_{\star,i}$ is the Shannon
entropy of the atomic weights of $\widehat P_{\star,i}$. Since
$\widehat P_{\star,i}$ has at most $S$ distinct atoms, this entropy is
at most $\log S$. The same argument applies to
$\widehat P_{\theta,i}$, which has at most $M$ distinct atoms.
Consequently,
\begin{align}
0
&\leq
\mathrm{OT}_{\epsilon}^1
\bigl(\widehat P_{\star,i},\widehat P_{\star,i}\bigr)
\leq \epsilon\log S,
\nonumber\\
0
&\leq
\mathrm{OT}_{\epsilon}^1
\bigl(\widehat P_{\theta,i},\widehat P_{\theta,i}\bigr)
\leq \epsilon\log M.
\label{eq:app_diag}
\end{align}

Moreover, nonnegativity of the Kullback--Leibler divergence gives
\begin{equation}
W_1\bigl(\widehat P_{\star,i},\widehat P_{\theta,i}\bigr)
\leq
\mathrm{OT}_{\epsilon}^1
\bigl(\widehat P_{\star,i},\widehat P_{\theta,i}\bigr).
\label{eq:app_cross_lower}
\end{equation}
For the reverse bound, let $\pi_0$ be an optimal coupling for
$W_1(\widehat P_{\star,i},\widehat P_{\theta,i})$.
After merging repeated samples, every positive atomic weight of
$\widehat P_{\star,i}$ is at least $1/S$, and every positive atomic
weight of $\widehat P_{\theta,i}$ is at least $1/M$.
The marginal constraints therefore imply, for every pair of atoms
$(\bm u,\bm v)$,
\[
\frac{\pi_0(\{(\bm u,\bm v)\})}
     {\widehat P_{\star,i}(\{\bm u\})
      \widehat P_{\theta,i}(\{\bm v\})}
\leq
\frac{1}{
\max\!\left\{
\widehat P_{\star,i}(\{\bm u\}),
\widehat P_{\theta,i}(\{\bm v\})
\right\}}
\leq \min\{S,M\}.
\]
It follows that
\[
\KL\!\left(
\pi_0\,
\middle\|\,
\widehat P_{\star,i}\otimes\widehat P_{\theta,i}
\right)
\leq \log\min\{S,M\}.
\]
Evaluating the entropically regularized transport objective at
$\pi_0$ yields
\begin{equation}
\mathrm{OT}_{\epsilon}^1
\bigl(\widehat P_{\star,i},\widehat P_{\theta,i}\bigr)
\leq
W_1\bigl(\widehat P_{\star,i},\widehat P_{\theta,i}\bigr)
+\epsilon\log\min\{S,M\}.
\label{eq:app_cross}
\end{equation}

Using \eqref{eq:app_diag} and \eqref{eq:app_cross_lower} in the
definition of $\mathrm{SD}_{\epsilon}^1$ gives
\begin{align*}
\mathrm{SD}_{\epsilon}^1
\bigl(\widehat P_{\star,i},\widehat P_{\theta,i}\bigr)
&\geq
W_1\bigl(\widehat P_{\star,i},\widehat P_{\theta,i}\bigr)
-\frac{\epsilon}{2}\log S
-\frac{\epsilon}{2}\log M\\
&=
W_1\bigl(\widehat P_{\star,i},\widehat P_{\theta,i}\bigr)
-\frac{\epsilon}{2}\log(SM).
\end{align*}
Conversely, the two self-transport terms are nonnegative, so
\eqref{eq:app_cross} gives
\begin{align*}
\mathrm{SD}_{\epsilon}^1
\bigl(\widehat P_{\star,i},\widehat P_{\theta,i}\bigr)
&\leq
W_1\bigl(\widehat P_{\star,i},\widehat P_{\theta,i}\bigr)
+\epsilon\log\min\{S,M\}\\
&\leq
W_1\bigl(\widehat P_{\star,i},\widehat P_{\theta,i}\bigr)
+\frac{\epsilon}{2}\log(SM),
\end{align*}
where the last inequality follows from
$\min\{S,M\}\leq\sqrt{SM}$. Hence,
\begin{equation}
\left|
\mathrm{SD}_{\epsilon}^1
\bigl(\widehat P_{\star,i},\widehat P_{\theta,i}\bigr)
-
W_1\bigl(\widehat P_{\star,i},\widehat P_{\theta,i}\bigr)
\right|
\leq
\frac{\epsilon}{2}\log(SM).
\label{eq:app_two_sided}
\end{equation}

Since $W_1$ is a metric, the triangle inequality yields
\begin{align}
\Bigl|
W_1\bigl(\widehat P_{\star,i},\widehat P_{\theta,i}\bigr)
-
W_1\bigl(P_{\star,i},P_{\theta,i}\bigr)
\Bigr|
\leq
W_1\bigl(\widehat P_{\star,i},P_{\star,i}\bigr)
+
W_1\bigl(\widehat P_{\theta,i},P_{\theta,i}\bigr).
\label{eq:app_w1_quadrilateral}
\end{align}
Combining \eqref{eq:app_two_sided} and
\eqref{eq:app_w1_quadrilateral} proves
\[
\left|
\mathrm{SD}_{\epsilon}^1
\bigl(\widehat P_{\star,i},\widehat P_{\theta,i}\bigr)
-
W_1\bigl(P_{\star,i},P_{\theta,i}\bigr)
\right|
\leq
\frac{\epsilon}{2}\log(SM)
+
W_1\bigl(\widehat P_{\star,i},P_{\star,i}\bigr)
+
W_1\bigl(\widehat P_{\theta,i},P_{\theta,i}\bigr).
\]
\end{proof}

\newpage

\section{Proof of the Marginal Coverage Guarantee of using \texorpdfstring{$\mathrm{SD}_{\epsilon}^1$}{SD(epsilon, 1)} for \texorpdfstring{$W_1$}{W1}}
\label[appendix]{app:proof_finite_sample_bound_w1}

\subsection{Proof of \texorpdfstring{\Cref{prop:finite_sample_bound_w1}}{Proposition \ref{prop:finite_sample_bound_w1}}}

\ProbErrWOne*
\begin{proof}
\label[appendix]{proof:finite_sample_bound_w1}
Fix $\bm{x}_i$. The proof has three steps: a deterministic step that
removes the entropic regularization, an averaging step that relates the
empirical Wasserstein distance to the target distance, and a
concentration step that relates the empirical Wasserstein distance to
its expectation.

\paragraph{Step 1: from the nonconformity score to the plug-in distance.}
By \eqref{eq:app_two_sided},
\begin{equation}
W_1\bigl(\widehat P_{\star,i},\widehat P_{\theta,i}\bigr)
\leq
\mathrm{SD}_{\epsilon}^1
\bigl(\widehat P_{\star,i},\widehat P_{\theta,i}\bigr)
+\frac{\epsilon}{2}\log(SM).
\label{eq:step1}
\end{equation}
This inequality is deterministic. It holds for every realization of
the samples from the conditional distributions and for arbitrary
support. As a result, it consumes no failure probability.

\paragraph{Step 2: the plug-in distance dominates the target in expectation.}
By Kantorovich--Rubinstein duality
\citep[Theorem 5.10]{villani2009optimal},
\[
W_1\bigl(\widehat P_{\star,i},\widehat P_{\theta,i}\bigr)
=
\sup_{\substack{f:\,\mathrm{Lip}(f)\leq1\\f(\bm 0)=0}}
\left\{
\int f\,\mathrm{d}\widehat P_{\star,i}
-
\int f\,\mathrm{d}\widehat P_{\theta,i}
\right\}.
\]
For every such $f$,
\[
\mathbb{E}\left[
\int f\,\mathrm{d}\widehat P_{\star,i}
\right]
=
\int f\,\mathrm{d}P_{\star,i},
\qquad
\mathbb{E}\left[
\int f\,\mathrm{d}\widehat P_{\theta,i}
\right]
=
\int f\,\mathrm{d}P_{\theta,i}.
\]
Therefore, using the fact that the expectation of a supremum is at
least the supremum of the expectations gives
\begin{align}
\mathbb{E}\left[
W_1\bigl(\widehat P_{\star,i},\widehat P_{\theta,i}\bigr)
\right]
&\geq
\sup_{\substack{f:\,\mathrm{Lip}(f)\leq1\\f(\bm 0)=0}}
\left\{
\int f\,\mathrm{d}P_{\star,i}
-
\int f\,\mathrm{d}P_{\theta,i}
\right\}
\nonumber\\
&=
W_1\bigl(P_{\star,i},P_{\theta,i}\bigr).
\label{eq:step2}
\end{align}
This is again a sure inequality with no additive slack.

\paragraph{Step 3: concentration of the plug-in distance.}
View
$W_1(\widehat P_{\star,i},\widehat P_{\theta,i})$
as a function of the $S+M$ independent random vectors
\[
\bigl(
\bm c_i^1,\ldots,\bm c_i^S,
\tilde{\bm c}_i^1,\ldots,\tilde{\bm c}_i^M
\bigr).
\]
Replacing a single sample $\bm c_i^j$ by
$\bm c_i'\in\mathcal C_i$ produces an empirical measure
$\widehat P_{\star,i}'$ satisfying
\[
W_1\bigl(\widehat P_{\star,i},\widehat P_{\star,i}'\bigr)
\leq
\frac{1}{S}\|\bm c_i^j-\bm c_i'\|_2
\leq \frac{D}{S}.
\]
The triangle inequality for $W_1$ therefore gives
\[
\left|
W_1\bigl(\widehat P_{\star,i},\widehat P_{\theta,i}\bigr)
-
W_1\bigl(\widehat P_{\star,i}',\widehat P_{\theta,i}\bigr)
\right|
\leq \frac{D}{S}.
\]
The same argument shows that replacing one generated sample
$\tilde{\bm c}_i^j$ changes
$W_1(\widehat P_{\star,i},\widehat P_{\theta,i})$
by at most $\widehat D/M$.

McDiarmid's inequality \citep{mcdiarmid1989method} consequently gives,
for every $t>0$,
\begin{align*}
&\mathbb{P}\left(
\mathbb{E}\left[
W_1\bigl(\widehat P_{\star,i},\widehat P_{\theta,i}\bigr)
\right]
-
W_1\bigl(\widehat P_{\star,i},\widehat P_{\theta,i}\bigr)
\geq t
\right)\\
&\qquad\leq
\exp\left(
-\frac{2t^2}
{S(D/S)^2+M(\widehat D/M)^2}
\right)
=
\exp\left(
-\frac{2t^2}
{D^2/S+\widehat D^2/M}
\right).
\end{align*}
Setting the right-hand side equal to $\eta$ shows that, with
probability at least $1-\eta$,
\begin{equation}
\mathbb{E}\left[
W_1\bigl(\widehat P_{\star,i},\widehat P_{\theta,i}\bigr)
\right]
\leq
W_1\bigl(\widehat P_{\star,i},\widehat P_{\theta,i}\bigr)
+r_{S,M}^{(1)}(\eta).
\label{eq:step3}
\end{equation}

\paragraph{Conclusion.}
Combining \eqref{eq:step2}, \eqref{eq:step3}, and
\eqref{eq:step1} shows that, with probability at least $1-\eta$,
\begin{align*}
W_1\bigl(P_{\star,i},P_{\theta,i}\bigr)
&\leq
\mathbb{E}\left[
W_1\bigl(\widehat P_{\star,i},\widehat P_{\theta,i}\bigr)
\right]\\
&\leq
W_1\bigl(\widehat P_{\star,i},\widehat P_{\theta,i}\bigr)
+r_{S,M}^{(1)}(\eta)\\
&\leq
\mathrm{SD}_{\epsilon}^1
\bigl(\widehat P_{\star,i},\widehat P_{\theta,i}\bigr)
+\frac{\epsilon}{2}\log(SM)
+r_{S,M}^{(1)}(\eta),
\end{align*}
which proves \eqref{eq:finite_sample_bound_w1}.
\end{proof}

\subsection{Explanation of \texorpdfstring{\Cref{rem:bey_bounded_support}}{Remark \ref{rem:bey_bounded_support}}}
\label[appendix]{app:rem_beyond_w1}

Step 3 in the proof of \Cref{prop:finite_sample_bound_w1} is the only
place where boundedness is used. Suppose that, uniformly in $i$,
$P_{\star,i}$ and $P_{\theta,i}$ satisfy the quadratic
transport-entropy inequalities $T_2(\nu_P^2)$ and
$T_2(\nu_\theta^2)$, respectively, for some
$\nu_P,\nu_\theta>0$.

A probability measure $\mu$ satisfies $T_2(\nu^2)$ if
\[
W_2(\gamma,\mu)
\leq
\nu\sqrt{2\KL(\gamma\|\mu)}
\qquad
\text{for every }\gamma\ll\mu.
\]
Transport-entropy inequalities are stable under Lipschitz
pushforwards. Hence, after scaling the observed samples by
$1/\nu_P$ and the generated samples by $1/\nu_\theta$, every factor
satisfies $T_2(1)$. Tensorization then implies that the joint law of
the scaled sample configuration satisfies $T_2(1)$ with respect to
the product Euclidean norm \citep{villani2009optimal}.

Consider two sample configurations and the corresponding empirical
measures
$\widehat P_{\star,i},\widehat P_{\theta,i}$ and
$\widehat P_{\star,i}',\widehat P_{\theta,i}'$.
The triangle inequality and the coupling that matches samples with
the same indices give
\begin{align*}
&
\left|
W_1\bigl(\widehat P_{\star,i},\widehat P_{\theta,i}\bigr)
-
W_1\bigl(\widehat P_{\star,i}',\widehat P_{\theta,i}'\bigr)
\right|\\
&\quad\leq
W_1\bigl(\widehat P_{\star,i},\widehat P_{\star,i}'\bigr)
+
W_1\bigl(\widehat P_{\theta,i},\widehat P_{\theta,i}'\bigr)\\
&\quad\leq
\frac{1}{S}
\sum_{j=1}^{S}
\|\bm c_i^j-\bm c_i^{\prime j}\|_2
+
\frac{1}{M}
\sum_{j=1}^{M}
\|\tilde{\bm c}_i^j-\tilde{\bm c}_i^{\prime j}\|_2\\
&\quad\leq
\sqrt{
\frac{\nu_P^2}{S}
+
\frac{\nu_\theta^2}{M}
}
\left(
\sum_{j=1}^{S}
\left\|
\frac{\bm c_i^j-\bm c_i^{\prime j}}{\nu_P}
\right\|_2^2
+
\sum_{j=1}^{M}
\left\|
\frac{\tilde{\bm c}_i^j-\tilde{\bm c}_i^{\prime j}}
{\nu_\theta}
\right\|_2^2
\right)^{1/2},
\end{align*}
where the last inequality follows by applying the Cauchy--Schwarz
inequality within each sample block and then across the two blocks.
Thus, as a function of the scaled sample configuration,
$W_1(\widehat P_{\star,i},\widehat P_{\theta,i})$ is Lipschitz with
constant
\[
\sqrt{
\frac{\nu_P^2}{S}
+
\frac{\nu_\theta^2}{M}
}.
\]

The concentration inequality implied by $T_2(1)$ therefore gives
\begin{align*}
\mathbb{P}\Bigg(
&
\mathbb{E}\left[
W_1\bigl(\widehat P_{\star,i},\widehat P_{\theta,i}\bigr)
\right]
-
W_1\bigl(\widehat P_{\star,i},\widehat P_{\theta,i}\bigr)
\geq t
\Bigg)\leq
\exp\left(
-\frac{t^2}
{2\left(\nu_P^2/S+\nu_\theta^2/M\right)}
\right).
\end{align*}
Setting the right-hand side equal to $\eta$ gives
\[
t
=
\sqrt{
2\left(
\frac{\nu_P^2}{S}
+
\frac{\nu_\theta^2}{M}
\right)
\log(1/\eta)
}.
\]
Replacing $r_{S,M}^{(1)}(\eta)$ by this quantity in
\Cref{prop:finite_sample_bound_w1} and \Cref{thm:coverage} gives the
unbounded-support extension stated in
\Cref{rem:bey_bounded_support}.

Algebraically, substituting $\nu_P=D/2$ and
$\nu_\theta=\widehat D/2$ into this expression recovers
$r_{S,M}^{(1)}(\eta)$.

\newpage

\subsection{Proof of \texorpdfstring{\Cref{thm:coverage}}{Theorem \ref{thm:coverage}}}
\label[appendix]{app:proof_coverage}

\MargCovWOne*

\begin{proof}

Since $P_\theta$ is fixed independently of the calibration data, the
mapping from each augmented data point
\[
\left(
\bm{x}_i,
\{\bm{c}_i^j\}_{j=1}^{S},
\{\tilde{\bm{c}}_i^j\}_{j=1}^{M}
\right)
\]
to its Sinkhorn nonconformity score is fixed and measurable.
By \Cref{prop:exchange_conditional_samples}, the data points
$(\bm{x}_i,\{\bm{c}_i^j\}_{j=1}^{S})$ are exchangeable. Moreover, the
samples $\{\tilde{\bm{c}}_i^j\}_{j=1}^{M}$ are generated independently
across data points from the same fixed predictor $P_\theta$, with the
same number $M$ of samples for every point. Hence, the
$N_{\mathrm{cal}}+1$ augmented data points, consisting of the
$N_{\mathrm{cal}}$ calibration points and one test point, are
exchangeable.

Let $s_{\mathrm{test}}$ denote the Sinkhorn nonconformity score of the
test point, constructed in the same way as the calibration scores
$s_1,\ldots,s_{N_{\mathrm{cal}}}$. The empirical measures used to
define $s_{\mathrm{test}}$ are introduced only for the proof and are
not required at deployment. The scores
\[
s_1,\ldots,s_{N_{\mathrm{cal}}},s_{\mathrm{test}}
\]
are therefore exchangeable.

\paragraph{The rank event.}
With ties broken uniformly at random, exchangeability makes the rank
of $s_{\mathrm{test}}$ among the $N_{\mathrm{cal}}+1$ scores uniform
on $\{1,\ldots,N_{\mathrm{cal}}+1\}$. Therefore,
$s_{\mathrm{test}}$ is at most the $k$-th smallest of all
$N_{\mathrm{cal}}+1$ scores with probability at least
\[
\frac{k}{N_{\mathrm{cal}}+1}
\geq 1-(\tau-\eta).
\]
Removing the test score cannot decrease the $k$-th order statistic,
where $s_{(N_{\mathrm{cal}}+1)}=+\infty$ by convention. Consequently,
\begin{equation}
\mathbb{P}\left(
s_{\mathrm{test}}\leq s_{(k)}
\right)
\geq 1-(\tau-\eta).
\label{eq:coverage_rank_event_w1}
\end{equation}
No continuity of the score distribution is required.

\paragraph{The sampling event.}
Applying \Cref{prop:finite_sample_bound_w1} at the test point gives
\begin{equation}
\mathbb{P}\left(
W_1\!\left(
P_\star(\cdot\mid\bm{x}^{\mathrm{test}}),
P_\theta(\cdot\mid\bm{x}^{\mathrm{test}})
\right)
\leq
s_{\mathrm{test}}
+\frac{\epsilon}{2}\log(SM)
+r_{S,M}^{(1)}(\eta)
\right)
\geq 1-\eta.
\label{eq:coverage_sampling_event_w1}
\end{equation}

\paragraph{Composition.}
On the intersection of the events in
\eqref{eq:coverage_rank_event_w1} and
\eqref{eq:coverage_sampling_event_w1},
\begin{align*}
W_1\!\left(
P_\star(\cdot\mid\bm{x}^{\mathrm{test}}),
P_\theta(\cdot\mid\bm{x}^{\mathrm{test}})
\right)
&\leq
s_{\mathrm{test}}
+\frac{\epsilon}{2}\log(SM)
+r_{S,M}^{(1)}(\eta)\\
&\leq
s_{(k)}
+\frac{\epsilon}{2}\log(SM)
+r_{S,M}^{(1)}(\eta)\\
&=
\rho_\theta.
\end{align*}
The union bound therefore yields
\begin{align*}
&\mathbb{P}\left(
W_1\!\left(
P_\star(\cdot\mid\bm{x}^{\mathrm{test}}),
P_\theta(\cdot\mid\bm{x}^{\mathrm{test}})
\right)
\leq\rho_\theta
\right)\\
&\qquad\geq
1-(\tau-\eta)-\eta
=
1-\tau,
\end{align*}
which proves \eqref{eq:coverage_w1}. No independence between the rank
event and the sampling event is required.

The event in \eqref{eq:coverage_w1} states precisely that
\[
P_\star(\cdot\mid\bm{x}^{\mathrm{test}})
\in
\left\{
Q:
W_1\!\left(
Q,
P_\theta(\cdot\mid\bm{x}^{\mathrm{test}})
\right)
\leq\rho_\theta
\right\},
\]
which is the Wasserstein ambiguity set in
\eqref{eq:blo-drdfl} with radius $\rho_\theta$.
\end{proof}

\newpage

\newpage

\section{Proof of the Estimation Error of \texorpdfstring{$\mathrm{SD}_{\epsilon}^2$}{SD(epsilon, 2)} for Squared Wasserstein-2 Distance}
\label[appendix]{app:proof_estimation_sd2_w2}

\begin{restatable}[Estimation error for $W_2^2$]{lemma}{EstErrWTwo}
\label{lem:estimation_sd2_w2}
For each $\bm{x}_i$, define
\(
\delta_i
:=
W_2\bigl(\widehat P_{\star,i},P_{\star,i}\bigr)
+
W_2\bigl(\widehat P_{\theta,i},P_{\theta,i}\bigr).
\)
Then,
\begin{align}\label{eq:sinkhorn_convergence_w2}
\left|
\mathrm{SD}_{\epsilon}^2
\bigl(\widehat P_{\star,i},\widehat P_{\theta,i}\bigr)
-
W_2^2\bigl(P_{\star,i},P_{\theta,i}\bigr)
\right|\leq
\frac{\epsilon}{2}\log(SM)
+
2\delta_i W_2\bigl(P_{\star,i},P_{\theta,i}\bigr)
+
\delta_i^2.
\end{align}
\end{restatable}

\begin{proof}
Fix $\bm{x}_i$. Since
$P_{\star,i},P_{\theta,i}\in
\mathcal P_{1,2}(\mathbb R^{n_c})$,
all Wasserstein-$2$ distances below are finite.

The arguments used in the proof of
\Cref{lem:estimation_sd1_w1} depend only on the nonnegativity of the
transport cost, its vanishing on the diagonal, and the marginal
constraints on the transport plans. They therefore apply to the
quadratic cost and give
\begin{align}
0
&\leq
\mathrm{OT}_{\epsilon}^2
\bigl(\widehat P_{\star,i},\widehat P_{\star,i}\bigr)
\leq \epsilon\log S,
\nonumber\\
0
&\leq
\mathrm{OT}_{\epsilon}^2
\bigl(\widehat P_{\theta,i},\widehat P_{\theta,i}\bigr)
\leq \epsilon\log M,
\label{eq:app_diag_w2}
\end{align}
and
\begin{align}
W_2^2\bigl(\widehat P_{\star,i},\widehat P_{\theta,i}\bigr)
&\leq
\mathrm{OT}_{\epsilon}^2
\bigl(\widehat P_{\star,i},\widehat P_{\theta,i}\bigr)
\nonumber\\
&\leq
W_2^2\bigl(\widehat P_{\star,i},\widehat P_{\theta,i}\bigr)
+\epsilon\log\min\{S,M\}.
\label{eq:app_cross_w2}
\end{align}

Using \eqref{eq:app_diag_w2} and the lower bound in
\eqref{eq:app_cross_w2} in the definition of the Sinkhorn divergence
gives
\begin{align*}
\mathrm{SD}_{\epsilon}^2
\bigl(\widehat P_{\star,i},\widehat P_{\theta,i}\bigr)
&\geq
W_2^2\bigl(\widehat P_{\star,i},\widehat P_{\theta,i}\bigr)
-\frac{\epsilon}{2}\log S
-\frac{\epsilon}{2}\log M\\
&=
W_2^2\bigl(\widehat P_{\star,i},\widehat P_{\theta,i}\bigr)
-\frac{\epsilon}{2}\log(SM).
\end{align*}
Conversely, the two self-transport terms are nonnegative, so the
upper bound in \eqref{eq:app_cross_w2} gives
\begin{align*}
\mathrm{SD}_{\epsilon}^2
\bigl(\widehat P_{\star,i},\widehat P_{\theta,i}\bigr)
&\leq
W_2^2\bigl(\widehat P_{\star,i},\widehat P_{\theta,i}\bigr)
+\epsilon\log\min\{S,M\}\\
&\leq
W_2^2\bigl(\widehat P_{\star,i},\widehat P_{\theta,i}\bigr)
+\frac{\epsilon}{2}\log(SM).
\end{align*}
Thus,
\begin{equation}
\left|
\mathrm{SD}_{\epsilon}^2
\bigl(\widehat P_{\star,i},\widehat P_{\theta,i}\bigr)
-
W_2^2\bigl(\widehat P_{\star,i},\widehat P_{\theta,i}\bigr)
\right|
\leq
\frac{\epsilon}{2}\log(SM).
\label{eq:app_two_sided_w2}
\end{equation}

Since $W_2$ is a metric, the quadrilateral inequality yields
\begin{align}
&
\left|
W_2\bigl(\widehat P_{\star,i},\widehat P_{\theta,i}\bigr)
-
W_2\bigl(P_{\star,i},P_{\theta,i}\bigr)
\right|
\nonumber\\
&\qquad\leq
W_2\bigl(\widehat P_{\star,i},P_{\star,i}\bigr)
+
W_2\bigl(\widehat P_{\theta,i},P_{\theta,i}\bigr)
=
\delta_i.
\label{eq:app_w2_quadrilateral}
\end{align}
It follows that
\[
W_2\bigl(\widehat P_{\star,i},\widehat P_{\theta,i}\bigr)
+
W_2\bigl(P_{\star,i},P_{\theta,i}\bigr)
\leq
2W_2\bigl(P_{\star,i},P_{\theta,i}\bigr)+\delta_i.
\]
Consequently,
\begin{align*}
&
\left|
W_2^2\bigl(\widehat P_{\star,i},\widehat P_{\theta,i}\bigr)
-
W_2^2\bigl(P_{\star,i},P_{\theta,i}\bigr)
\right|\leq
\delta_i
\left(
2W_2\bigl(P_{\star,i},P_{\theta,i}\bigr)+\delta_i
\right)=
2\delta_i W_2\bigl(P_{\star,i},P_{\theta,i}\bigr)
+\delta_i^2.
\end{align*}
Combining this inequality with \eqref{eq:app_two_sided_w2} proves
\eqref{eq:sinkhorn_convergence_w2}.
\end{proof}

The entropic correction in \eqref{eq:sinkhorn_convergence_w2} is the
same as for Wasserstein-$1$ and vanishes as $\epsilon\to0$, whereas
the sampling error is amplified by the size of the quantity being
estimated.

\begin{remark}[Unsquared form]
\label{rem:unsquared_w2}
Since
$e^{-\|\bm p-\bm q\|_2^2/\epsilon}$
is a Gaussian positive-definite kernel,
$\mathrm{SD}_{\epsilon}^2\geq0$
\citep{feydy2019interpolating}. Therefore,
\begin{align*}
&
\left|
\sqrt{
\mathrm{SD}_{\epsilon}^2
\bigl(\widehat P_{\star,i},\widehat P_{\theta,i}\bigr)
}
-
W_2\bigl(P_{\star,i},P_{\theta,i}\bigr)
\right|\leq
\sqrt{
\frac{\epsilon}{2}\log(SM)
+
2\delta_iW_2\bigl(P_{\star,i},P_{\theta,i}\bigr)
+
\delta_i^2
}.
\end{align*}
If $W_2(P_{\star,i},P_{\theta,i})>0$, we also have
\begin{align*}
\left|
\sqrt{
\mathrm{SD}_{\epsilon}^2
\bigl(\widehat P_{\star,i},\widehat P_{\theta,i}\bigr)
}
-
W_2\bigl(P_{\star,i},P_{\theta,i}\bigr)
\right|\leq
\frac{
\frac{\epsilon}{2}\log(SM)
+
2\delta_iW_2\bigl(P_{\star,i},P_{\theta,i}\bigr)
+
\delta_i^2
}{
W_2\bigl(P_{\star,i},P_{\theta,i}\bigr)
}.
\end{align*}
These bounds follow from
$|\sqrt{u}-\sqrt{v}|\leq\sqrt{|u-v|}$ and
\[
|\sqrt{u}-\sqrt{v}|
=
\frac{|u-v|}{\sqrt{u}+\sqrt{v}}
\leq
\frac{|u-v|}{\sqrt{v}},
\qquad u,v\geq0.
\]
\end{remark}

\newpage

\section{Proof of the Marginal Coverage Guarantee of using \texorpdfstring{$\mathrm{SD}_{\epsilon}^2$}{SD(epsilon, 2)} for \texorpdfstring{$W_2^2$}{W2 squared}}
\label[appendix]{app:proof_finite_sample_bound_w2}

We condition on the training data used to obtain the fixed predictor
$P_\theta$. We first establish the probabilistic error bound for
$\mathrm{SD}_{\epsilon}^2$ and then use it to prove the marginal
coverage guarantee.

\begin{restatable}[Probabilistic error bound for $W_2^2$]{proposition}{ProbErrWTwo}
\label{prop:finite_sample_bound_w2}
Assume that, for every $i$, $P_{\star,i}$ is supported on a set
$\mathcal C_i\subseteq\mathbb R^{n_c}$ of diameter at most $D$,
$P_{\theta,i}$ is supported on a set of diameter at most $\widehat D$,
and
\(
\operatorname{diam}\bigl(
\mathcal C_i\cup\operatorname{supp}P_{\theta,i}
\bigr)
\leq D_{\mathrm{uni}}.
\)
Then, for every $\eta\in(0,1)$,
\begin{align}
\mathbb P\Big(
W_2^2\bigl(P_{\star,i},P_{\theta,i}\bigr)
&\leq
\mathrm{SD}_{\epsilon}^2
\bigl(\widehat P_{\star,i},\widehat P_{\theta,i}\bigr)
+\frac{\epsilon}{2}\log(SM)
+r_{S,M}^{(2)}(\eta)
\Big)
\geq 1-\eta,
\label{eq:finite_sample_bound_w2}
\end{align}
where
\(
r_{S,M}^{(2)}(\eta)
:=
2D_{\mathrm{uni}}\,r_{S,M}^{(1)}(\eta).
\)
The deterministic correction $\frac{\epsilon}{2}\log(SM)$ may be
replaced by the sharper data-dependent correction
\[
\frac{1}{2}
\mathrm{OT}_{\epsilon}^2
\bigl(\widehat P_{\star,i},\widehat P_{\star,i}\bigr)
+
\frac{1}{2}
\mathrm{OT}_{\epsilon}^2
\bigl(\widehat P_{\theta,i},\widehat P_{\theta,i}\bigr).
\]
\end{restatable}

\begin{proof}
Fix $\bm{x}_i$. The proof has three steps.

\paragraph{Step 1: from the nonconformity score to the plug-in distance.}
Nonnegativity of the relative entropy implies
\begin{align}
W_2^2\bigl(\widehat P_{\star,i},\widehat P_{\theta,i}\bigr)
&\leq
\mathrm{OT}_{\epsilon}^2
\bigl(\widehat P_{\star,i},\widehat P_{\theta,i}\bigr)
\nonumber\\
&=
\mathrm{SD}_{\epsilon}^2
\bigl(\widehat P_{\star,i},\widehat P_{\theta,i}\bigr)
+
\frac{1}{2}
\mathrm{OT}_{\epsilon}^2
\bigl(\widehat P_{\star,i},\widehat P_{\star,i}\bigr)+
\frac{1}{2}
\mathrm{OT}_{\epsilon}^2
\bigl(\widehat P_{\theta,i},\widehat P_{\theta,i}\bigr)
\nonumber\\
&\leq
\mathrm{SD}_{\epsilon}^2
\bigl(\widehat P_{\star,i},\widehat P_{\theta,i}\bigr)
+\frac{\epsilon}{2}\log(SM),
\label{eq:step1_w2}
\end{align}
where the last inequality follows from
\eqref{eq:app_diag_w2}. This bound is deterministic and therefore
consumes no failure probability.

\paragraph{Step 2: the plug-in distance dominates the target in expectation.}
The squared Wasserstein distance is jointly convex in its two
arguments. Since
\[
\mathbb E[\widehat P_{\star,i}]=P_{\star,i},
\qquad
\mathbb E[\widehat P_{\theta,i}]=P_{\theta,i},
\]
joint convexity gives
\begin{equation}
W_2^2\bigl(P_{\star,i},P_{\theta,i}\bigr)
\leq
\mathbb E\left[
W_2^2\bigl(\widehat P_{\star,i},\widehat P_{\theta,i}\bigr)
\right].
\label{eq:step2_w2}
\end{equation}

\paragraph{Step 3: concentration of the plug-in distance.}
Replacing one sample $\bm c_i^j$ by
$\bm c_i'\in\mathcal C_i$ produces an empirical measure
$\widehat P_{\star,i}'$. Rerouting the mass $1/S$ transported from
$\bm c_i^j$ so that it instead departs from $\bm c_i'$ and then
exchanging the two sample configurations gives
\begin{align*}
\left|
W_2^2\bigl(\widehat P_{\star,i},\widehat P_{\theta,i}\bigr)
-
W_2^2\bigl(\widehat P_{\star,i}',\widehat P_{\theta,i}\bigr)
\right|
&\leq
\frac{1}{S}
\sup_{\bm v\in\operatorname{supp}P_{\theta,i}}
\left|
\|\bm c_i'-\bm v\|_2^2
-
\|\bm c_i^j-\bm v\|_2^2
\right|\\
&\leq
\frac{2D_{\mathrm{uni}}D}{S}.
\end{align*}
The same argument shows that replacing one generated sample changes
$W_2^2(\widehat P_{\star,i},\widehat P_{\theta,i})$ by at most
$2D_{\mathrm{uni}}\widehat D/M$.

McDiarmid's inequality therefore gives, for every $t>0$,
\begin{align*}
&\mathbb P\left(
\mathbb E\left[
W_2^2\bigl(\widehat P_{\star,i},\widehat P_{\theta,i}\bigr)
\right]
-
W_2^2\bigl(\widehat P_{\star,i},\widehat P_{\theta,i}\bigr)
\geq t
\right)\leq
\exp\left(
-\frac{2t^2}{
4D_{\mathrm{uni}}^2
\left(D^2/S+\widehat D^2/M\right)}
\right).
\end{align*}
Setting the right-hand side equal to $\eta$ shows that, with
probability at least $1-\eta$,
\begin{align}
\mathbb E\left[
W_2^2\bigl(\widehat P_{\star,i},\widehat P_{\theta,i}\bigr)
\right]
\leq
W_2^2\bigl(\widehat P_{\star,i},\widehat P_{\theta,i}\bigr)
+r_{S,M}^{(2)}(\eta).
\label{eq:step3_w2}
\end{align}

\paragraph{Conclusion.}
Combining \eqref{eq:step2_w2}, \eqref{eq:step3_w2}, and
\eqref{eq:step1_w2} shows that, with probability at least $1-\eta$,
\begin{align*}
W_2^2\bigl(P_{\star,i},P_{\theta,i}\bigr)
&\leq
\mathbb E\left[
W_2^2\bigl(\widehat P_{\star,i},\widehat P_{\theta,i}\bigr)
\right]\\
&\leq
W_2^2\bigl(\widehat P_{\star,i},\widehat P_{\theta,i}\bigr)
+r_{S,M}^{(2)}(\eta)\\
&\leq
\mathrm{SD}_{\epsilon}^2
\bigl(\widehat P_{\star,i},\widehat P_{\theta,i}\bigr)
+\frac{\epsilon}{2}\log(SM)
+r_{S,M}^{(2)}(\eta),
\end{align*}
which proves \eqref{eq:finite_sample_bound_w2}.
\end{proof}

\subsection{Proof of \texorpdfstring{\Cref{thm:coverage2}}{Theorem \ref{thm:coverage2}}}\label[appendix]{app:prf_thm_coverage2}

\MargCovWTwo*

\begin{proof}
Since $P_\theta$ is fixed independently of the calibration data, the
mapping from each augmented data point
\[
\left(
\bm x_i,
\{\bm c_i^j\}_{j=1}^{S},
\{\tilde{\bm c}_i^j\}_{j=1}^{M}
\right)
\]
to its Sinkhorn nonconformity score is fixed and measurable.
By \Cref{prop:exchange_conditional_samples}, the data points
$(\bm x_i,\{\bm c_i^j\}_{j=1}^{S})$ are exchangeable. Moreover, the
particles $\{\tilde{\bm c}_i^j\}_{j=1}^{M}$ are generated independently
across data points using the same fixed predictor $P_\theta$ and the
same number $M$ of particles. Hence, the $N_{\mathrm{cal}}+1$
augmented data points are exchangeable.

Let $s_{\mathrm{test}}$ denote the Sinkhorn nonconformity score of the
test point, constructed in the same way as the calibration scores.
The empirical measures used to construct $s_{\mathrm{test}}$ are
introduced only for the proof and are not required at deployment.
Thus,
\(
s_1,\ldots,s_{N_{\mathrm{cal}}},s_{\mathrm{test}}
\)
are exchangeable.

\paragraph{The rank event.}
With ties broken uniformly at random, the rank of
$s_{\mathrm{test}}$ among the $N_{\mathrm{cal}}+1$ scores is uniform
on $\{1,\ldots,N_{\mathrm{cal}}+1\}$. Therefore,
\begin{equation}
\mathbb P\left(
s_{\mathrm{test}}\leq s_{(k)}
\right)
\geq
\frac{k}{N_{\mathrm{cal}}+1}
\geq 1-(\tau-\eta).
\label{eq:coverage_rank_event_w2}
\end{equation}
Here $s_{(N_{\mathrm{cal}}+1)}=+\infty$ by convention. No continuity
of the score distribution is required.

\paragraph{The sampling event.}
Applying \Cref{prop:finite_sample_bound_w2} at the test point gives
\begin{align}
\mathbb P\Bigg(
W_2^2\!\left(
P_\star(\cdot\mid\bm x^{\mathrm{test}}),
P_\theta(\cdot\mid\bm x^{\mathrm{test}})
\right)
&\leq
s_{\mathrm{test}}
+\frac{\epsilon}{2}\log(SM)
+r_{S,M}^{(2)}(\eta)
\Bigg)
\geq 1-\eta.
\label{eq:coverage_sampling_event_w2}
\end{align}
The bound holds conditionally on each test feature and hence also
after averaging over $\bm x^{\mathrm{test}}$.

\paragraph{Composition.}
On the intersection of the events in
\eqref{eq:coverage_rank_event_w2} and
\eqref{eq:coverage_sampling_event_w2},
\begin{align*}
W_2^2\!\left(
P_\star(\cdot\mid\bm x^{\mathrm{test}}),
P_\theta(\cdot\mid\bm x^{\mathrm{test}})
\right)
&\leq
s_{\mathrm{test}}
+\frac{\epsilon}{2}\log(SM)
+r_{S,M}^{(2)}(\eta)\\
&\leq
s_{(k)}
+\frac{\epsilon}{2}\log(SM)
+r_{S,M}^{(2)}(\eta)\\
&=
\rho_\theta.
\end{align*}
The union bound therefore gives
\[
\mathbb P\left(
W_2^2\!\left(
P_\star(\cdot\mid\bm x^{\mathrm{test}}),
P_\theta(\cdot\mid\bm x^{\mathrm{test}})
\right)
\leq\rho_\theta
\right)
\geq
1-(\tau-\eta)-\eta
=
1-\tau,
\]
which proves \eqref{eq:coverage2}. No independence between the rank
event and the sampling event is required.

The event in \eqref{eq:coverage2} states precisely that
\[
P_\star(\cdot\mid\bm x^{\mathrm{test}})
\in
\left\{
Q:
W_2^2\!\left(
Q,
P_\theta(\cdot\mid\bm x^{\mathrm{test}})
\right)
\leq\rho_\theta
\right\},
\]
which is the Wasserstein ambiguity set in
\eqref{eq:blo-drdfl} with radius $\rho_\theta$.
\end{proof}

\subsection{Explanation of \texorpdfstring{\Cref{rem:bey_bounded_support_w2}}{Remark \ref{rem:bey_bounded_support_w2}}}\label[appendix]{app:rem_beyond_w2}

Suppose that, for $P_{\bm x}$-almost every $\bm x$,
$P_\star(\cdot\mid\bm x)$ and
$P_\theta(\cdot\mid\bm x)$ satisfy the quadratic transport-entropy
inequalities $T_2(\nu_P^2)$ and $T_2(\nu_\theta^2)$, respectively,
with finite positive constants $\nu_P$ and $\nu_\theta$ that are
uniform in $\bm x$.

After scaling the observed samples by $1/\nu_P$ and the generated
samples by $1/\nu_\theta$, the joint law of the sample configuration
satisfies $T_2(1)$ with respect to the product Euclidean norm.
For two sample configurations, the triangle inequality and the
couplings that match samples with the same indices give
\begin{align*}
\left|
W_2\bigl(\widehat P_{\star,i},\widehat P_{\theta,i}\bigr)
-
W_2\bigl(\widehat P_{\star,i}',\widehat P_{\theta,i}'\bigr)
\right|&\leq
W_2\bigl(\widehat P_{\star,i},\widehat P_{\star,i}'\bigr)
+
W_2\bigl(\widehat P_{\theta,i},\widehat P_{\theta,i}'\bigr)\\
&\leq
\left(
\frac{1}{S}
\sum_{j=1}^{S}
\|\bm c_i^j-\bm c_i^{\prime j}\|_2^2
\right)^{1/2}
+
\left(
\frac{1}{M}
\sum_{j=1}^{M}
\|\tilde{\bm c}_i^j-\tilde{\bm c}_i^{\prime j}\|_2^2
\right)^{1/2}\\
&\leq
\sqrt{
\frac{\nu_P^2}{S}
+
\frac{\nu_\theta^2}{M}
}
\left(
\sum_{j=1}^{S}
\left\|
\frac{\bm c_i^j-\bm c_i^{\prime j}}{\nu_P}
\right\|_2^2
+
\sum_{j=1}^{M}
\left\|
\frac{\tilde{\bm c}_i^j-\tilde{\bm c}_i^{\prime j}}
{\nu_\theta}
\right\|_2^2
\right)^{1/2}.
\end{align*}
Thus,
$W_2(\widehat P_{\star,i},\widehat P_{\theta,i})$
is Lipschitz as a function of the scaled sample configuration with
constant
\[
\sqrt{
\frac{\nu_P^2}{S}
+
\frac{\nu_\theta^2}{M}
}.
\]
The concentration inequality implied by $T_2(1)$ gives
\begin{align*}
\mathbb P\Bigg(
&
\mathbb E\left[
W_2\bigl(\widehat P_{\star,i},\widehat P_{\theta,i}\bigr)
\right]
-
W_2\bigl(\widehat P_{\star,i},\widehat P_{\theta,i}\bigr)\geq
\sqrt{
2\left(
\frac{\nu_P^2}{S}
+
\frac{\nu_\theta^2}{M}
\right)
\log(1/\eta)
}
\Bigg)
\leq\eta.
\end{align*}
The same sub-Gaussian concentration inequality implies
\[
\operatorname{Var}\left(
W_2\bigl(\widehat P_{\star,i},\widehat P_{\theta,i}\bigr)
\right)
\leq
\frac{\nu_P^2}{S}
+
\frac{\nu_\theta^2}{M}.
\]

By joint convexity of $W_2^2$,
\begin{align*}
W_2^2\bigl(P_{\star,i},P_{\theta,i}\bigr)
&\leq
\mathbb E\left[
W_2^2\bigl(\widehat P_{\star,i},\widehat P_{\theta,i}\bigr)
\right]\\
&=
\operatorname{Var}\left(
W_2\bigl(\widehat P_{\star,i},\widehat P_{\theta,i}\bigr)
\right)
+
\left(
\mathbb E\left[
W_2\bigl(\widehat P_{\star,i},\widehat P_{\theta,i}\bigr)
\right]
\right)^2.
\end{align*}
Consequently, with probability at least $1-\eta$,
\begin{align*}
W_2^2\bigl(P_{\star,i},P_{\theta,i}\bigr)
&\leq
\frac{\nu_P^2}{S}
+
\frac{\nu_\theta^2}{M}\\
&\quad+
\left(
W_2\bigl(\widehat P_{\star,i},\widehat P_{\theta,i}\bigr)
+
\sqrt{
2\left(
\frac{\nu_P^2}{S}
+
\frac{\nu_\theta^2}{M}
\right)
\log(1/\eta)
}
\right)^2.
\end{align*}
Moreover, \eqref{eq:step1_w2} implies
\[
W_2\bigl(\widehat P_{\star,i},\widehat P_{\theta,i}\bigr)
\leq
\sqrt{
\mathrm{SD}_{\epsilon}^2
\bigl(\widehat P_{\star,i},\widehat P_{\theta,i}\bigr)
+
\frac{\epsilon}{2}\log(SM)
}.
\]
Combining the last two displays and then applying the conformal rank
argument gives the radius
\begin{align*}
\rho_\theta
:=
&
\left(
\sqrt{
s_{(k)}
+
\frac{\epsilon}{2}\log(SM)
}
+
\sqrt{
2\left(
\frac{\nu_P^2}{S}
+
\frac{\nu_\theta^2}{M}
\right)
\log(1/\eta)
}
\right)^2+
\frac{\nu_P^2}{S}
+
\frac{\nu_\theta^2}{M}.
\end{align*}
With this radius, the conclusion of \Cref{thm:coverage2} continues to
hold without the bounded-support assumptions.
For a fixed $v=\nu_P^2/S+\nu_\theta^2/M$ and $c_\epsilon=\frac{\epsilon}{2}\log(SM)$, the radius is $(\sqrt{s_{(k)}+c_\epsilon}+\sqrt{2v\log(1/\eta)})^2+v$.
Whenever the selected score is finite and differentiable and $s_{(k)}+c_\epsilon>0$, its radius derivative is
\[
\nabla_\theta\rho_\theta
=\left(1+\sqrt{\frac{2v\log(1/\eta)}{s_{(k)}+c_\epsilon}}\right)\nabla_\theta s_{(k)} .
\]
\newpage

\section{Marginal Coverage under Temporal Dependence}
\label[appendix]{app:marg_cov_tem_dep}
\CovMixing*
\begin{proof}

Let $n_0$ be the last period used for fitting or model selection, including any learned preprocessing. Freeze the fitted predictor. Write $\bm Z_t$ for the raw observation in period $t$, augmented with the independent random seed used to generate that period's particles. Adding these i.i.d.\ seeds preserves stationarity and the mixing coefficients. The feature uses the previous $L$ periods, and the targets use the current period:
\begin{align}
\label{eq:ts_datapoint}
    \bm{x}_t
    &= \phi\bigl(\bm{Z}_{t-1},\ldots,\bm{Z}_{t-L}\bigr),
    &
    \{\bm{c}_t^j\}_{j=1}^{S}
    &= \psi(\bm{Z}_t).
\end{align}
The $M$ particles $\{\tilde{\bm{c}}_t^j\}_{j=1}^{M}$ are drawn from $P_{\theta}(\cdot\mid\bm{x}_t)$. The nonconformity score of period $t$ is
\begin{align}
\label{eq:ts_score}
    s_t
    &= s\bigl(\widehat P_{\star,t},\widehat P_{\theta,t}\bigr)
     = \bar{s}_{\theta}\bigl(
        \bm{Z}_t;
        \bm{Z}_{t-1},\ldots,\bm{Z}_{t-L}
     \bigr).
\end{align}
Here $\widehat P_{\star,t}$ and $\widehat P_{\theta,t}$ are the observed and generated empirical measures. For a given $\theta$, \eqref{eq:ts_score} is a measurable function of this window. The fitting data may still be dependent on later observations.
The first calibration score is at time $n_0+L+1$ and the last at $n_0+n_1$. The test score is at $n_0+n_1+1$.

Let
\[
\bm{s}
:=
(s_1,\ldots,s_{N_{\mathrm{cal}}},s_{\mathrm{test}})
\]
be these $N_{\mathrm{cal}}=n_1-L$ calibration scores, relabeled in order, followed by the test score.
For a score vector $\bm v$, write $\overline\Psi_\ell(\bm v)$ for the average switch coefficient in \citet[Definitions~1--2]{barber2026predictive}. It compares the laws of score blocks after deleting $\ell$ positions and moving a different score into the test position.

Finally, because $\theta$ is fitted on earlier periods of the same process, the earliest calibration scores may remain strongly dependent on $\theta$. We therefore also work with the truncated vector $\bm{s}^{(\ell_*)}$ obtained from $\bm{s}$ by deleting its first $\ell_*$ entries. This truncation is an analysis device only. The radius is still computed from all $N_{\mathrm{cal}}$ calibration scores.

In the proofs of \Cref{thm:coverage,thm:coverage2}, exchangeability is used only for the conformal rank bound. With ties, the weak inequality in the rank event is conservative. Thus the event in \eqref{eq:coverage_rank_event_w1} and \eqref{eq:coverage_rank_event_w2} satisfies
\[
\mathbb{P}\bigl(\mathcal{E}_{\mathrm{cal}}\bigr)\ge1-(\tau-\eta),
\qquad
\mathcal{E}_{\mathrm{cal}}:=\bigl\{s_{\mathrm{test}}\le s_{(k)}\bigr\}.
\]
The sampling step relies on the last assumption of the corollary. Let $\mathcal{E}_{\mathrm{samp}}$ denote the sampling event, i.e., the event inside the probability in \eqref{eq:coverage_sampling_event_w1} for $W_1$ and in \eqref{eq:coverage_sampling_event_w2} for $W_2^2$. Condition on $\theta$ and on all observations before the test period. This fixes $\bm{x}^{\mathrm{test}}$. By assumption, the $S$ targets of the test period are then i.i.d.\ with law $P_\star(\cdot\mid\bm{x}^{\mathrm{test}})$. The $M$ particles are drawn independently from $P_\theta(\cdot\mid\bm{x}^{\mathrm{test}})$. Hence the proofs of \Cref{prop:finite_sample_bound_w1} and \Cref{prop:finite_sample_bound_w2} apply conditionally, and $\mathcal{E}_{\mathrm{samp}}$ fails with conditional probability at most $\eta$. Taking the expectation gives $\mathbb{P}(\mathcal{E}_{\mathrm{samp}})\ge1-\eta$. The composition step is a union bound. It is therefore enough to replace the display above.
 
Observe that $\mathcal{E}_{\mathrm{cal}}$ is exactly the coverage event of split conformal prediction at level $1-(\tau-\eta)$, applied to the score sequence (\ref{eq:ts_score}). With $k=\lceil(N_{\mathrm{cal}}+1)(1-\tau+\eta)\rceil$ and $s_{(N_{\mathrm{cal}}+1)}=+\infty$, the order statistic $s_{(k)}$ is the corresponding conformal quantile of \citep[Eq.~5]{barber2026predictive}. \citet[Thm.~9]{barber2026predictive} applied with $n_1=N_{\mathrm{cal}}+L$ post-fitting periods, memory $L$, and miscoverage $\tau-\eta$ gives
\begin{align}
\label{eq:rank_event_mixing}
    \mathbb{P}\bigl(\mathcal{E}_{\mathrm{cal}}\bigr)\;\ge\;1-(\tau-\eta)-\min_{\substack{\ell,\ell_*\in\mathbb Z_{\ge0}\\ \ell+\ell_*\le N_{\mathrm{cal}}}}\left\{\frac{\ell+(\tau-\eta)\ell_*}{N_{\mathrm{cal}}-\ell_*+1}+\overline\Psi_{\ell}\bigl(\bm{s}^{(\ell_*)}\bigr)\right\},
\end{align}
where the gaps are integers. Applying the mixing bound of \citet[Corollary~11]{barber2026predictive}, with $n_1-L=N_{\mathrm{cal}}$, gives
\begin{align}
\label{eq:rank_event_beta}
    \mathbb{P}\bigl(\mathcal{E}_{\mathrm{cal}}\bigr)\;\ge\;1-(\tau-\eta)-\Delta_{\mathrm{mix}}
\end{align}
with $\Delta_{\mathrm{mix}}$ as in (\ref{eq:delta_mix}). Composing (\ref{eq:rank_event_beta}) with $\mathbb{P}(\mathcal{E}_{\mathrm{samp}})\ge1-\eta$ by the union bound, exactly as in the original proofs, proves \Cref{cor:coverage_mixing}:
\[
\mathbb{P}\bigl(\mathcal{E}_{\mathrm{cal}}\cap\mathcal{E}_{\mathrm{samp}}\bigr)\;\ge\;1-(\tau-\eta)-\Delta_{\mathrm{mix}}-\eta\;=\;1-\tau-\Delta_{\mathrm{mix}} .
\]
The same substitution in the proof of \Cref{thm:coverage2} gives the $W_2^2$ statement. Since \Cref{theo1:opt-marg-cov} only invokes the coverage event of \Cref{thm:coverage} or \Cref{thm:coverage2}, the decision guarantee holds at level $1-\tau-\Delta_{\mathrm{mix}}$ as well. Taking $\beta_{\mathrm{mix}}\equiv0$, $L=0$ and $\ell=\ell_*=0$ recovers $\Delta_{\mathrm{mix}}=0$ and the original theorems.

\end{proof}

\newpage
 {
\section{Marginal Coverage under Dependent Outcomes}
\label[appendix]{app:marg_cov_markov}
\begin{restatable}[Marginal coverage under Markov outcomes]{corollary}{CovMarkov}
\label{cor:coverage_markov}
Use the support bounds of \Cref{prop:finite_sample_bound_w1} for $W_1$ and \Cref{prop:finite_sample_bound_w2} for $W_2^2$. Keep the predictor fixed independently of the exchangeable calibration and test tuples. Given their features, generate the particles independently of the observed outcomes and of each other. Suppose that conditioned on $\bm x_i$, the samples $\bm{c}_i^1,\ldots,\bm{c}_i^S$ form a possibly time-inhomogeneous Markov chain with initial distribution $P_{\star}(\cdot|\bm x_i)$ and transition kernels $K_{i,j}=K_j(\bm x_i)$ satisfying $P_{\star}(\cdot|\bm x_i) K_{i,j} = P_{\star}(\cdot|\bm x_i)$. Assume, uniformly over $\bm x_i,j$ that
\[
\|K_{i,j}g\|_{L^2(P_{\star}(\cdot|\bm x_i))} \leq \lambda_{in}\|g\|_{L^2(P_{\star}(\cdot|\bm x_i))}, \quad 0\leq \lambda_{in}< 1,
\]
for every square integrable $g$ with $\mathbb E_{_{P_{\star}(\cdot|\bm x_i)}}\left[ g\right]=0$.
Then, the marginal coverage conclusions of \Cref{thm:coverage,thm:coverage2} continue to hold with 
$$r_{S,M}^{(1)}(\eta) := \sqrt{\frac{\log(1/\eta)}{2} \left( \frac{1+\lambda_{\mathrm{in}}}{1-\lambda_{\mathrm{in}}}\frac{D^2}{S} + \frac{\widehat D^2}{M} \right)},\quad r_{S,M}^{(2)}(\eta) := 2D_{\mathrm{uni}}\,r_{S,M}^{(1)}(\eta).$$
\end{restatable}
\begin{proof}
Condition on the training data and $\bm x_{\mathrm{test}}$,
and abbreviate
$P=P_\star(\cdot\mid\bm x_{\mathrm{test}})$ and
$Q=P_\theta(\cdot\mid\bm x_{\mathrm{test}})$.
For $p\in\{1,2\}$, choose optimal population Kantorovich
potentials $(\varphi,\psi)$ for the cost $\|u-v\|^p$.
On the respective supports, these can be chosen with
oscillations bounded by $d_p$ and $\widehat d_p$, where
\[
(d_1,\widehat d_1)=(D,\widehat D),
\qquad
(d_2,\widehat d_2)
=(2D_{\mathrm{uni}}D,2D_{\mathrm{uni}}\widehat D).
\]
For $p=1$, use a $1$-Lipschitz potential and its negative.
For $p=2$, the bounds follow from the $c$-transform
representation and
\[
\big|\|u-v\|^2-\|u'-v\|^2\big|
\le 2D_{\mathrm{uni}}\|u-u'\|.
\]
Existence follows from Kantorovich duality on the compact
support closures.
\newline
Let $\widehat P,\widehat Q$ denote the corresponding
empirical measures, and set
\[
T=
\frac1S\sum_{j=1}^S
\varphi(\bm c_{\mathrm{test}}^j)
+
\frac1M\sum_{m=1}^M
\psi(\widetilde{\bm c}_{\mathrm{test}}^m), \quad \widetilde{\bm c}_{\mathrm{test}}^m \sim P_{\theta}(\cdot|\bm x_{\text{test}}).
\]
The common marginals and population dual optimality give
$\mathbb E[T]=W_p^p(P,Q)$, while dual feasibility gives
$T\le W_p^p(\widehat P,\widehat Q)$.
Define
\[
v_p=
\frac{1+\lambda_{\mathrm{in}}}{1-\lambda_{\mathrm{in}}}
\frac{d_p^2}{S}
+
\frac{\widehat d_p^2}{M}.
\]
The Markov Hoeffding bound
\cite[Theorem~5]{fan2021hoeffding},
Hoeffding's lemma for the i.i.d.\ predictor particles,
and independence of the two sample blocks imply
\[
\mathbb E\left[e^{t(\mathbb E[T]-T)}\right]
\le e^{(t^2v_p/8)},
\qquad t\ge0.
\]
Therefore, Chernoff's bound yields
\[
\Pr\!\left(
W_p^p(P,Q)>
W_p^p(\widehat P,\widehat Q)
+r_{S,M}^{(p)}(\eta)
\right)\le\eta,
\]
since the corrections defined in the corollary satisfy
\[
r_{S,M}^{(p)}(\eta)
=\sqrt{\frac{v_p\log(1/\eta)}{2}}.
\]
The deterministic entropy bounds in \eqref{eq:step1} and \eqref{eq:step1_w2} give
\[
W_p^p(\widehat P,\widehat Q)
\le s_{\mathrm{test}}+\frac{\epsilon}{2}\log(SM).
\]
Averaging the conditional sampling bound over
$\bm x_{\mathrm{test}}$ thus gives a sampling event
with probability at least $1-\eta$.
Meanwhile, exchangeability of the complete tuples and
the unchanged particle-sampling rule imply, by the
original conformal rank argument,
\[
\Pr(s_{\mathrm{test}}\le s_{(k)})
\ge 1-\tau+\eta.
\]
On the intersection of these events,
\[
W_p^p\!\left(
P_\star(\cdot\mid\bm x_{\mathrm{test}}),
P_\theta(\cdot\mid\bm x_{\mathrm{test}})
\right)
\le
s_{(k)}+\frac{\epsilon}{2}\log(SM)
+r_{S,M}^{(p)}(\eta)
=\rho_\theta.
\]
A union bound gives probability at least $1-\tau$,
proving both coverage statements.
\end{proof}
\begin{corollary}[Coverage of the realized outcomes]\label{cor:realized}
Fix the predictor $P_\theta$ and $p\in\{1,2\}$. Assume that the tuples $(\bm x_i,\bm c_i^{1:S})$ of the calibration and test points are i.i.d., with an arbitrary joint conditional law of $\bm c_i^1,\dots,\bm c_i^S$ given $\bm x_i$ and no support bounds. For every point, let $\widehat P_{\theta,i}$ be the empirical measure of $M$ particles drawn from $P_\theta(\cdot\mid\bm x_i)$ using fresh randomness independent across points and of the observed outcomes, let $s_i:=\mathrm{SD}^p_\epsilon(\widehat P_{\star,i},\widehat P_{\theta,i})$ and $k_0:=\lceil(N_{\mathrm{cal}}+1)(1-\tau)\rceil$, and let
\[
\rho\;\ge\; s_{(k_0)}+\tfrac{\epsilon}{2}\log(SM).
\]
This holds for $\rho_\theta$ of \Cref{thm:coverage,thm:coverage2} with any $\eta\in(0,\tau)$ and any $r^{(p)}_{S,M}(\eta)\ge 0$, including $r^{(p)}_{S,M}=0$. Let $\bm z^\star$ solve the DRO problem in \eqref{eq:blo-drdfl} at $\bm x^{\mathrm{test}}$ with center $\widehat P_{\theta,\mathrm{test}}$ and radius $\rho$, and let $J$ be its optimal value. Then
\[
\mathbb P\Big(W_p^p\big(\widehat P_{\star,\mathrm{test}},\widehat P_{\theta,\mathrm{test}}\big)\le\rho\Big)\ge 1-\tau
\quad\text{and}\quad
\mathbb P\Big(\tfrac1S\textstyle\sum_{j=1}^S f\big(\bm x^{\mathrm{test}},\bm z^\star,\bm c^j_{\mathrm{test}}\big)\le J\Big)\ge 1-\tau .
\]
If instead the data-generating process is stationary and $\beta$-mixing and the score has memory $L$, use the timeline of \Cref{cor:coverage_mixing}. Reserve the first $L$ post-fitting periods as history and set $N_{\mathrm{cal}}=n_1-L$ in $k_0$ and \eqref{eq:delta_mix}. For the next period both bounds hold with $1-\tau-\Delta_{\mathrm{mix}}$, where $\tau-\eta$ is replaced by $\tau$ in \eqref{eq:delta_mix}. The conditional i.i.d.\ assumption of \Cref{cor:coverage_mixing} is not needed here.
\end{corollary}
\begin{proof}
By \eqref{eq:step1} for $p=1$ and \eqref{eq:step1_w2} for $p=2$, which hold for every realization of the samples, $W_p^p(\widehat P_{\star,\mathrm{test}},\widehat P_{\theta,\mathrm{test}})\le s_{\mathrm{test}}+\frac{\epsilon}{2}\log(SM)$. The tuples augmented with their particles are i.i.d., hence exchangeable, so the rank argument in the proof of \Cref{thm:coverage} gives $\mathbb P(s_{\mathrm{test}}\le s_{(k_0)})\ge k_0/(N_{\mathrm{cal}}+1)\ge 1-\tau$. On this event $W_p^p(\widehat P_{\star,\mathrm{test}},\widehat P_{\theta,\mathrm{test}})\le\rho$, so $\widehat P_{\star,\mathrm{test}}$ belongs to the ambiguity set and
\[
J=\sup_{Q:\,W_p^p(Q,\widehat P_{\theta,\mathrm{test}})\le\rho}\mathbb E_{\tilde{\bm c}\sim Q}\big[f(\bm x^{\mathrm{test}},\bm z^\star,\tilde{\bm c})\big]\;\ge\;\frac1S\sum_{j=1}^S f\big(\bm x^{\mathrm{test}},\bm z^\star,\bm c^j_{\mathrm{test}}\big).
\]
Under temporal dependence only the rank event changes, and \Cref{app:marg_cov_tem_dep} bounds it with $\tau$ in place of $\tau-\eta$.
\end{proof}
}
\newpage
\section{Reformulations of the Wasserstein DRO Problems as Stochastic Optimization Problems}
\label[appendix]{app:reform_dro_so}

Throughout this appendix and \Cref{app:comp_gd} the feature $\bm{x}_i$ is fixed and we abbreviate ${P}_{\theta,i}:={P}_{\theta}(\cdot\mid\bm{x}_i)$. We write the pieces of the task loss of \Cref{assum:obj_convex} as
\begin{align}
\label{eq:pieces}
    \ell_k(\bm{z},\bm{c}):=\bm{a}_k(\bm{x}_i,\bm{z})^\top\bm{c}+b_k(\bm{x}_i,\bm{z}),
    \qquad
    f(\bm{x}_i,\bm{z},\bm{c})=\max_{k\in[N_{\mathrm{K}}]}\ell_k(\bm{z},\bm{c}),
\end{align}
and we denote the largest dual norm of the pieces by
\begin{align*}
    L(\bm{x}_i,\bm{z}):=\max_{k\in[N_{\mathrm{K}}]}\bigl\|\bm{a}_k(\bm{x}_i,\bm{z})\bigr\|_{*}.
\end{align*}

\subsection{Wasserstein-1 DRO}
\label{subsec:w1-dro-reform}

\begin{proposition}[$W_1$ reformulation]
\label{prop:reform_w1}
Under \Cref{assum:obj_convex} and ${P}_{\theta,i}\in\mathcal{P}_{1,2}(\mathbb{R}^{n_c})$. For every $\bm{z}\in\mathbb{R}^{n_z}$ and every $\rho_{\theta}\ge0$,
\begin{align}
\label{eq:worstcase_w1}
    \sup_{Q\,:\,W_1(Q,{P}_{\theta,i})\le\rho_{\theta}}\mathbb{E}_{\tilde{\bm{c}}\sim Q}\bigl[f(\bm{x}_i,\bm{z},\tilde{\bm{c}})\bigr]
    \;=\;\mathbb{E}_{\tilde{\bm{c}}\sim{P}_{\theta,i}}\bigl[f(\bm{x}_i,\bm{z},\tilde{\bm{c}})\bigr]+\rho_{\theta}\,L(\bm{x}_i,\bm{z}).
\end{align}
Consequently the lower level of (\ref{eq:blo-drdfl}) with $p=1$ is the stochastic optimization problem
\begin{align}
\label{eq:reform_dro_w1}
    \bm{z}^*_{\theta}(\bm{x}_i)\in\underset{\bm{z}\,:\,\bm{g}(\bm{x}_i,\bm{z})\le\bm{0}}{\mathrm{argmin}}\;
    \Phi_1(\bm{z},\theta):=\mathbb{E}_{\tilde{\bm{c}}\sim{P}_{\theta,i}}\bigl[f(\bm{x}_i,\bm{z},\tilde{\bm{c}})\bigr]+\rho_{\theta}\,L(\bm{x}_i,\bm{z}),
\end{align}
whose objective is convex in $\bm{z}$.
\end{proposition}
 
\begin{proof}
The loss $f(\bm{x}_i,\bm{z},\cdot)$ is continuous and ${P}_{\theta,i}$-integrable, because ${P}_{\theta,i}$ has a finite first moment, so Wasserstein strong duality \citep[Thm.~1]{blanchet2019quantifying}, see also \citep{kuhn2019wasserstein}, applies with the lower semicontinuous cost $c(\bm{u},\bm{v})=\|\bm{u}-\bm{v}\|$ and gives
\[
\sup_{Q\,:\,W_1(Q,{P}_{\theta,i})\le\rho_{\theta}}\mathbb{E}_Q[f]
=\inf_{\lambda\ge0}\left\{\lambda\rho_{\theta}+\mathbb{E}_{\tilde{\bm{c}}\sim{P}_{\theta,i}}\Bigl[\sup_{\bm{u}}\bigl(f(\bm{x}_i,\bm{z},\bm{u})-\lambda\|\bm{u}-\tilde{\bm{c}}\|\bigr)\Bigr]\right\}.
\]
Exchanging the two suprema and substituting $\bm{u}=\tilde{\bm{c}}+\bm{w}$,
\[
\sup_{\bm{u}}\Bigl(\max_k\ell_k(\bm{z},\bm{u})-\lambda\|\bm{u}-\tilde{\bm{c}}\|\Bigr)
=\max_k\Bigl(\ell_k(\bm{z},\tilde{\bm{c}})+\sup_{\bm{w}}\bigl(\bm{a}_k^\top\bm{w}-\lambda\|\bm{w}\|\bigr)\Bigr)
=\begin{cases}
f(\bm{x}_i,\bm{z},\tilde{\bm{c}}), & \lambda\ge L(\bm{x}_i,\bm{z}),\\
+\infty, & \text{otherwise},
\end{cases}
\]
because writing $\bm{w}=r\bm{u}$ with $r\ge0$, $\|\bm{u}\|=1$ gives $\sup_{\bm{w}}(\bm{a}_k^\top\bm{w}-\lambda\|\bm{w}\|)=\sup_{r\ge0}r\bigl(\|\bm{a}_k\|_{*}-\lambda\bigr)$, which is $0$ if $\lambda\ge\|\bm{a}_k\|_{*}$ and $+\infty$ otherwise. The dual therefore reduces to $\inf_{\lambda\ge L(\bm{x}_i,\bm{z})}\{\lambda\rho_{\theta}+\mathbb{E}_{{P}_{\theta,i}}[f]\}$, which is attained at $\lambda=L(\bm{x}_i,\bm{z})$ and equals the right-hand side of (\ref{eq:worstcase_w1}).
 
Finally, each $\ell_k(\cdot,\bm{c})$ is convex because $\bm{a}_k(\bm{x}_i,\cdot)$ is affine and $b_k(\bm{x}_i,\cdot)$ is convex, and each $\bm{z}\mapsto\|\bm{a}_k(\bm{x}_i,\bm{z})\|_{*}$ is a norm composed with an affine map; maxima and expectations of convex functions are convex.
\end{proof}

 {
\begin{remark}[Comparison with contextual SO]
Let $p=1$ and fix $\bm x$. By \eqref{eq:w1_training_reformulation}, $\bm z^*_\theta(\bm x)$ minimizes the objective of contextual stochastic optimization (SO) plus $\rho_\theta L(\bm x,\bm z)$, where $L(\bm x,\bm z):=\max_{k\in[N_{\mathrm K}]}\|\bm a_k(\bm x,\bm z)\|_*$ is the Lipschitz constant of $f(\bm x,\bm z,\cdot)$. Let $\bm z_\star$ minimize the true expected loss. The optimal value in \eqref{eq:decision_marginal_guarantee} is at most $\mathbb E_{\tilde{\bm c}\sim P_\theta(\cdot\mid\bm x)}[f(\bm x,\bm z_\star,\tilde{\bm c})]+\rho_\theta L(\bm x,\bm z_\star)$, which on the coverage event of \Cref{thm:coverage} exceeds the true optimal loss by at most $2\rho_\theta L(\bm x,\bm z_\star)$. By \eqref{eq:decision_marginal_guarantee}, the regret of $\bm z^*_\theta(\bm x)$ is therefore at most $2\rho_\theta L(\bm x,\bm z_\star)$ with probability at least $1-\tau$. If $P_\theta(\cdot\mid\bm x)=P_\star(\cdot\mid\bm x)$, the excess loss of $\bm z^*_\theta(\bm x)$ over the SO decision $\bm z_{\mathrm{SO}}$ is at most $\rho_\theta\,[L(\bm x,\bm z_{\mathrm{SO}})-L(\bm x,\bm z^*_\theta(\bm x))]$, by optimality of $\bm z^*_\theta(\bm x)$ in \eqref{eq:w1_training_reformulation}.
\end{remark}
}

\subsection{Wasserstein-2 DRO}
\label{subsec:w2-dro-reform}

\begin{proposition}[$W_2^2$ reformulation]
\label{prop:reform_w2}
Under \Cref{assum:obj_convex} and ${P}_{\theta,i}\in\mathcal{P}_{1,2}(\mathbb{R}^{n_c})$. For every $\rho_{\theta}>0$ and every $\bm{z}\in\mathbb{R}^{n_z}$,
\begin{align}
\label{eq:worstcase_w2}
    \sup_{Q\,:\,W_2^2(Q,{P}_{\theta,i})\le\rho_{\theta}}\mathbb{E}_{\tilde{\bm{c}}\sim Q}\bigl[f(\bm{x}_i,\bm{z},\tilde{\bm{c}})\bigr]
    \;=\;\min_{\lambda\geq0}\;\left\{\lambda\rho_{\theta}+\mathbb{E}_{\tilde{\bm{c}}\sim{P}_{\theta,i}}\left[\max_{k\in[N_{\mathrm{K}}]}\left\{\ell_k(\bm{z},\tilde{\bm{c}})+\frac{\|\bm{a}_k(\bm{x}_i,\bm{z})\|_{*}^{2}}{4\lambda}\right\}\right]\right\}.
\end{align}
At $\lambda=0$, the closed perspective assigns the fraction value zero if its numerator vanishes and $+\infty$ otherwise.
When the lower-level minimum in \eqref{eq:blo-drdfl} is attained, its $p=2$ formulation is
\begin{align}
\label{eq:reform_dro_w2}
    \bigl(\bm{z}^*_{\theta}(\bm{x}_i),\lambda^*\bigr)\in\underset{\bm{z}\,:\,\bm{g}(\bm{x}_i,\bm{z})\le\bm{0},\;\lambda\geq0}{\mathrm{argmin}}\;
    \Phi_2(\bm{z},\lambda,\theta):=\lambda\rho_{\theta}+\mathbb{E}_{\tilde{\bm{c}}\sim{P}_{\theta,i}}\bigl[F(\bm{z},\lambda,\tilde{\bm{c}})\bigr],
\end{align}
with $F(\bm{z},\lambda,\bm{c}):=\max_{k\in[N_{\mathrm{K}}]}\bigl\{\ell_k(\bm{z},\bm{c})+q_k(\bm{z})/(4\lambda)\bigr\}$ and $q_k(\bm{z}):=\|\bm{a}_k(\bm{x}_i,\bm{z})\|_{*}^2$, whose objective is jointly convex in $(\bm{z},\lambda)$ on $\mathbb{R}^{n_z}\times[0,\infty)$.
\end{proposition}
 
\begin{proof}
As in the proof of \Cref{prop:reform_w1}, now with the cost $c(\bm{u},\bm{v})=\|\bm{u}-\bm{v}\|^2$, strong duality gives
\[
\sup_{Q\,:\,W_2^2(Q,{P}_{\theta,i})\le\rho_{\theta}}\mathbb{E}_Q[f]
=\inf_{\lambda\ge0}\left\{\lambda\rho_{\theta}+\mathbb{E}_{\tilde{\bm{c}}\sim{P}_{\theta,i}}\Bigl[\sup_{\bm{u}}\bigl(f(\bm{x}_i,\bm{z},\bm{u})-\lambda\|\bm{u}-\tilde{\bm{c}}\|^2\bigr)\Bigr]\right\}.
\]
Exchanging the two suprema and substituting $\bm{u}=\tilde{\bm{c}}+\bm{w}$,
\[
\sup_{\bm{u}}\Bigl(\max_k\ell_k(\bm{z},\bm{u})-\lambda\|\bm{u}-\tilde{\bm{c}}\|^2\Bigr)
=\max_k\Bigl(\ell_k(\bm{z},\tilde{\bm{c}})+\frac{\|\bm{a}_k(\bm{x}_i,\bm{z})\|_{*}^2}{4\lambda}\Bigr),\qquad\lambda>0,
\]
because $\sup_{\bm{w}}(\bm{a}_k^\top\bm{w}-\lambda\|\bm{w}\|^2)=\sup_{r\ge0}(r\|\bm{a}_k\|_{*}-\lambda r^2)=\|\bm{a}_k\|_{*}^2/(4\lambda)$, the Fenchel conjugate of $\lambda\|\cdot\|^2$ at $\bm{a}_k$.
At $\lambda=0$ the inner supremum is finite exactly when all slopes vanish. This gives the stated boundary convention.
For fixed $\bm z$ and $\rho_\theta>0$, the dual objective tends to $+\infty$ as $\lambda\to\infty$. If any slope is nonzero, its branch also diverges as $\lambda\downarrow0$, so a positive minimizer exists. If all slopes vanish, $\lambda=0$ attains the minimum.
Joint convexity holds because $(\bm{a},\lambda)\mapsto\|\bm{a}\|_{*}^2/(4\lambda)$ is the closed perspective of the convex function $\bm{a}\mapsto\|\bm{a}\|_{*}^2/4$, composed here with the affine map $\bm{z}\mapsto\bm{a}_k(\bm{x}_i,\bm{z})$, and adding $\ell_k(\cdot,\bm{c})$, maximizing over $k$, taking the expectation, and adding $\lambda\rho_{\theta}$ preserve it.
\end{proof}

\newpage

\section{Computation of the Gradient in DRDFL}
\label[appendix]{app:comp_gd}

The reformulations in \Cref{app:reform_dro_so} turn the lower level of (\ref{eq:blo-drdfl}) into a convex program where the dependence on $\theta$ is in two ways, namely through the predicted law ${P}_{\theta,i}$ that defines the expectation and through the calibrated radius $\rho_{\theta}$. We keep the abbreviations of \Cref{app:reform_dro_so} and write $\bm{z}^*:=\bm{z}^*_{\theta}(\bm{x}_i)$.

\subsection{Computation of the Gradient of the Optimal \texorpdfstring{$W_1$}{W1} DRO Decision with Respect to \texorpdfstring{$\theta$}{theta}}
\label[appendix]{subsec:grad-w1}

\paragraph{Step 1: optimality conditions.}
By \Cref{prop:reform_w1} the decision solves
\begin{align}
\label{eq:lower_w1_recall}
    \min_{\bm{z}\,:\,\bm{g}(\bm{x}_i,\bm{z})\le\bm{0}}\;\Phi_1(\bm{z},\theta),
    \qquad
    \Phi_1(\bm{z},\theta)=\mathbb{E}_{\tilde{\bm{c}}\sim{P}_{\theta,i}}\bigl[f(\bm{x}_i,\bm{z},\tilde{\bm{c}})\bigr]+\rho_{\theta}L(\bm{x}_i,\bm{z}),
\end{align}
a convex program that satisfies Slater's condition by \Cref{assum:constr_convex}. When the objective and constraints are differentiable at the solution, its KKT conditions are necessary and sufficient: $\bm{z}^*$ is optimal if and only if there is $\bm\nu^*\ge\bm{0}$ with
\begin{align}
\label{eq:kkt_w1}
    \nabla_{\bm{z}}\Phi_1(\bm{z}^*,\theta)+\bm{J}_{g}(\bm{x}_i,\bm{z}^*)^\top\bm\nu^*=\bm{0},
    \qquad
    \bm\nu^*\odot\bm{g}(\bm{x}_i,\bm{z}^*)=\bm{0},
    \qquad
    \bm{g}(\bm{x}_i,\bm{z}^*)\le\bm{0},
\end{align}
where $\bm{J}_{g}(\bm{x}_i,\bm{z}):=\nabla_{\bm{z}}\bm{g}(\bm{x}_i,\bm{z})\in\mathbb{R}^{n_g\times n_z}$. The gradient of the objective is
\begin{align*}
    \nabla_{\bm{z}}\Phi_1(\bm{z},\theta)=\mathbb{E}_{\tilde{\bm{c}}\sim{P}_{\theta,i}}\bigl[\nabla_{\bm{z}}f(\bm{x}_i,\bm{z},\tilde{\bm{c}})\bigr]+\rho_{\theta}\,\nabla_{\bm{z}}L(\bm{x}_i,\bm{z}).
\end{align*}
Differentiation and expectation commute here because for ${P}_{\theta,i}$-almost every $\tilde{\bm{c}}$ a single piece of (\ref{eq:pieces}) attains the maximum, so that $\nabla_{\bm{z}}f=\nabla_{\bm{z}}\ell_{k(\tilde{\bm{c}})}$. Indeed, the two pieces agree only on the set $\{\bm{c}:(\bm{a}_2-\bm{a}_1)^\top\bm{c}+b_2-b_1=0\}$, a hyperplane, which is null for $\bm{z}$ near $\bm{z}^*$ because $\bm{a}_1\neq\bm{a}_2$ and ${P}_{\theta,i}$ has a density (\Cref{ass:regK}(vi) below).

 { Throughout, we make the following regularity assumption.
\begin{assumption}[Regularity]\label{ass:regK}
Let $(\bm z^*,\bm\nu^*)$ satisfy \eqref{eq:kkt_w1} with active set $\mathcal A$. We assume:
\begin{itemize}
\item[(i)] (LICQ) the gradients $\nabla_{\bm z}g_j(\bm x_i,\bm z^*)$, $j\in\mathcal A$, are linearly independent;
\item[(ii)] (strict complementarity) $\bm\nu^*_{\mathcal A}>\bm 0$;
\item[(iii)] (second-order sufficiency) $\bm d^\top\bm H_1\bm d>0$ for all $\bm d\neq\bm 0$ with $\bm J_{g,\mathcal A}\bm d=\bm 0$;
\item[(iv)] (smoothness) $\nabla_{\bm z}\Phi_1$ is continuously differentiable in $(\bm z,\theta)$ near $(\bm z^*,\theta)$, and each active constraint is twice continuously differentiable near $\bm z^*$;
\item[(v)] (finite-particle layer) the conic program \eqref{eq:empirical_w1_epigraph} satisfies the differentiability conditions of \citet{agrawal2019cone} at its solution;
\item[(vi)] (non-degenerate pieces) ${P}_{\theta,i}$ has a Lebesgue density, and the sample $\tilde{\bm c}$ is a continuously differentiable function of $\theta$ for fixed latent randomness (for a CNF, $\tilde{\bm c}=f_\theta^{-1}(\bm h;\bm x_i)$); the index $k^*$ attaining the maximum in $L(\bm x_i,\bm z^*)$ is unique and $\bm a_{k^*}(\bm x_i,\bm z^*)\neq\bm 0$; and, if $N_{\mathrm{K}}=2$, $\bm a_1(\bm x_i,\bm z^*)\neq\bm a_2(\bm x_i,\bm z^*)$ and, near $(\bm z^*,\theta)$, the gap $\Delta(\bm z,\tilde{\bm c})$ of \eqref{eq:gap} has a density $p_{\Delta}$ that is continuous at $0$, and the conditional expectations in \eqref{eq:hessian_two_piece} and \eqref{eq:mixed_two_piece} are continuous in $(\bm z,\theta)$.
\end{itemize}
\end{assumption}
For the mean--CVaR loss of \Cref{app:reform_mean-risk_dro}, the two pieces have $\bm a_1=-\bm z$ and $\bm a_2=-(1+\beta/\alpha)\bm z$, where $\bm z$ denotes the portfolio weights. Hence, whenever $\bm z\neq\bm 0$, which holds for every feasible portfolio, $k^*=2$ is the unique maximizing index, $\bm a_{k^*}\neq\bm 0$, and $\bm a_1\neq\bm a_2$.
}
\paragraph{Step 2: differentiate the optimality conditions.}
Let $\mathcal{A}:=\{j:g_j(\bm{x}_i,\bm{z}^*)=\bm{0}\}$ be the active set and let $\bm{g}_{\mathcal{A}}$, $\bm\nu_{\mathcal{A}}$, $\bm{J}_{g,\mathcal{A}}:=\nabla_{\bm{z}}\bm{g}_{\mathcal{A}}$. Since the multipliers of the active constraints are strictly positive and under Assumption~\ref{ass:regK} everything in (\ref{eq:kkt_w1}) is continuous, a small change of $\theta$ leaves $\mathcal{A}$ unchanged. Locally, the inequalities and the complementarity conditions can therefore be dropped, and (\ref{eq:kkt_w1}) becomes the square system of equations
\begin{align*}
    \bm{K}(\bm{y},\theta):=\begin{bmatrix}\nabla_{\bm{z}}\Phi_1(\bm{z},\theta)+\bm{J}_{g,\mathcal{A}}(\bm{x}_i,\bm{z})^\top\bm\nu_{\mathcal{A}}\\[2pt] \bm{g}_{\mathcal{A}}(\bm{x}_i,\bm{z})\end{bmatrix}=\bm{0},
    \qquad \bm{y}:=(\bm{z},\bm\nu_{\mathcal{A}})\in\mathbb{R}^{n_z+|\mathcal{A}|},
\end{align*}
which holds identically in $\theta$ along the solution path $\bm{y}^*(\theta)$. Differentiating the identity $\bm{K}(\bm{y}^*(\theta),\theta)=\bm{0}$ with the chain rule gives $\frac{\partial\bm{K}}{\partial\bm{y}}\frac{\mathrm{d}\bm{y}^*}{\mathrm{d}\theta}+\frac{\partial\bm{K}}{\partial\theta}=\bm{0}$, and keeping the first $n_z$ rows of $\mathrm{d}\bm{y}^*/\mathrm{d}\theta$ yields
\begin{align}
\label{eq:dzdtheta_w1_app}
    \frac{\mathrm{d}\bm{z}^*_{\theta}}{\mathrm{d}\theta}
    =-\begin{bmatrix}\bm{I}_{n_z} & \bm{0}\end{bmatrix}
    \begin{bmatrix}\bm{H}_1 & \bm{J}_{g,\mathcal{A}}^\top\\[2pt] \bm{J}_{g,\mathcal{A}} & \bm{0}\end{bmatrix}^{-1}
    \begin{bmatrix}\bm{T}_1+\bm{T}_2\\[2pt] \bm{0}\end{bmatrix}.
\end{align}
All quantities are evaluated at $(\bm{z}^*,\bm\nu^*_{\mathcal{A}},\theta)$. The matrix is the usual KKT matrix of the active problem; it is nonsingular under Assumption~\ref{ass:regK} as soon as $\bm{H}_1$ is positive definite on $\ker\bm{J}_{g,\mathcal{A}}$, since $\bm{H}_1\bm{u}+\bm{J}_{g,\mathcal{A}}^\top\bm{v}=\bm{0}$ together with $\bm{J}_{g,\mathcal{A}}\bm{u}=\bm{0}$ then forces $\bm{u}=\bm{0}$ and, by the linear independence of the active gradients, $\bm{v}=\bm{0}$.
 
\paragraph{Step 3: blocks.}
The block $\bm{H}_1:=\partial(\nabla_{\bm{z}}\Phi_1+\bm{J}_{g,\mathcal{A}}^\top\bm\nu_{\mathcal{A}})/\partial\bm{z}$ is the Hessian of the Lagrangian of (\ref{eq:lower_w1_recall}), and $\partial\bm{K}/\partial\theta$ collects the two channels through which $\theta$ acts:
\begin{align}
\label{eq:blocks_w1}
    \bm{H}_1&=\underbrace{\nabla^2_{\bm{z}\bm{z}}\mathbb{E}_{\tilde{\bm{c}}\sim{P}_{\theta,i}}\bigl[f(\bm{x}_i,\bm{z}^*,\tilde{\bm{c}})\bigr]}_{\text{Step 4}}
    +\rho_{\theta}\underbrace{\nabla^2_{\bm{z}\bm{z}}L(\bm{x}_i,\bm{z}^*)}_{\text{Step 5}}
    +\sum_{j\in\mathcal{A}}\nu_j^*\,\nabla^2_{\bm{z}\bm{z}}g_j(\bm{x}_i,\bm{z}^*),\nonumber\\[2pt]
    \bm{T}_1&=\nabla_{\theta}\mathbb{E}_{\tilde{\bm{c}}\sim{P}_{\theta,i}}\bigl[\nabla_{\bm{z}}f(\bm{x}_i,\bm{z}^*,\tilde{\bm{c}})\bigr],
    \qquad
    \bm{T}_2=\nabla_{\bm{z}}L(\bm{x}_i,\bm{z}^*)\bigl(\nabla_{\theta}\rho_{\theta}\bigr)^\top .
\end{align}
Note that $\bm z^*$ in $\bm T_1$ is held fixed during differentiation. Only $\nabla_{\bm{z}}\Phi_1$ carries $\theta$, so the lower block of $\partial\bm{K}/\partial\theta$ vanishes. In $\bm{T}_1$ the parameter moves the predicted law and hence the distribution of the particles at which the loss is evaluated while in $\bm{T}_2$ it moves the calibrated radius, with $\nabla_{\theta}\rho_{\theta}$ given by (\ref{eq:grad_quantile}). The constraint curvature $\sum_{j}\nu_j^*\nabla^2_{\bm{z}\bm{z}}g_j$ vanishes for the affine simplex constraints of \Cref{sec:exper}.
 
\paragraph{Step 4: Hessian of the expectation.}
This is the block that is not a routine derivative, because $f$ is only piecewise smooth in $\bm{z}$. Write the loss as a smooth piece plus a kink,
\begin{align}
\label{eq:gap}
    f(\bm{x}_i,\bm{z},\bm{c})=\ell_1(\bm{z},\bm{c})+\bigl(\Delta(\bm{z},\bm{c})\bigr)_+,
    \qquad
    \Delta(\bm{z},\bm{c}):=\ell_2(\bm{z},\bm{c})-\ell_1(\bm{z},\bm{c})=\bm\alpha(\bm{z})^\top\bm{c}+\beta(\bm{z}),
\end{align}
with $\bm\alpha:=\bm{a}_2-\bm{a}_1$ affine in $\bm{z}$ and $\beta:=b_2-b_1$. Taking one derivative gives $\nabla_{\bm{z}}\mathbb{E}[f]=\mathbb{E}[\nabla_{\bm{z}}\ell_1]+\mathbb{E}[\bm{1}\{\Delta>0\}\nabla_{\bm{z}}\Delta]$, as in Step 1.
Differentiating once more gives the within-piece Hessian and
a boundary contribution from the change in
$\bm{1}\{\Delta>0\}$. Under the boundary regularity in \Cref{ass:regK}(vi),
this gives:
\begin{align}
\label{eq:hessian_two_piece}
    \nabla^2_{\bm{z}\bm{z}}\mathbb{E}\bigl[f(\bm{x}_i,\bm{z},\tilde{\bm{c}})\bigr]
    =\underbrace{\mathbb{E}\bigl[\nabla^2_{\bm{z}\bm{z}}f(\bm{x}_i,\bm{z},\tilde{\bm{c}})\bigr]}_{\text{curvature of the pieces}}
    +\underbrace{p_{\Delta}(0)\;\mathbb{E}\bigl[\nabla_{\bm{z}}\Delta\,\nabla_{\bm{z}}\Delta^\top\bigm|\Delta=0\bigr]}_{\text{curvature created by switching}},
\end{align}
where $\nabla_{\bm{z}}\Delta=\bm{A}_{\Delta}^\top\bm{c}+\nabla_{\bm{z}}\beta(\bm{z})$ with $\bm{A}_{\Delta}:=\nabla_{\bm{z}}\bm\alpha(\bm{z})$ constant, and $\nabla^2_{\bm{z}\bm{z}}f=\nabla^2_{\bm{z}\bm{z}}b_{k(\tilde{\bm{c}})}$ because $\bm{a}_k(\bm{x}_i,\cdot)$ is affine. The second term is a conditional second moment, hence positive semidefinite. So averaging over $\tilde{\bm{c}}$ smooths the kink of the maximum and the resulting rounding is genuine curvature.
 
\paragraph{Step 5: radius term.}
With the ground metric in \Cref{eq:ent_reg_ot_cost} and, by \Cref{ass:regK}(vi), a unique maximizing index $k^*$ with $\bm{a}_{k^*}(\bm{x}_i,\bm{z}^*)\neq\bm{0}$, the term $L(\bm{x}_i,\bm{z})=\|\bm{a}_{k^*}(\bm{x}_i,\bm{z})\|_2$ is smooth near $\bm{z}^*$. Writing $\bm{a}_{k^*}:=\bm{a}_{k^*}(\bm{x}_i,\bm{z}^*)$ and $\bm{A}_{k^*}:=\nabla_{\bm{z}}\bm{a}_{k^*}(\bm{x}_i,\bm{z})\in\mathbb{R}^{n_c\times n_z}$, which is constant because $\bm{a}_{k^*}(\bm{x}_i,\cdot)$ is affine,
\begin{align}
\label{eq:grad_L}
    \nabla_{\bm{z}}L=\bm{A}_{k^*}^\top\frac{\bm{a}_{k^*}}{\|\bm{a}_{k^*}\|_2},
    \qquad
    \nabla^2_{\bm{z}\bm{z}}L=\frac{1}{\|\bm{a}_{k^*}\|_2}\,\bm{A}_{k^*}^\top\Bigl(\bm{I}_{n_c}-\frac{\bm{a}_{k^*}\bm{a}_{k^*}^\top}{\|\bm{a}_{k^*}\|_2^{2}}\Bigr)\bm{A}_{k^*}\;\succeq\;\bm{0} .
\end{align}
The projector in (\ref{eq:grad_L}) shows that the radius term is flat along the directions that only rescale $\bm{a}_{k^*}$.
 
\paragraph{Step 6: computing the gradient in practice.}
Eliminating the multiplier block in (\ref{eq:dzdtheta_w1_app}) gives the equivalent projected form
\begin{align*}
    \frac{\mathrm{d}\bm{z}^*_{\theta}}{\mathrm{d}\theta}
    =-\Bigl(\bm{H}_1^{-1}-\bm{H}_1^{-1}\bm{J}_{g,\mathcal{A}}^\top\bigl(\bm{J}_{g,\mathcal{A}}\bm{H}_1^{-1}\bm{J}_{g,\mathcal{A}}^\top\bigr)^{-1}\bm{J}_{g,\mathcal{A}}\bm{H}_1^{-1}\Bigr)\bigl(\bm{T}_1+\bm{T}_2\bigr),
\end{align*}
valid when $\bm{H}_1\succ\bm{0}$, from which $\bm{J}_{g,\mathcal{A}}\,\mathrm{d}\bm{z}^*_{\theta}/\mathrm{d}\theta=\bm{0}$: the active constraints stay satisfied to first order, a useful check on an implementation. The following identity concerns the population mixed derivative
$\bm{T}_1$. The finite-particle implementation is described
separately below.
 {
For $N_{\mathrm{K}}=2$, write
$\tilde{\bm{c}}=f_\theta^{-1}(\bm{h};\bm{x}_i)$ and
$\bm{J}:=\partial\tilde{\bm{c}}/\partial\theta$.
Differentiating the first-derivative expression in Step 4
with respect to $\theta$, while holding $\bm{z}$ fixed, gives
\begin{align}
\label{eq:mixed_two_piece}
\bm{T}_1
&=
\mathbb{E}\!\left[
  \nabla_{\bm{c}}\nabla_{\bm{z}}
  \ell_{k(\tilde{\bm{c}})}(\bm{z}^*,\tilde{\bm{c}})
  \,\bm{J}
\right]
+
p_{\Delta}(0)\,
\mathbb{E}\!\left[
  \nabla_{\bm{z}}\Delta\,
  \bm{\alpha}(\bm{z}^*)^\top\bm{J}
  \,\middle|\,\Delta=0
\right].
\end{align}
Here $\Delta$ and its derivatives are evaluated at
$(\bm{z}^*,\tilde{\bm{c}})$.
The second term accounts for probability moving across
the switching boundary.
For the finite-particle calculation, we use the epigraph
formulation
\begin{align}
\label{eq:empirical_w1_epigraph}
\min_{\bm{z},\bm{u}}\quad&
  \frac1M\sum_{m=1}^{M}u_m
  +\rho_\theta L(\bm{x}_i,\bm{z})
\nonumber\\
\text{subject to}\quad&
  \bm{g}(\bm{x}_i,\bm{z})\le\bm{0},
\nonumber\\
&u_m\ge
  \ell_k\bigl(\bm{z},\tilde{\bm{c}}_i^m(\theta)\bigr),
  \qquad
  m=1,\ldots,M,\quad k=1,\ldots,N_{\mathrm{K}}.
\end{align}
We differentiate this program using CVXPYLayers, with the latent draws fixed during differentiation. The differentiated conic system includes all branch
epigraph constraints and their dual variables. 
Under the corresponding local regularity conditions (\Cref{ass:regK}), this computes the derivative of the finite-particle  optimal solution map.
It does not estimate the population mixed derivative by averaging within-piece derivatives.
}

\subsection{Computation of the Gradient of the Optimal \texorpdfstring{$W_2$}{W2} DRO Decision with Respect to \texorpdfstring{$\theta$}{theta}}
\label[appendix]{subsec:grad-w2}

The $W_2^2$ case follows the same six steps once the scalar dual variable $\lambda$ of \Cref{prop:reform_w2} is treated as part of the decision, so we only record what changes. Recall $q_k(\bm{z})=\|\bm{a}_k(\bm{x}_i,\bm{z})\|_{2}^2$ and $F(\bm{z},\lambda,\bm{c})=\max_k\{\ell_k(\bm{z},\bm{c})+q_k(\bm{z})/(4\lambda)\}$, and write $\bm{w}:=(\bm{z},\lambda)$.
 
\paragraph{Optimality conditions.}
Restrict attention to an attained solution of \eqref{eq:reform_dro_w2} with $\lambda^*>0$. A nonzero slope $\bm a_k(\bm x_i,\bm z^*)$ guarantees this interior condition.
Assume the local regularity conditions of \Cref{ass:regK} for the augmented variable $\bm w=(\bm z,\lambda)$. Use the augmented Lagrangian Hessian in the second-order condition and the gap between the two augmented pieces in the boundary condition when $N_{\mathrm K}=2$.
The constraint on $\lambda$ is inactive. Writing $k(\tilde{\bm c})$ for the almost surely unique active piece, the stationarity equations are
\begin{align*}
    \nabla_{\bm{z}}\Phi_2+\bm{J}_{g,\mathcal{A}}^\top\bm\nu_{\mathcal{A}}=\mathbb{E}\Bigl[\nabla_{\bm{z}}\ell_{k(\tilde{\bm{c}})}(\bm{z},\tilde{\bm{c}})+\frac{\nabla_{\bm{z}}q_{k(\tilde{\bm{c}})}(\bm{z})}{4\lambda}\Bigr]+\bm{J}_{g,\mathcal{A}}^\top\bm\nu_{\mathcal{A}}=\bm{0},
    \qquad
    \partial_{\lambda}\Phi_2=\rho_{\theta}-\frac{\mathbb{E}\bigl[q_{k(\tilde{\bm{c}})}(\bm{z})\bigr]}{4\lambda^{2}}=0 .
\end{align*}
The second equation is the scalar condition that sizes the quadratic penalty.
 
\paragraph{Differentiation.}
With $\bm{y}:=(\bm{z},\lambda,\bm\nu_{\mathcal{A}})$ and $\bm{K}:=[\nabla_{\bm{z}}\Phi_2+\bm{J}_{g,\mathcal{A}}^\top\bm\nu_{\mathcal{A}};\ \partial_{\lambda}\Phi_2;\ \bm{g}_{\mathcal{A}}]$, the same implicit differentiation gives
\begin{align}
\label{eq:dzdtheta_w2_app}
    \frac{\mathrm{d}\bm{z}^*_{\theta}}{\mathrm{d}\theta}
    =-\begin{bmatrix}\bm{I}_{n_z} & \bm{0} & \bm{0}\end{bmatrix}
    \begin{bmatrix}
    \bm{H}_2 & \bm{h}_{\bm{z}\lambda} & \bm{J}_{g,\mathcal{A}}^\top\\[2pt]
    \bm{h}_{\bm{z}\lambda}^\top & h_{\lambda\lambda} & \bm{0}\\[2pt]
    \bm{J}_{g,\mathcal{A}} & \bm{0} & \bm{0}
    \end{bmatrix}^{-1}
    \begin{bmatrix}\bm{T}_1^{(2)}\\[2pt] \bm{T}_2^{(2)}\\[2pt] \bm{0}\end{bmatrix},
\end{align}
with everything evaluated at $(\bm{z}^*,\lambda^*,\bm\nu^*_{\mathcal{A}},\theta)$ and
\begin{align}
\label{eq:blocks_w2}
    \bm{H}_2&=\nabla^2_{\bm{z}\bm{z}}\mathbb{E}\bigl[F\bigr]+\sum_{j\in\mathcal{A}}\nu_j^*\nabla^2_{\bm{z}\bm{z}}g_j(\bm{x}_i,\bm{z}^*),
    \qquad
    \bm{h}_{\bm{z}\lambda}=\nabla^2_{\bm{z}\lambda}\mathbb{E}\bigl[F\bigr],
    \qquad
    h_{\lambda\lambda}=\partial^2_{\lambda\lambda}\mathbb{E}\bigl[F\bigr],\nonumber\\
    \quad &\begin{bmatrix}
  \bm{T}^{(2)}_1\\[2pt]
  \bm{T}^{(2)}_2
\end{bmatrix}
=
\left.
\frac{\partial}{\partial\theta}
\mathbb{E}_{\tilde{\bm{c}}\sim P_{\theta,i}}
\bigl[\nabla_{\bm{w}}F(\bm{w},\tilde{\bm{c}})\bigr]
\right|_{\bm{w}=(\bm{z}^*,\lambda^*)}
+
\begin{bmatrix}
  \bm{0}_{n_z\times n_\theta}\\[2pt]
  (\nabla_\theta\rho_\theta)^\top
\end{bmatrix}.
\end{align}
 
\paragraph{The second derivatives.}
The rule (\ref{eq:hessian_two_piece}) of Step 4 applies unchanged with $\bm{w}=(\bm{z},\lambda)$ in place of $\bm{z}$ and with the gap $\Delta$ of (\ref{eq:gap}) replaced by $\Delta+\bigl(q_2(\bm{z})-q_1(\bm{z})\bigr)/(4\lambda)$: the second derivative of $\mathbb{E}[F]$ is the expectation of the second derivative of the active piece plus the switching term. The piecewise part uses
\begin{align*}
    \nabla^2_{\bm{z}\bm{z}}h_k=\nabla^2_{\bm{z}\bm{z}}b_k+\frac{\nabla^2_{\bm{z}\bm{z}}q_k}{4\lambda},
    \qquad
    \nabla^2_{\bm{z}\lambda}h_k=-\frac{\nabla_{\bm{z}}q_k}{4\lambda^{2}},
    \qquad
    \partial^2_{\lambda\lambda}h_k=\frac{q_k}{2\lambda^{3}},
\end{align*}
where $h_k(\bm{w},\bm{c}):=\ell_k(\bm{z},\bm{c})+q_k(\bm{z})/(4\lambda)$ and $\nabla^2_{\bm{z}\bm{z}}q_k=2\bm{A}_k^\top\bm{A}_k$ for the Euclidean metric.
 \paragraph{Population derivatives and implementation.}
The $\theta$-derivatives in (\ref{eq:blocks_w2}) are partial
derivatives with $(\bm{z},\lambda)$ held fixed. They include
switching contributions analogous to
(\ref{eq:mixed_two_piece}), with
$\bm{w}=(\bm{z},\lambda)$ and gap $h_2-h_1$.
In implementation, we differentiate the finite-particle
epigraph program using CVXPYLayers, with constraints
$u_m\ge h_k(\bm{w},\tilde{\bm{c}}_i^m(\theta))$ for every
particle and branch. The differentiated conic system
includes these constraints and their dual variables.
Under the corresponding local regularity conditions,
this computes the derivative of the finite-particle
optimal solution map, without explicitly estimating
the population boundary term.
\paragraph{Where the radius enters.}
Comparing (\ref{eq:blocks_w1}) and (\ref{eq:blocks_w2}), $\nabla_{\theta}\rho_{\theta}$ enters the $W_1$ system through the stationarity condition in $\bm{z}$, whereas in the $W_2^2$ system it enters only the scalar $\lambda$-row and reaches $\bm{z}^*$ through the coupling block $\bm{h}_{\bm{z}\lambda}$: a change of the calibrated radius first resizes the quadratic penalty and only then moves the decision. In \eqref{eq:blocks_w2}, the law derivative can appear in both rows, while the radius derivative appears only in the $\lambda$ row. Finally, if $N_{\mathrm{K}}=1$, the variable $\lambda$ can be eliminated beforehand and (\ref{eq:dzdtheta_w2_app}) reduces to (\ref{eq:dzdtheta_w1_app}) with $L(\bm{x}_i,\bm{z})=\|\bm{a}_1(\bm{x}_i,\bm{z})\|_{2}$, $\rho_{\theta}$ replaced by $\sqrt{\rho_{\theta}}$ and $\nabla_{\theta}\rho_{\theta}$ by $\nabla_{\theta}\rho_{\theta}/(2\sqrt{\rho_{\theta}})$.

\subsection{Computation of the Gradient of the Nonconformity Score \texorpdfstring{$\frac{\mathrm{d} s\bigl(\widehat{P}_{\star,i},\widehat{P}_{\theta,i}\bigr)}{\mathrm{d} \theta}$}{ds(P-hat(star,i), P-hat(theta,i))/dtheta}}
\label[appendix]{subsec:grad-nonconformity}

The quantile derivative (\ref{eq:grad_quantile}) requires the derivative of the nonconformity score with respect to the distribution predictor's parameter. We derive it here for $\mathrm{SD}_{\epsilon}^1$ and the $\mathrm{SD}_{\epsilon}^2$ version is recorded in \Cref{cor:grad_sinkhorn_w2}.
 
\paragraph{Setup.}
Fix a calibration point, whose feature is $\bm{x}_i$, recall $\widehat{P}_{\star,i}=\frac1S\sum_{j=1}^S\delta_{\bm{c}_i^j}$ is the empirical measure of the target distribution.
Sampling from a CNF is performed by drawing a latent variable and inverting the
flow, $\tilde{\bm{c}}=f_\theta^{-1}(\bm{h};\bm{x}_i)$ with $\bm{h}\sim p_{\bm{h}}$.
We draw the $M$ latent variables once and hold them fixed during differentiation,
\begin{equation}
    \bm{h}_i^1,\ldots,\bm{h}_i^M\stackrel{\mathrm{i.i.d.}}{\sim}p_{\bm{h}},
    \qquad
    \tilde{\bm{c}}_i^m(\theta):=f_\theta^{-1}(\bm{h}_i^m;\bm{x}_i),
    \qquad
    \widehat{P}_{\theta,i}=\frac1M\sum_{m=1}^M\delta_{\tilde{\bm{c}}_i^m(\theta)} ,
    \label{eq:reparam_particles}
\end{equation}

Write $\bm{J}^m :=\frac{\partial\,f_\theta^{-1}(\bm{h}_i^m;\bm{x}_i)}{\partial\theta}\in\mathbb{R}^{n_c\times n_\theta}$, where $n_{\theta}$is the dimension of $\theta$. Let $\bm{a}=\bm{1}_S/S$ and $\bm{b}=\bm{1}_M/M$ be the two weight vectors.

Two observations reduce the whole computation to differentiating a cost matrix. First, the latent variables in (\ref{eq:reparam_particles}) are frozen, so $\theta$ moves the locations of the samples $\widehat{P}_{\theta,i}$ is composed of, but not their weights. This means $\bm{a}$ and $\bm{b}$ are independent of $\theta$. Second, the term
$\mathrm{OT}_{\epsilon}^1(\widehat{P}_{\star,i}, \widehat{P}_{\star,i})$ in (\ref{eq:debiased_sinkhorn_div}) involves only the observed samples and is constant in
$\theta$. Therefore, the entire dependence sits in the two cost matrices
\begin{equation*}
    \mathsf{C}^{SM}_{jm}(\theta):=\bigl\|\bm{c}_i^j-\tilde{\bm{c}}_i^m(\theta)\bigr\|_2,
    \qquad
    \mathsf{C}^{MM}_{m\ell}(\theta):=\bigl\|\tilde{\bm{c}}_i^m(\theta)-\tilde{\bm{c}}_i^\ell(\theta)\bigr\|_2 .
\end{equation*}
 
\begin{lemma}[Envelope formula]
\label{lem:envelope_ot}
Fix $\epsilon>0$ and probability weight vectors $\bm{a}\in\mathbb{R}^{S}$,
$\bm{b}\in\mathbb{R}^{M}$ and for $\mathsf{C}\in\mathbb{R}^{S\times M}$ define
\[
    \Phi_\epsilon(\mathsf{C})
    :=\min_{\pi\in\Pi(\bm{a},\bm{b})}
      \Bigl\{\langle\pi,\mathsf{C}\rangle+\epsilon\,\KL\!\left(\pi\,\|\,\bm{a}\bm{b}^\top\right)\Bigr\},
    \qquad
    \Pi(\bm{a},\bm{b})=\{\pi\ge\bm{0}:\pi\bm{1}_M=\bm{a},\ \pi^\top\bm{1}_S=\bm{b}\}.
\]
Then the minimizer $\pi^\star(\mathsf{C})$ is unique and
$\Phi_\epsilon$ is differentiable on $\mathbb{R}^{S\times M}$ with
\begin{equation}
    \frac{\partial\Phi_\epsilon}{\partial\mathsf{C}_{jm}}(\mathsf{C})
    =\pi^\star_{jm}(\mathsf{C}).
    \label{eq:envelope_ot}
\end{equation}
\end{lemma}
 
\begin{proof}
The set $\Pi(\bm{a},\bm{b})$ is nonempty, convex, and compact and, on it
$\pi\mapsto\langle\pi,\mathsf{C}\rangle+\epsilon\KL(\pi\|\bm{a}\bm{b}^\top)$ is
continuous and strictly convex. Hence $\pi^\star(\mathsf{C})$ exists and is unique.
Write $\pi_0=\pi^\star(\mathsf{C})$ and $\pi_1=\pi^\star(\mathsf{C}')$. Using
$\pi_0$ as a feasible point for $\mathsf{C}'$ and optimality of $\pi_1$ for $\mathsf{C}'$ together with feasibility of $\pi_1$ for $\mathsf{C}$,
\[
    \langle\pi_1,\mathsf{C}'-\mathsf{C}\rangle
    \;\le\;\Phi_\epsilon(\mathsf{C}')-\Phi_\epsilon(\mathsf{C})
    \;\le\;\langle\pi_0,\mathsf{C}'-\mathsf{C}\rangle ,
\]
so that
$\bigl|\Phi_\epsilon(\mathsf{C}')-\Phi_\epsilon(\mathsf{C})-\langle\pi_0,\mathsf{C}'-\mathsf{C}\rangle\bigr|
\le\|\pi_0-\pi_1\|_F\,\|\mathsf{C}'-\mathsf{C}\|_F$. It remains to check that
$\pi_1\to\pi_0$ as $\mathsf{C}'\to\mathsf{C}$: any accumulation point $\bar\pi$
of the minimizers along a sequence $\mathsf{C}'\to\mathsf{C}$ exists by
compactness and by joint continuity of the objective, is a minimizer for
$\mathsf{C}$. Hence it equals $\pi_0$ by uniqueness. The remainder is therefore
$o(\|\mathsf{C}'-\mathsf{C}\|_F)$, which is (\ref{eq:envelope_ot}).
\end{proof}
 
Applying \Cref{lem:envelope_ot} to the two
$\theta$-dependent terms of (\ref{eq:debiased_sinkhorn_div}) gives the gradient of $\mathrm{SD}_{\epsilon}^1$.
 
\begin{proposition}[Derivative of $\mathrm{SD}_{\epsilon}^1$]
\label{prop:grad_sinkhorn}
Let $\theta$ make each $\theta\mapsto\tilde{\bm{c}}_i^m(\theta)$ differentiable and the $S+M$ points
$\bm{c}_i^{1:S},\tilde{\bm{c}}_i^{1:M}(\theta)$ are pairwise distinct except for samples $\bm{c}_i^{1:S}$. Let
$\pi^{SM,\star}\in\Pi(\widehat{P}_{\star,i},\widehat{P}_{\theta,i})$ and
$\pi^{MM,\star}\in\Pi(\widehat{P}_{\theta,i},\widehat{P}_{\theta,i})$ be the optimal plans of
$\mathrm{OT}_{\epsilon}^1(\widehat{P}_{\star,i},\widehat{P}_{\theta,i})$ and
$\mathrm{OT}_{\epsilon}^1(\widehat{P}_{\theta,i},\widehat{P}_{\theta,i})$. Then
$s(\widehat{P}_{\star,i},\widehat{P}_{\theta,i})=\mathrm{SD}_{\epsilon}^1(\widehat{P}_{\star,i},\widehat{P}_{\theta,i})$ is
differentiable at $\theta$, with
\begin{equation}
    \frac{\mathrm{d}\,s\bigl(\widehat{P}_{\star,i},\widehat{P}_{\theta,i}\bigr)}{\mathrm{d}\theta}
    =\sum_{m=1}^{M}\bigl(\bm{J}^m\bigr)^{\!\top}\bm{g}^m,
    \qquad
    \bm{g}^m
    :=\sum_{j=1}^{S}\pi^{SM,\star}_{jm}\,
        \frac{\tilde{\bm{c}}_i^m-\bm{c}_i^j}{\|\tilde{\bm{c}}_i^m-\bm{c}_i^j\|_2}
      -\sum_{\ell\ne m}\pi^{MM,\star}_{m\ell}\,
        \frac{\tilde{\bm{c}}_i^m-\tilde{\bm{c}}_i^\ell}{\|\tilde{\bm{c}}_i^m-\tilde{\bm{c}}_i^\ell\|_2}.
    \label{eq:grad_sinkhorn}
\end{equation}
If in addition $p_{\bm{h}}$ is nonatomic, then for every fixed $\theta$ the
hypotheses hold with probability one over the draw of $\bm{h}_i^{1:M}$.
\end{proposition}
 
\begin{proof}
The Euclidean norm is differentiable away
from the origin. Under the stated distinctness the chain rule gives,
\[
    \frac{\partial\mathsf{C}^{SM}_{jm}}{\partial\theta}
    =\bigl(\bm{J}^m\bigr)^{\!\top}\bm{u}^{SM}_{jm},
    \qquad
    \frac{\partial\mathsf{C}^{MM}_{m\ell}}{\partial\theta}
    =\bigl(\bm{J}^m-\bm{J}^\ell\bigr)^{\!\top}\bm{u}^{MM}_{m\ell}
    \quad(m\ne\ell),
\]
where $\bm{u}^{SM}_{jm}$ and $\bm{u}^{MM}_{m\ell}$ are the two unit vectors
appearing in (\ref{eq:grad_sinkhorn}). The diagonal entries
$\mathsf{C}^{MM}_{mm}\equiv0$ are constant in $\theta$. No convention at
coincident points is needed.
 
Composing with (\ref{eq:envelope_ot}) and
the fact that $\mathsf{C}(\cdot)$ is differentiable with respect to $\theta$,
\begin{align}
    \frac{\mathrm{d}}{\mathrm{d}\theta}\,\mathrm{OT}_{\epsilon}^1\bigl(\widehat{P}_{\star,i},\widehat{P}_{\theta,i}\bigr)
    &=\sum_{j=1}^{S}\sum_{m=1}^{M}\pi^{SM,\star}_{jm}\bigl(\bm{J}^m\bigr)^{\!\top}\bm{u}^{SM}_{jm},
    \label{eq:grad_sinkhorn_cross}\\
    \frac{\mathrm{d}}{\mathrm{d}\theta}\,\mathrm{OT}_{\epsilon}^1\bigl(\widehat{P}_{\theta,i},\widehat{P}_{\theta,i}\bigr)
    &=\sum_{m\ne\ell}\pi^{MM,\star}_{m\ell}\bigl(\bm{J}^m-\bm{J}^\ell\bigr)^{\!\top}\bm{u}^{MM}_{m\ell}.
    \label{eq:grad_sinkhorn_self}
\end{align}
 
$\mathsf{C}^{MM}$ is symmetric. $\Pi(\bm{b},\bm{b})$ is closed under transposition and
$\KL(\pi^\top\|\bm{b}\bm{b}^\top)=\KL(\pi\|\bm{b}\bm{b}^\top)$. So
$\pi\mapsto\pi^\top$ maps minimizers to minimizers and the uniqueness forces
$\pi^{MM,\star}=(\pi^{MM,\star})^\top$. Since $\bm{u}^{MM}_{\ell m}=-\bm{u}^{MM}_{m\ell}$, the two halves of
(\ref{eq:grad_sinkhorn_self}) coincide and the sum is $2\sum_{m\ne\ell}\pi^{MM,\star}_{m\ell}(\bm{J}^m)^{\!\top}\bm{u}^{MM}_{m\ell}$.
Substituting (\ref{eq:grad_sinkhorn_cross}) and (\ref{eq:grad_sinkhorn_self}) in
(\ref{eq:debiased_sinkhorn_div}), whose second term is constant in $\theta$,
the factor $\tfrac12$ cancels the doubling and yields
(\ref{eq:grad_sinkhorn}).
 
If $p_{\bm{h}}$ is nonatomic then so is
${P}_{\theta}(\cdot\mid\bm{x}_i)$, because $f_\theta^{-1}(\cdot\,;\bm{x}_i)$
is injective and the preimage of a point is at most a point. Hence
$\mathbb{P}\{\tilde{\bm{c}}_i^m=\bm{c}_i^j\}=0$ for all $j,m$ and
$\mathbb{P}\{\tilde{\bm{c}}_i^m=\tilde{\bm{c}}_i^\ell\}=0$ for $m\ne\ell$ by
independence. A finite union of null events is null.
\end{proof}
 
Since both terms in $\bm{g}^m$ are convex combinations of unit vectors with total mass
$\sum_{j}\pi^{SM,\star}_{jm}=\sum_{\ell}\pi^{MM,\star}_{m\ell}=\frac1M$,
\begin{equation*}
    \bigl\|\bm{g}^m\bigr\|_2\le\frac{2}{M},
    \qquad
    \left\|\frac{\mathrm{d}\,s(\widehat{P}_{\star,i},\widehat{P}_{\theta,i})}{\mathrm{d}\theta}\right\|_2
    \;\le\;2\max_{1\le m\le M}\bigl\|\bm{J}^m\bigr\|_{2}.
\end{equation*}
Therefore, the score supplies a bounded training signal on any support, with no
dependence on $\epsilon$ or on the distance between $\widehat{P}_{\star,i}$ and
$\widehat{P}_{\theta,i}$.
 
\begin{corollary}[Derivative of $\mathrm{SD}_{\epsilon}^2$]
\label{cor:grad_sinkhorn_w2}
For $\mathrm{SD}_{\epsilon}^2$ defined by
(\ref{eq:debiased_sinkhorn_div}) and (\ref{eq:ent_reg_ot_cost}), the nonconformity score is differentiable wherever each $\theta\mapsto\tilde{\bm{c}}_i^m(\theta)$ is, with
no distinctness requirement, and
\begin{equation}
    \frac{\mathrm{d}\,\mathrm{SD}_{\epsilon}^2\bigl(\widehat{P}_{\star,i},\widehat{P}_{\theta,i}\bigr)}{\mathrm{d}\theta}
    =\frac{2}{M}\sum_{m=1}^{M}\bigl(\bm{J}^m\bigr)^{\!\top}
      \bigl(\bar{\bm{c}}^{\,m}_{M}-\bar{\bm{c}}^{\,m}_{S}\bigr),
    \qquad
    \begin{aligned}
    \bar{\bm{c}}^{\,m}_{M}&:=M\sum_{\ell=1}^{M}\pi^{MM,\star}_{m\ell}\,\tilde{\bm{c}}_i^\ell,\\
    \bar{\bm{c}}^{\,m}_{S}&:=M\sum_{j=1}^{S}\pi^{SM,\star}_{jm}\,\bm{c}_i^j .
    \end{aligned}
    \label{eq:grad_sinkhorn_w2}
\end{equation}
\end{corollary}
 
\begin{proof}
Repeat the proof with
$\partial_\theta\|\bm{c}_i^j-\tilde{\bm{c}}_i^m\|_2^2
=2(\bm{J}^m)^{\!\top}(\tilde{\bm{c}}_i^m-\bm{c}_i^j)$, which is smooth
everywhere. In $\bm{g}^m$ the two copies of $\tilde{\bm{c}}_i^m$ are multiplied
by the column sums $\frac1M$ of the two plans and cancel, leaving the
difference of the two barycentric projections in
(\ref{eq:grad_sinkhorn_w2}).
\end{proof}
 
\begin{remark}[Implementation]
\label{rem:grad_sinkhorn_impl}
Equations (\ref{eq:grad_sinkhorn}) and (\ref{eq:grad_sinkhorn_w2}) are the form
we implement, namely run the Sinkhorn iterations to convergence, detach
$\pi^{SM,\star}$ and $\pi^{MM,\star}$ from the computational graph, and
backpropagate the $M$ vectors $\bm{g}^m$ through the flow. The Jacobians
$\bm{J}^m$ are never formed. Only the products $(\bm{J}^m)^{\!\top}\bm{g}^m$ are
needed, at the cost of one reverse pass. Differentiating through the Sinkhorn
iterations returns the same limit but is exact only at convergence and stores
every iterate.
\end{remark}
 
\begin{remark}[Other distribution predictors]
\label{rem:grad_sinkhorn_other}
For a CDM, the same calculation applies with fixed latent noise under the differentiability conditions above. For the GMDN in \eqref{eq:GMDN}, we hold the sampled component assignments fixed during a gradient step and differentiate through the Gaussian draws. This gives a pathwise derivative conditional on the assignments.
When the mixture weights depend on $\theta$, this update is a surrogate for the gradient of the expected training loss. It omits the effect of $\theta$ on the probabilities of the assignments. An exact expectation-gradient formula also includes the corresponding categorical score-function term.
\end{remark}

\newpage

\section{Reformulation of Mean-Risk Optimization as Distributionally Robust Optimization}
\label[appendix]{app:reform_mean-risk_dro}

Fix $p\in\{1,2\}$ and assume that
$P_{\theta}(\cdot\mid\bm{x})\in\mathcal{P}_{1,2}(\mathbb{R}^{n_c})$.
Define the Wasserstein ambiguity set
\begin{align}
\label{eq:portfolio_wasserstein_set}
    \mathcal{U}_{\theta}(\bm{x};\rho_\theta)
    :=
    \left\{
        Q\in\mathcal{P}_{1,2}(\mathbb{R}^{n_c})
        :
        W_p^p\left(
            Q,P_{\theta}(\cdot\mid\bm{x})
        \right)
        \leq \rho_\theta
    \right\}.
\end{align}
Thus, $p=1$ corresponds to a Wasserstein-1 ambiguity set, whereas
$p=2$ corresponds to an ambiguity set defined using the squared
Wasserstein-2 distance.

For portfolio allocation in \Cref{sec:exper}, we use a weighted sum of the mean and the conditional value-at-risk (CVaR)
of the portfolio loss $-\bm{c}^\top\bm{z}$ as the objective function. The optimization formulation of the portfolio allocation is then
\begin{align}
\label{eq:mean-risk_opt}
    J_p^{*}
    :=
    \min_{\substack{
        \bm{z}\\
        0.99\leq\bm{1}^\top\bm{z}\leq1,\;
        \bm{z}\geq\bm{0}
    }}
    \sup_{Q\in\mathcal{U}_{\theta}(\bm{x};\rho_\theta)}
    \left\{
        \mathbb{E}_{\bm{c}\sim Q}
        \left[-\bm{c}^\top\bm{z}\right]
        +
        \beta\operatorname{CVaR}_{\alpha}^{Q}
        \left(-\bm{c}^\top\bm{z}\right)
    \right\},
\end{align}
where $\alpha\in(0,1)$ denotes the upper-tail probability in the CVaR,
so that the associated confidence level is $1-\alpha$, and
$\beta>0$ is a weight parameter controlling risk aversion. The objective
in \eqref{eq:mean-risk_opt} balances expected performance and the risk
associated with losses in the adverse tail of the candidate distributions
\citep{rockafellar2000optimization,kuhn2019wasserstein}.

Using
\begin{align}
\operatorname{CVaR}_{\alpha}^{Q}
\left(-\bm{c}^\top\bm{z}\right)
=
\inf_{t\in\mathbb{R}}
\mathbb{E}_{\bm{c}\sim Q}
\left[
    t
    +
    \frac{1}{\alpha}
    \left(-\bm{c}^\top\bm{z}-t\right)_+
\right],
\qquad
(u)_+:=\max\{u,0\},
\end{align}
for any fixed $Q$ and $\bm{z}$, we obtain
\begin{align}
\label{eq:mean_cvar_inside_exp}
    &\mathbb{E}_{\bm{c}\sim Q}
    \left[-\bm{c}^\top\bm{z}\right]
    +
    \beta\operatorname{CVaR}_{\alpha}^{Q}
    \left(-\bm{c}^\top\bm{z}\right)
    \nonumber\\
    &\qquad=
    \inf_{t\in\mathbb{R}}
    \mathbb{E}_{\bm{c}\sim Q}
    \left[
        -\bm{c}^\top\bm{z}
        +\beta t
        +\frac{\beta}{\alpha}
        \left(-\bm{c}^\top\bm{z}-t\right)_+
    \right].
\end{align}

For fixed $\bm{z}$, define
\begin{align*}
    \Phi_{\bm{z}}(Q,t)
    :=
    \mathbb{E}_{\bm{c}\sim Q}
    \left[
        -\bm{c}^\top\bm{z}
        +\beta t
        +\frac{\beta}{\alpha}
        \left(-\bm{c}^\top\bm{z}-t\right)_+
    \right].
\end{align*}
The ambiguity set $\mathcal{U}_{\theta}(\bm{x};\rho_\theta)$ is
convex, $\Phi_{\bm{z}}(Q,t)$ is affine and continuous in $Q$ with
respect to the $W_p$ topology, and it is convex and continuous in $t$.
Moreover, the distributions in
$\mathcal{U}_{\theta}(\bm{x};\rho_\theta)$ have uniformly bounded
first moments. Consequently, $t$ can be restricted to a sufficiently
large compact interval without changing either side of the minimax
identity. The minimax theorem therefore gives
\begin{align}
\label{eq:mean_risk_minimax}
    \sup_{Q\in\mathcal{U}_{\theta}(\bm{x};\rho_\theta)}
    \inf_{t\in\mathbb{R}}
    \Phi_{\bm{z}}(Q,t)
    =
    \inf_{t\in\mathbb{R}}
    \sup_{Q\in\mathcal{U}_{\theta}(\bm{x};\rho_\theta)}
    \Phi_{\bm{z}}(Q,t).
\end{align}
Therefore, \eqref{eq:mean-risk_opt} is equivalent to
\begin{align}
\label{eq:mean_risk_dro_reformulation}
    J_p^{*}
    =
    \min_{\substack{
        \bm{z},\,t\in\mathbb{R}\\
        0.99\leq\bm{1}^\top\bm{z}\leq1,\;
        \bm{z}\geq\bm{0}
    }}
    \sup_{Q\in\mathcal{U}_{\theta}(\bm{x};\rho_\theta)}
    \mathbb{E}_{\bm{c}\sim Q}
    \left[
        -\bm{c}^\top\bm{z}
        +\beta t
        +\frac{\beta}{\alpha}
        \left(-\bm{c}^\top\bm{z}-t\right)_+
    \right].
\end{align}

In portfolio allocation, define the augmented decision variable
$\bar{\bm{z}}:=(\bm{z},t)$. The task loss in
\eqref{eq:blo-drdfl} is then
\begin{align}
\label{eq:portfolio_task_loss}
    f(\bm{x},\bar{\bm{z}},\bm{c})
    :=
    -\bm{c}^\top\bm{z}
    +\beta t
    +\frac{\beta}{\alpha}
    \left(-\bm{c}^\top\bm{z}-t\right)_+ .
\end{align}
This function is convex in $\bar{\bm{z}}=(\bm{z},t)$ and piecewise
affine in $\bm{c}$, since
\begin{align}
    f(\bm{x},\bar{\bm{z}},\bm{c})
    =
    \max\left\{
        -\bm{c}^\top\bm{z}+\beta t,\,
        -\left(1+\frac{\beta}{\alpha}\right)
        \bm{c}^\top\bm{z}
        +
        \beta\left(1-\frac{1}{\alpha}\right)t
    \right\}.
\end{align}
Finally, the portfolio constraints can be represented in the form used
in \eqref{eq:blo-drdfl} by defining
\begin{align}
    \bm{g}(\bm{x},\bar{\bm{z}})
    :=
    \begin{bmatrix}
        \bm{1}^\top\bm{z}-1\\
        0.99-\bm{1}^\top\bm{z}\\
        -\bm{z}
    \end{bmatrix}
    \leq\bm{0}.
\end{align}
These are the constraints used in \Cref{sec:exper}. They are affine and strictly feasible, e.g., at $\bm{z}=(0.995/n_c)\bm{1}$, so \Cref{assum:constr_convex} holds. At most one of the first two constraints can be active, and not all entries of $\bm{z}$ can be zero. Hence the active constraint gradients are linearly independent, as \Cref{ass:regK}(i) requires. With an equality $\bm{1}^\top\bm{z}=1$, written as two inequalities, no strictly feasible point would exist and the two active gradients would be linearly dependent.

\newpage

\section{Details of Experiments}
\label[appendix]{sec:det_exp}

We implement the lower-level DRO in (\ref{eq:blo-drdfl}) as a differentiable optimization layer using CVXPYLayers \citep{agrawal2019differentiable}. Just like other DFL papers, we first pre-train the predictive model in the prediction-focused way for a number of epochs and then further train it end-to-end. 

\subsection{Details of Coverage Validation}
\label[appendix]{sec:det_cov_val}

We test the bounded-support guarantees and their transport-entropy extensions in two settings with known conditional laws.
\begin{itemize}[itemsep = 0mm, topsep = 0mm, leftmargin = 5mm]
    \item\textbf{Distributions.}~$P_{\star,i}$ is either the uniform distribution on the ball of radius $0.25$ centered at $\bm{0}$ or $\mathcal{N}(\bm{0},\sigma^2\bm{I}_{n_c})$ with $\sigma=0.1$.
    $P_{\theta,i}$ is $P_{\star,i}$ shifted by $\beta_i\bm{e}_1$, where $\bm{e}_1$ is the first standard basis vector and $\beta_i:=\beta(\bm{x}_i)\sim\operatorname{Unif}([1,3])$ i.i.d.\ across data points.
    The ball satisfies the bounded-support assumptions of \Cref{thm:coverage,thm:coverage2} with $D=\widehat D=0.5$ and $D_{\mathrm{uni}}=3.5$.
    The Gaussian has unbounded support and uses the transport-entropy radii of \Cref{rem:bey_bounded_support,rem:bey_bounded_support_w2} with $\nu_P=\nu_\theta=\sigma$.
    \item\textbf{Parameters.}~$n_c=5$ with $S=M=1000$, and $n_c=10$ with $S=M=2000$; in both cases $N_{\mathrm{cal}}=500$, $\epsilon=0.01$, and $1-\tau\in\{0.5,0.6,\ldots,0.9,0.95,0.99\}$.
    \item\textbf{Calibration sets.}~We draw calibration sets independently.
    Every data point of every set has its own shift $\beta_i$, $S$ fresh samples from $P_{\star,i}$, and $M$ fresh particles from $P_{\theta,i}$.
    Each set is an independent draw of the calibration sample for the corresponding support setting.
    \item\textbf{Coverage.}~Let $\rho_r$ be the radius calibrated on the $r$-th set.
    The marginal coverage is taken jointly over the calibration sample and the test point.
\end{itemize}
With $s_i:=\mathrm{SD}_{\epsilon}^p(\widehat P_{\star,i},\widehat P_{\theta,i})$, where $p=1$ for $W_1$ and $p=2$ for $W_2^2$, and $k_0:=\lceil(N_{\mathrm{cal}}+1)(1-\tau)\rceil$, we compare four radii:
\begin{enumerate}[label=(\roman*), itemsep = 0mm, topsep = 0mm, leftmargin = 5mm]
    \item\textit{uncorrected SD}: $s_{(k_0)}$;
    \item\textit{SD with entropic correction}: $s_{(k_0)}+\frac{\epsilon}{2}\log(SM)$;
    \item\textit{full radius} $\rho_\theta$ for the corresponding support setting with $\eta=0.2\tau$;
    \item\textit{full radius} $\rho_\theta$ for the corresponding support setting with $\eta=0.01\tau$.
\end{enumerate}
 
\begin{figure}[ht]
    \centering
    \includegraphics[width=\linewidth]{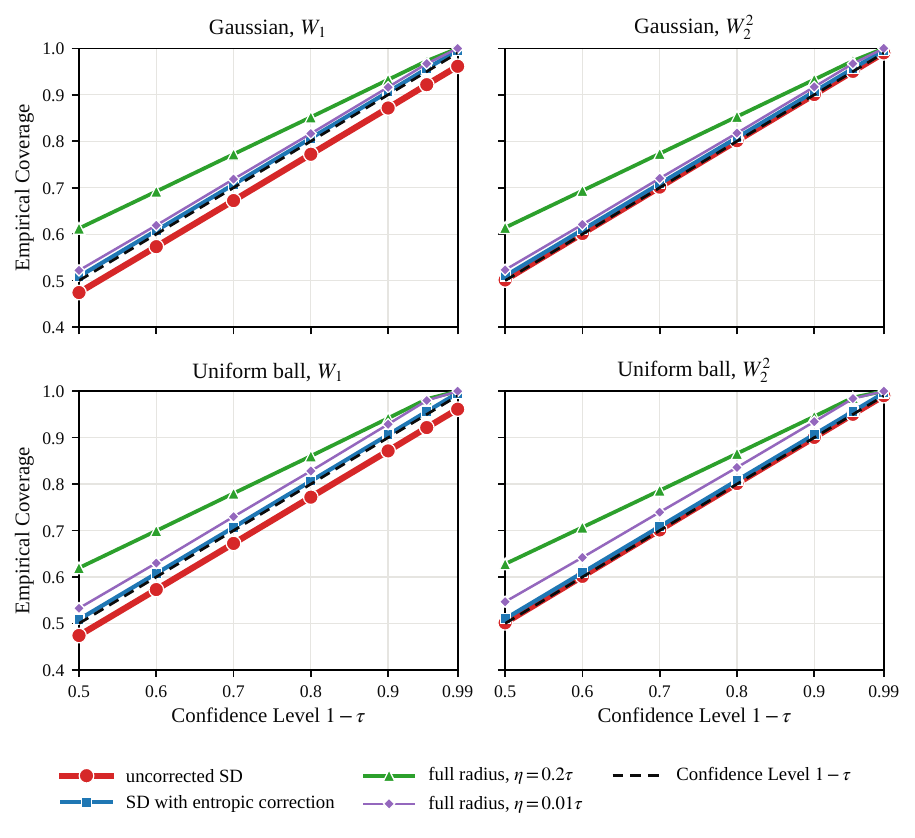}
    \caption{Empirical coverage of the radii (i)--(iv) for $n_c=5$ with $S=M=1000$, averaged over $2000$ calibration sets of $N_{\mathrm{cal}}=500$ data points.}
    \label{fig:cov_val_d5}
\end{figure}

\begin{figure}[ht]
    \centering
    \includegraphics[width=\linewidth]{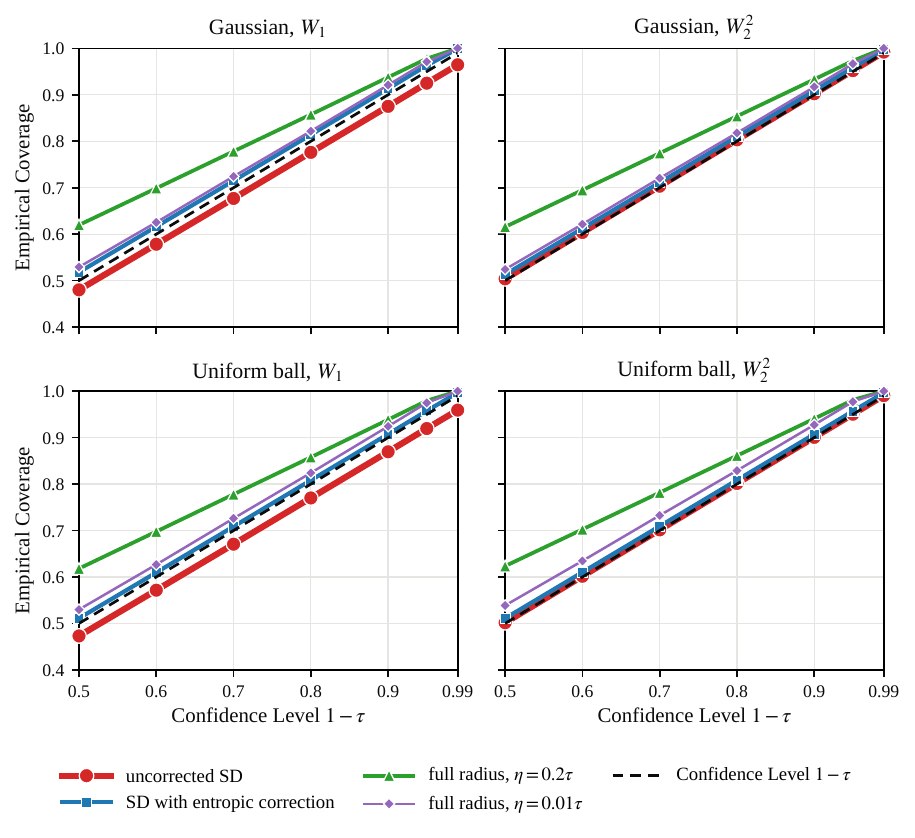}
    \caption{Empirical coverage of the radii (i)--(iv) for $n_c=10$ with $S=M=2000$, averaged over $2000$ calibration sets of $N_{\mathrm{cal}}=500$ data points.}
    \label{fig:cov_val_d10}
\end{figure}

\Cref{fig:cov_val_d5,fig:cov_val_d10} show the results for $n_c=5$ and $n_c=10$, respectively.
The full radii (iii) and (iv) attain empirical coverage of at least $1-\tau$ in every setting shown.
\Cref{tab:cov_val_distances} compares the scores with the true distances. Applied to a single score, the full radius exceeds the true distance by $1$--$2.5\%$ for $W_1$ and by $3$--$7.5\%$ for $W_2^2$. The entropic correction ($0.07$--$0.08$) is the larger term everywhere except for $W_2^2$ on the ball, where the sampling correction dominates ($0.15$--$0.22$) because it is $2D_{\mathrm{uni}}=7$ times its $W_1$ counterpart. For $W_1$, the uncorrected score underestimates the true distance by $0.04$--$0.06$, so the entropic correction is needed. Neither correction depends on $n_c$; they differ between the rows for $n_c=5$ and $n_c=10$ only because $S=M$ differs.

\begin{table}[htbp]
\centering
\caption{Distances between $P_{\star,i}$ and $P_{\theta,i}$ at the shift $\beta(\bm{x}_i)=2$, averaged over the precomputed sample pairs ($100$ for $W_1$, $300$ for $W_2^2$). The plug-in distance is $W_p^p(\widehat P_{\star,i},\widehat P_{\theta,i})$, computed by exact OT. Corrections of $\mathrm{SD}_{\epsilon}^p$: entropic, $+\frac{\epsilon}{2}\log(SM)$; sampling, the finite-sample correction of the full radius with $\eta=0.02$, i.e., radius~(iii) at $1-\tau=0.9$; both, the full radius applied to a single score.}
\label{tab:cov_val_distances}
\setlength{\tabcolsep}{5pt}
\begin{tabular}{llcccccc}
\toprule
 & & \multicolumn{2}{c}{Wasserstein distance} & \multicolumn{4}{c}{$\mathrm{SD}_{\epsilon}^p$ with correction} \\
\cmidrule(lr){3-4}\cmidrule(lr){5-8}
$n_c$ & Distribution & closed form & plug-in & none & entropic & sampling & both \\
\midrule
\multicolumn{8}{l}{\textit{Wasserstein-1}, $p=1$} \\
$5$ & Gaussian & 2.000 & 2.001 & 1.947 & 2.016 & 1.959 & 2.028 \\
 & Uniform ball & 2.000 & 2.002 & 1.946 & 2.015 & 1.977 & 2.047 \\
$10$ & Gaussian & 2.000 & 2.007 & 1.958 & 2.034 & 1.967 & 2.043 \\
 & Uniform ball & 2.000 & 2.003 & 1.944 & 2.020 & 1.966 & 2.042 \\
\midrule
\multicolumn{8}{l}{\textit{Squared Wasserstein-2}, $p=2$} \\
$5$ & Gaussian & 4.000 & 4.008 & 4.002 & 4.072 & 4.053 & 4.122 \\
 & Uniform ball & 4.000 & 4.006 & 4.002 & 4.071 & 4.220 & 4.290 \\
$10$ & Gaussian & 4.000 & 4.036 & 4.021 & 4.097 & 4.057 & 4.133 \\
 & Uniform ball & 4.000 & 4.017 & 4.003 & 4.079 & 4.158 & 4.234 \\
\bottomrule
\end{tabular}
\end{table}

\subsection{Details of the Baselines}
\label[appendix]{subsec:baselines}

Here we give the details of the baselines we compare against.

\paragraph{Generative Wasserstein DRO (Gen-WDRO):} a CNF $P_{\theta}(\cdot|\bm{x})$ and an independent radius network $\rho_{\theta}(\bm{x}) \geq 0$ are trained jointly to minimize the task regret with the lower-level as Wasserstein-1 DRO \citep{xu2025genwdro}.
Unlike DRDFL, Gen-WDRO passes the same data forward to the CNF and the radius network in parallel to learn the distribution and the radius jointly.

\paragraph{Distributionally robust predict-then-optimize baselines (DRPtO):}
We first train a distribution predictor (GMDN, CNF) to minimize the prediction error, whose training loss is
\begin{align}
    \mathrm{min}_{\theta} \; G(\theta) := - \frac{1}{N_\mathrm{tra}} \sum_{i=1}^{N_\mathrm{tra}} \frac{1}{S} \sum_{j=1}^{S} \log p_\theta \left( \bm{c}_i^j\mid\bm{x}_i \right), \nonumber
\end{align}
where $p_{\theta}$ is the predicted probability density. After the prediction-focused training ends, we conformally calibrate the Wasserstein ambiguity set's radius $\rho_{\theta}$. On the test data, we solve the following DRO problem to obtain the decision,
\begin{equation}
    \label{eq:dr_mean-risk}
    \begin{aligned}
        &\underset{{\bm{z}}}{\mathrm{min}} \; \underset{Q: W_p^p(Q, P_{\theta}(\cdot |\bm{x}^{\mathrm{test}})) \leq \rho_{\theta}}{\mathrm{sup}}  E_{\bm{c} \sim Q} [-\bm{c}^\top \bm{z}] + \beta \operatorname{CVaR}_{\alpha}^{Q} (-\bm{c}^\top \bm{z}), \; \\ &\text{ s.t.} \quad \bm{1}^\top\bm{z} \leq 1, \; -\bm{1}^\top \bm{z} \leq -0.99, \; \bm{z} \geq \bm{0},
    \end{aligned}
\end{equation}
where $\theta$ denotes the trained parameter of the predictor, $\bm{c}$ is the return vector of $n_c$ assets, $\bm{z}$ is the allocation vector, $\mathrm{CVaR}_{\alpha}$ represents the conditional value-at-risk with a risk level of $\alpha$ \citep{rockafellar2000optimization} and $\beta$ is a weight factor balancing the mean of the return and the risk ($\mathrm{CVaR}$).

\paragraph{Deterministic predict-then-optimize baselines (DetPtO):} We first train a multi-layer perceptron (MLP) to minimize the prediction error, whose training loss is

\begin{align}
    \mathrm{min}_{\theta} G(\theta) := \frac{1}{N_\mathrm{tra}} \sum_{i=1}^{N_\mathrm{tra}} \frac{1}{S} \sum_{j=1}^{S} || \bm{h}_{\theta}(\bm{x}_i) - \bm{c}_i^j||_2^2,
\end{align}

where $\bm{h}_{\theta}(\cdot)$ is the prediction given by the MLP. After the prediction-focused training ends, we solve the following deterministic optimization problem based on the predictions given by the trained MLP,

\begin{align}
\label{eq:det_opt}
    &\underset{{\bm{z}}}{\mathrm{min}}  -\bm{h}_{\theta}^\top \bm{z} \\
    &\text{ s.t.} \quad \bm{1}^\top\bm{z} \leq 1, \; -\bm{1}^\top \bm{z} \leq -0.99, \; \bm{z} \geq \bm{0}
\end{align}

\paragraph{Stochastic predict-then-optimize baselines (StoPtO):} We first train a GMDN or a CNF to minimize the prediction error, whose training loss is
\begin{align}
    \mathrm{min}_{\theta} \; G(\theta) := - \frac{1}{N_\mathrm{tra}} \sum_{i=1}^{N_\mathrm{tra}} \frac{1}{S} \sum_{j=1}^{S} \log p_\theta \left( \bm{c}_i^j\mid\bm{x}_i \right), \nonumber
\end{align}
where $p_{\theta}$ is the predicted probability density. After the prediction-focused training ends, we directly solve the following stochastic optimization problem with respect to the predicted distribution to obtain the decision (no ambiguity),
\begin{equation}
    \label{eq:sto_mean-risk}
    \begin{aligned}
        &\underset{{\bm{z}}}{\mathrm{min}} ~~~ \mathbb E_{\bm{c} \sim P_{\theta}(\cdot |\bm{x}^{\mathrm{test}})} [-\bm{c}^\top \bm{z}] + \beta \operatorname{CVaR}_{\alpha}^{P_{\theta}(\cdot |\bm{x}^{\mathrm{test}})} (-\bm{c}^\top \bm{z}), \; \\ &\text{ s.t.} \quad \bm{1}^\top\bm{z} \leq 1, \; -\bm{1}^\top \bm{z} \leq -0.99, \; \bm{z} \geq \bm{0},
    \end{aligned}
\end{equation}

\paragraph{Deterministic DFL (DetDFL):} a MLP is trained to minimize the task regret with the lower-level as deterministic optimization,
\begin{align}
\label{eq:blo-ddfl}
    & \mathrm{min}_{\theta}~~ F(\theta):=\frac{1}{N_{\mathrm{tra}}} \sum_{i = 1}^{N_\mathrm{tra}} \frac{1}{S}\sum_{j=1}^S f(\bm{x}_i, \bm{z}^{*}_{\theta}(\bm{x}_i), \bm{c}_i^j)   \\
    & \text{ s.t.} \quad \bm{z}^{*}_{\theta}(\bm{x}_i) \in \underset{\bm{z}:\bm{g}(\bm{x}_i, \bm{z}) \leq \bm{0}}{\mathrm{argmin}} ~~ f(\bm{x}_i, \bm{z}, \bm{h}_{\theta}(\bm{x}_i)),\quad \forall i\in[N_{\mathrm{tra}}],
\end{align}    

\paragraph{Stochastic DFL (SDFL):} a GMDN or a CNF trained to minimize the task regret with the lower-level as stochastic optimization,
    \begin{equation*}
    \begin{aligned}
        & \mathrm{min}_{\theta}~~ F(\theta):=\frac{1}{N_{\mathrm{tra}}} \sum_{i = 1}^{N_\mathrm{tra}} \frac{1}{S}\sum_{j=1}^S f(\bm{x}_i, \bm{z}^{*}_{\theta}(\bm{x}_i), \bm{c}_i^j)   \\
        & \text{ s.t.} \quad \bm{z}^{*}_{\theta}(\bm{x}_i) \in \underset{\bm{z}:\bm{g}(\bm{x}_i, \bm{z}) \leq \bm{0}}{\mathrm{argmin}} ~~ \: \mathbb{E}_{\tilde{\bm{c}}_i \sim P_{\theta}(\cdot|\bm{x}_i)} \left[ f(\bm{x}_i, \bm{z}, \tilde{\bm{c}}_i) \right],\quad \forall i\in[N_{\mathrm{tra}}].
    \end{aligned}    
    \end{equation*}

\subsection{Details of the Synthetic Data}
\label[appendix]{subec:det_syn_exa}

We construct a dataset of the form $\left(
\bm{x}_i,\{\bm{c}_i^j\}_{j=1}^{S} \right)$ with $i = [1, N]$ using Warped $K$-Sinusoidal. 

First, the feature vectors are sampled independently as
\begin{equation}
\bm{x}_i
\stackrel{\mathrm{i.i.d.}}{\sim}
\operatorname{Unif}([-1,1]^{n_x}),
\qquad i=1,\ldots,N.
\label{eq:synth_x}
\end{equation}

For every $\bm{x}\in[-1,1]^{n_x}$, we define $K$ feature-dependent mixture weights
\begin{equation}
\pi_k(\bm{x})
=
\frac{
\exp\{\ell_k(\bm{x})\}
}{
\sum_{r=1}^{K_{\mathrm{comp}}}
\exp\{\ell_r(\bm{x})\}
},
\qquad k=1,\ldots,K_{\mathrm{comp}},
\label{eq:synth_pi}
\end{equation}
where
\begin{equation}
\ell_k(\bm{x})
=
a_k
+
\bm{b}_k^\top \bm{x}
+
\gamma_k
\sin(
\bm\omega_k^\top\bm{x}+\phi_k
).
\label{eq:synth_logits}
\end{equation}

The feature-dependent mean of regime $k$ is
\begin{equation}
\bm\mu_k(\bm{x})
=
s_\mu
\left[
\bm{q}_k
+
A_k\bm{x}
+
\bm{r}_k
\odot
\sin(
\Omega_k\bm{x}+\bm\varphi_k
)
\right],
\label{eq:synth_mean}
\end{equation}
where $\odot$ denotes the Hadamard product and the sine is
applied componentwise.

To model feature-dependent uncertainty and cross-coordinate
dependence, we define
\begin{equation}
\bm\Sigma_k(\bm{x})
=
\Lambda_k\Lambda_k^\top
+
\operatorname{Diag}
\left(
\bm\sigma_k^2(\bm{x})
\right),
\label{eq:synth_cov}
\end{equation}
where
\begin{equation}
\sigma_{k,\ell}(\bm{x})
=
\sigma_{\min}
+
(\sigma_{\max}-\sigma_{\min})
\operatorname{sigmoid}
\left(
a_{k,\ell}^{(\sigma)}
+
(\bm{v}_{k,\ell}^{(\sigma)})^\top
\bm{x}
\right),
\qquad
\ell=1,\ldots,d_c.
\label{eq:synth_std}
\end{equation}

For each feature vector $\bm{x}_i$ and each conditional realization $j=1,\ldots,S$, we independently sample
\begin{equation}
z_i^j
\mid
\bm{x}_i
\stackrel{\mathrm{ind}}{\sim}
\operatorname{Categorical}
\left(
\pi_1(\bm{x}_i),\ldots,\pi_K(\bm{x}_i)
\right),
\label{eq:synth_regime}
\end{equation}
and, conditional on $z_i^j=k$,
\begin{equation}
\bm{u}_i^j
\mid
(\bm{x}_i,z_i^j=k)
\stackrel{\mathrm{ind}}{\sim}
\mathcal N
\left(
\bm\mu_k(\bm{x}_i),
\bm\Sigma_k(\bm{x}_i)
\right).
\label{eq:synth_latent}
\end{equation}

To obtain a non-Gaussian conditional distribution, we apply the
invertible triangular transformation
\begin{align}
v_{i,1}^j
&=
u_{i,1}^j,
\label{eq:synth_warp_1}
\\
v_{i,\ell}^j
&=
u_{i,\ell}^j
+
\kappa_\ell
\tanh(u_{i,\ell-1}^j),
\qquad
\ell=2,\ldots,d_c.
\label{eq:synth_warp_2}
\end{align}

Finally, the normalized return vector is obtained through the
componentwise transformation
\begin{equation}
\bm{C}_i^j
=
r_{\max}
\tanh
\left(
\frac{\bm{v}_i^j}{s_c}
\right).
\label{eq:synth_return}
\end{equation}
Consequently,
\[
\bm{c}_i^j
\in
(-r_{\max},r_{\max})^{d_c},
\]
and the conditional support satisfies
\begin{equation}
\operatorname{diam}
\left(
\operatorname{supp}
P(\cdot\mid\bm{x})
\right)
\le
2r_{\max}\sqrt{d_c}
\qquad
\text{for all }\bm{x}.
\label{eq:synth_diameter}
\end{equation}

Since the regime variables and Gaussian innovations are independently
generated for every $j$, the resulting samples satisfy
\begin{equation}
\bm{c}_i^1,\ldots,\bm{c}_i^S
\mid
\bm{x}_i
\stackrel{\mathrm{i.i.d.}}{\sim}
P(\cdot\mid\bm{x}_i).
\label{eq:synth_conditional_iid}
\end{equation}
Therefore, the synthetic dataset is
\begin{equation}
\mathcal D
=
\left\{
\left(
\bm{x}_i,
\{\bm{c}_i^j\}_{j=1}^{S}
\right)
\right\}_{i=1}^{N}.
\label{eq:synth_dataset}
\end{equation}

In this paper's experiments, we set $n_{\bm{x}} = 10$, $n_{\bm{c}} = 20$ and $K = 3$.

\subsection{Details of the Real-World Portfolio Allocation Data}
\label[appendix]{subsec:det_real_port}

Here we give the details of the real-world portfolio allocation dataset.

We construct the feature using the last half-year return, the last quarter return, the last month return, the last week return, the daily returns and the daily volume changes of the last 20 days and compress the feature dimension $n_x$ to 50 using PCA. We construct samples from the return distribution on day $i$ as $\bm{c}_i^j := \frac{\bm{p}_i^j - \bm{p}_{i-1}^j}{\bm{p}_{i-1}^j}$, where $j$ runs from 9:30 to 16:00 in 15-minute steps. Each of the 27 observations compares prices at the same clock time on consecutive trading days. There are totally 2533 data points, which are split into $\mathcal{D}_{\mathrm{tra}} (56\%)$, $\mathcal{D}_{\mathrm{val}}(14\%)$, $\mathcal{D}_{\mathrm{cal}}(15\%)$, $\mathcal{D}_{\mathrm{test}}(15\%)$. After the last fitting or model-selection step, we reserved the next $L$ trading days for feature history. Only the subsequent scored days count toward $N_{\mathrm{cal}}$ in \eqref{eq:delta_mix}. {Due to the lack of population bounds required to calculate \(r_{S,M}^1(\eta)\) or \(r_{S,M}^2(\eta)\) for the real data we used, we set this value equal to zero in our experiments. Corollary~\ref{cor:realized} gives the corresponding next-day realized-loss bound under its temporal-dependence assumptions.}

\subsection{Further Discussion of the Experiment Results}
\label[appendix]{subsec:fur_dis_exp_res}

In both the synthetic example and the real-world portfolio allocation, DRDFL CNF $W_2$ performs a bit better than DRDFL CNF $W_1$, but they are still close. For our DRDFL problem, it is difficult to give a conclusion on which of $W_1$ and $W_2$ will give a better result. Both $W_1$ and $W_2$ ambiguity sets are calibrated using nonconformity scores estimating the corresponding Wasserstein distance, which is self-consistent. The dynamics of the end-to-end training and the optimization error in the training can both influence the final task performance. Our DRDFL supports both $W_1$ and $W_2$, so that users can choose the appropriate one according to the objective function of the task.

\subsection{Comparison with Gen-WDRO}
\label[appendix]{app:comp_gen_wdro}

Here analyze Gen-WDRO \citep{xu2025genwdro} and compare DRDFL with it. Since its code is not publicly available, we implemented it according to \cite{xu2025genwdro}.
To make sure our implementation is close to Gen-WDRO, we anchor on the experiments in \cite{xu2025genwdro} and achieve most of the results there.

\paragraph{Setting.}~
\begin{itemize}[itemsep = 0mm, topsep = 0mm, leftmargin = 5mm]
    \item\textbf{Task.}~Battery storage arbitrage with day-ahead electricity prices for the $24$ hours of the next day \citep{donti2017task}; $1400$ training and $351$ validation days.
    \item\textbf{Training.}~Loss $0.8\times$ task loss $+\,0.2\times$ negative log-likelihood with $M=10$ samples; one Adam optimizer with learning rate $10^{-4}$ for all parameters, starting from a likelihood-trained flow; at most $40$ epochs with early stopping on the validation task loss; $5$ seeds.
\end{itemize}

\begin{figure}[ht]
    \centering
    \includegraphics[width=\linewidth]{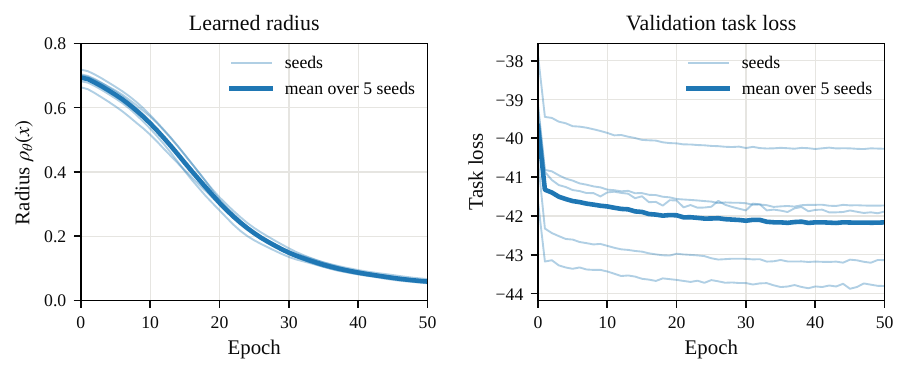}
    \caption{Gen-WDRO training on battery storage over $5$ seeds. Left: mean learned radius $\rho_\theta(\bm{x})$ over the validation inputs; Right: validation task loss.}
    \label{fig:gen_wdro_radius}
\end{figure}

\paragraph{Observation.}~The radius decreases at every epoch on every seed shown in \Cref{fig:gen_wdro_radius}. Its mean over the training inputs falls from $0.69$ at initialization to $0.06$ after 50 epochs, and it is still falling, by about 0.002 per epoch, when training ends. Meanwhile, the validation task loss falls from $-39.7$ to $-42.2$ and almost converges at the end of the training.

\paragraph{DRDFL vs. Gen-WDRO.}~
\begin{itemize}[itemsep = 0mm, topsep = 0mm, leftmargin = 5mm]
    \item\textbf{The ambiguity of Gen-WDRO set does not represent the true uncertainty.}~The radius $\rho_\theta(\bm{x})$ is trained to minimize the task loss, not to contain $P_\star(\cdot|\bm{x})$. Hence, the ambiguity set is not guaranteed to contain $P_\star(\cdot|\bm{x})$ with any prescribed probability, and its size is not tied to the error of the CNF. In contrast, DRDFL calibrates the radius conformally on held-out data, so that, with probability at least $1-\tau$, its ambiguity set contains $P_\star(\cdot|\bm{x})$ and its robust objective upper-bounds the true expected task loss (\Cref{thm:coverage,thm:coverage2,theo1:opt-marg-cov}).
    \item\textbf{The learned radius of Gen-WDRO vanishes.}~The task loss is evaluated on the training data to which the CNF is fitted, where a positive radius mainly adds conservatism. Training drives the radius towards $0$, and its final value depends on when training stops (\Cref{fig:gen_wdro_radius}). Gen-WDRO thus performs close to SDFL CNF (\Cref{tab:results_all}) and loses the protection of the ambiguity set. In contrast, the radius of DRDFL is the conformal quantile of the nonconformity scores plus corrections of at least $\frac{\epsilon}{2}\log(SM)>0$. It will not vanish. Moreover, its deployment radius is recomputed on the held-out $\mathcal{D}_{\mathrm{cal}}$ after training (\Cref{rem:two-cali}). It reflects the error of the trained predictor on unseen data.
\end{itemize}

\newpage

\section{Decision-Focused Calibration with a Conditional Coverage Guarantee}
\label[appendix]{sec:dfc}
 
At a fixed test feature $\bm{x}$, we use $S$ fresh observations from $P_\star(\cdot\mid\bm{x})$ before making the decision. A simultaneous concentration bound over a fixed grid of radii certifies the selected decision at that feature. \Cref{theo1:opt-marg-cov} gives the marginal guarantee for held-out conformal calibration.

Given a fixed feature $\bm{x}$ and a trained model whose parameter is frozen, $\theta = \hat{\theta}$, we solve the DRO problem in \Cref{eq:blo-drdfl} for a specific $\rho \geq 0$,

\begin{align}
\label{eq:opt_dro}
    & \bm{z}^{*}_{\rho} := \!\!\argmin_{\bm{z}:\bm{g}(\bm{x},\bm{z})\leq\bm{0}} ~ 
    \sup_{Q\in\mathcal{U}_{\hat{\theta}}(\bm{x};\rho)}
    \mathbb{E}_{\tilde{\bm{c}}\sim Q} \left[f(\bm{x},\bm{z},\tilde{\bm{c}})\right], \quad J_{\rho} := \sup_{Q\in\mathcal{U}_{\hat{\theta}}(\bm{x};\rho)}
    \mathbb{E}_{\tilde{\bm{c}}\sim Q} \left[f(\bm{x},\bm{z}^{\star}_{\rho},\tilde{\bm{c}})\right], \\
    & \mathcal{U}_{\hat{\theta}}(\bm{x};\rho)
    := \left\{ Q\in\mathcal{P}_{1,2}(\mathbb{R}^{n_c}) :
        W_p^p\!\left(Q,P_{\hat{\theta}}(\cdot\mid\bm{x})\right) \leq \rho
    \right\}.
\end{align}

\begin{definition}[Range bound of the task loss]
\label{def:range_bound}
At a fixed feature $\bm x$, let $B>0$ bound the variation of the loss in $\bm c$ in the bounded-support case, or its concentration scale in the $T_1$ case. A sufficient choice satisfies

\begin{align}
\label{eq:loss_concentration_scale}
    B\geq \Delta\cdot\sup_{\bm{z}:\bm{g}(\bm{x},\bm{z})\leq\bm{0}}\max_{k\in[N_{\mathrm{K}}]}\|\bm{a}_k(\bm{x},\bm{z})\|_*,
    \quad
    \Delta:=
    \begin{cases}
        D, & \text{if } \operatorname{diam}\big(\operatorname{supp}P_\star(\cdot\mid\bm{x})\big)\leq D,\\
        2\sigma, & \text{if } P_\star(\cdot\mid\bm{x}) \text{ satisfies } T_1(\sigma^2),
    \end{cases}
\end{align}

where $\| \cdot \|_*$ is the dual norm of $\| \cdot \|$, $T_1(\sigma^2)$ means that every 1-Lipschitz function of $\bm{c}\sim P_\star(\cdot\mid\bm{x})$ is sub-Gaussian with variance proxy $\sigma^2$. It holds with $\sigma=\nu_P$ under the $T_2(\nu_P^2)$ condition of \Cref{rem:bey_bounded_support}, and with $\sigma^2=\|\Sigma\|_{\mathrm{op}}$ for a Gaussian $\mathcal{N}(\bm{\mu},\Sigma)$. We assume a finite such $B$ is known.
\end{definition}

Let B be the range bound of \Cref{def:range_bound}. The procedure of this decision-focused calibration is given in \Cref{alg:dfc} and its goal is to upper bound the expected task loss over the true distribution. The radius grid must be fixed before the observations are used. The margin $t$ in Step~3 accounts for exactly $K$ candidates, so enlarging the grid after seeing the observations would invalidate the guarantee.

\renewcommand{\algorithmicrequire}{\textbf{Input:}}
\renewcommand{\algorithmicensure}{\textbf{Output:}}
\begin{algorithm}[H]
\caption{Decision-focused calibration at a fixed feature $\bm{x}$}
\label{alg:dfc}
\begin{algorithmic}[1]
\REQUIRE frozen predictor $P_{\hat{\theta}}(\cdot\mid\bm{x})$; observations $\bm{c}^1,\ldots,\bm{c}^S\overset{\mathrm{i.i.d.}}{\sim}P_\star(\cdot\mid\bm{x})$; radius grid $0\leq\rho_1<\cdots<\rho_K$, fixed in advance; range bound $B$; miscoverage level $\tau\in(0,1)$.
\STATE \textbf{Solve for candidates.} Solve \Cref{eq:opt_dro} for $\bm{z}_k := \bm{z}_{\rho_{k}}^{\star}$ and $J_k := J_{\rho_{k}}$ with $k\in[K]$. Set $\rho_{K+1}:=+\infty$, $J_{K+1}:=+\infty$ and $\bm{z}_{K+1}:=\bm{z}_{K}$.
\STATE \textbf{Compute observed task losses.} For each $k\in[K]$, compute $\bar{R}_k:=\frac{1}{S}\sum_{j=1}^{S}f(\bm{x},\bm{z}_{k},\bm{c}^j)$.
\STATE \textbf{Select among candidates.} Let $\mathcal{K}:=\{k\in[K]:\bar{R}_k+t\leq J_k\}$ with $t=B\sqrt{\log(K/\tau)/(2S)}$ and select $\bar{k}:=\min\big(\mathcal{K}\cup\{K+1\}\big)$.
\STATE \textbf{Return} $\bar{\rho}:=\rho_{\bar{k}}$, $\bar{\bm{z}}:=\bm{z}_{\bar{k}}$ and $\bar{J}:=J_{\bar{k}}$. If $\bar{k}=K+1$, no candidate is certified and the bound is trivial, $\bar{J}=+\infty$.
\end{algorithmic}
\end{algorithm}

\begin{theorem}[Decision conditional coverage guarantee]
\label{thm:dfc}
Fix $\bm x$ and a miscoverage level $\tau\in(0,1)$. Suppose \Cref{assum:obj_convex,assum:constr_convex} hold. Assume $P_\star(\cdot\mid\bm x)$ has bounded support or satisfies $T_1(\sigma^2)$, with a known finite $B>0$ as in \Cref{def:range_bound}.
Fix the radius grid before observing the $S$ test outcomes. Given $\bm x$, these outcomes are i.i.d.\ from $P_\star(\cdot\mid\bm x)$ and are independent of the frozen predictor and of any randomness used to form the candidates.
Assume each candidate minimum is attained and use a solution selected independently of the outcomes given $\bm x$. Then the outputs of \Cref{alg:dfc} satisfy

\begin{align}
\mathbb P\Bigg(
&
\mathbb E_{\bm c\sim
P_\star(\cdot\mid\bm x )}
\left[
f\bigl(
\bm x ,
\bar{\bm z},
\bm c
\bigr)
\right]
\leq
\bar{J}
\;\Big|\;
\bm{x}
\Bigg)
\geq1-\tau.
\label{eq:decision_conditional_guarantee}
\end{align}

\end{theorem}

\begin{remark}[Relation to \Cref{theo1:opt-marg-cov}]\label{rem:rel_diff_dec_cov}
    \Cref{theo1:opt-marg-cov} gives a marginal decision coverage guarantee, which is a probabilistic upper bound over all feasible features and the corresponding decisions. In contrast, \Cref{thm:dfc} gives a probabilistic upper bound on the expected task loss over the true distribution conditioned on a fixed feature $\bm{x}$. Neither bound is always the smaller one: $\bar{J}$ is the smallest $J_k$ on the grid with $J_k\geq\bar{R}_k+t$, where $t=B\sqrt{\log(K/\tau)/(2S)}$, so it can fall below the bound in \Cref{theo1:opt-marg-cov} when $P_{\hat{\theta}}(\cdot\mid\bm{x})$ is accurate and $S$ is large, and exceed it when $S$ is small. The conditional guarantee comes with a higher cost: it requires $S$ observations at $\bm{x}$ and, compared to the conformal calibration associated with \Cref{theo1:opt-marg-cov}, \Cref{alg:dfc} replaces $1$ DRO solve by $K$.
\end{remark}

\begin{remark}[Post-training calibration]\label{rem:post_train_dec_cov}
    Due to the computational cost and the non-differentiability, \Cref{alg:dfc} is only used after the training of the predictive model finishes.
\end{remark}

\begin{proof}
Condition on $\bm x$, the frozen predictor and any randomness used to form the candidates. The decisions $\bm z_k$ and values $J_k$ are then fixed, while the $S$ outcomes remain i.i.d.\ from $P_\star(\cdot\mid\bm x)$. The bounds below also hold given $\bm x$ alone by averaging over the candidate construction. Write $m_k:=\mathbb{E}_{\bm{c}\sim P_\star(\cdot\mid\bm{x})}[f(\bm{x},\bm{z}_k,\bm{c})]$, so that \eqref{eq:decision_conditional_guarantee} reads $\mathbb{P}(m_{\bar{k}}\leq\bar{J}\mid\bm{x})\geq1-\tau$.
 
\paragraph{One candidate.}
Fix $k\in[K]$ and let $Y_j:=f(\bm{x},\bm{z}_k,\bm{c}^j)$, so that $\bar{R}_k$ is the average of the i.i.d.\ variables $Y_1,\ldots,Y_S$, whose mean is $m_k$. By \Cref{assum:obj_convex}, $f(\bm{x},\bm{z}_k,\cdot)$ is a maximum of affine functions of $\bm{c}$ and hence $L_k$-Lipschitz with $L_k:=\max_{i\in[N_{\mathrm{K}}]}\|\bm{a}_i(\bm{x},\bm{z}_k)\|_*\leq B/\Delta$ by \Cref{def:range_bound}. In the bounded case the $Y_j$ therefore take values in an interval of length at most $DL_k\leq B$, and Hoeffding's lemma gives $\mathbb{E}[e^{\lambda(Y_j-m_k)}]\leq e^{\lambda^2B^2/8}$ for all $\lambda\in\mathbb{R}$; in the $T_1$ case, a candidate with $L_k=0$ has constant loss. For $L_k>0$, $f(\bm{x},\bm{z}_k,\cdot)/L_k$ is 1-Lipschitz, so $T_1(\sigma^2)$ gives $\mathbb{E}[e^{\lambda(Y_j-m_k)}]\leq e^{\lambda^2\sigma^2L_k^2/2}\leq e^{\lambda^2B^2/8}$ because $2\sigma L_k\leq B$. In both cases, by independence,
\begin{equation*}
    \mathbb{E}\big[e^{\lambda(m_k-\bar{R}_k)}\big]
    =\prod_{j=1}^{S}\mathbb{E}\big[e^{(\lambda/S)(m_k-Y_j)}\big]
    \leq e^{\lambda^2B^2/(8S)},
\end{equation*}
and Markov's inequality with $\lambda=4St/B^2$ yields
\begin{equation}
\label{eq:dfc_one_candidate}
    \mathbb{P}\big(m_k-\bar{R}_k\geq t\,\big|\,\bm{x}\big)\leq e^{-2St^2/B^2}=\frac{\tau}{K}
    \qquad\text{for } t=B\sqrt{\log(K/\tau)/(2S)} .
\end{equation}
In words, the observed average loss of a fixed candidate underestimates its true expected loss by more than the margin with probability at most $\tau/K$.
 
\paragraph{All candidates at once.}
Let $E:=\bigcap_{k=1}^{K}\{m_k\leq\bar{R}_k+t\}$. By \eqref{eq:dfc_one_candidate} and the union bound, $\mathbb{P}(E^{\mathrm{c}}\mid\bm{x})\leq K\cdot\tau/K=\tau$. Controlling all candidates simultaneously is needed because the selected index $\bar{k}$ depends on the observations; this is the source of the factor $\log K$ in $t$.
 
\paragraph{The selected candidate.}
On $E$, if $\bar{k}\leq K$ then $\bar{k}\in\mathcal{K}$, i.e., $\bar{R}_{\bar{k}}+t\leq J_{\bar{k}}$, and therefore $m_{\bar{k}}\leq\bar{R}_{\bar{k}}+t\leq J_{\bar{k}}=\bar{J}$; if $\bar{k}=K+1$ then $\bar{J}=+\infty$ and the inequality is trivial. Hence $E\subseteq\{m_{\bar{k}}\leq\bar{J}\}$ and $\mathbb{P}(m_{\bar{k}}\leq\bar{J}\mid\bm{x})\geq\mathbb{P}(E\mid\bm{x})\geq1-\tau$, which is \eqref{eq:decision_conditional_guarantee}.
\end{proof}

\newpage

\newpage

\end{document}